%% file: main.tex
\documentclass[11pt]{article}
\PassOptionsToPackage{hyperfootnotes=false}{hyperref}
\usepackage[table]{xcolor}
\usepackage{amsmath,amssymb,graphicx,booktabs,microtype,tabularx,ragged2e,pifont,multirow}
\usepackage[utf8]{inputenc}
\usepackage[T1]{fontenc}
\usepackage{times,latexsym}
\usepackage[preprint]{acl}
\usepackage{fix-cm,xurl,tikz}
\usetikzlibrary{arrows.meta,positioning}

\newcolumntype{Y}{>{\RaggedRight\arraybackslash}X}
\newcolumntype{L}[1]{>{\RaggedRight\arraybackslash}p{#1}}

\definecolor{ink}{HTML}{151515}
\definecolor{blue}{HTML}{1D4ED8}
\definecolor{tealc}{HTML}{0F766E}
\definecolor{coral}{HTML}{DC2626}
\definecolor{amberc}{HTML}{C2410C}
\definecolor{hdrtint}{HTML}{EFF6FF}
\definecolor{mist}{HTML}{F1F5F9}
\definecolor{plum}{HTML}{6D28D9}
\definecolor{emerald}{HTML}{059669}
\definecolor{slatec}{HTML}{475569}
\definecolor{goldc}{HTML}{D97706}
\definecolor{softgreen}{HTML}{ECFDF5}
\newcommand{\cmark}{\textcolor{tealc}{\ding{51}}}

\hypersetup{pdftitle={When Does Prediction Help Planning? A Survey of World Models for Language Agents},pdfauthor={Tusher Bhomik, Soumik Bhattacharjee}}
\newcommand{\gridtext}{\footnotesize\setlength{\tabcolsep}{3.5pt}\setlength{\extrarowheight}{1.5pt}\renewcommand{\arraystretch}{1.08}}
\newcommand{\groupbar}[2]{\rowcolor{hdrtint}\multicolumn{#1}{l}{\textbf{#2}}\\}

\input{numbers}


\title{When Does Prediction Help Planning?\\A Survey of World Models for Language Agents}
\author{Tusher Bhomik and Soumik Bhattacharjee \\
  \parbox[t]{0.98\textwidth}{\centering Department of Computer Science and Engineering,\\
  Bangladesh University of Engineering and Technology (BUET), Dhaka, Bangladesh}}

\begin{document}
\maketitle

\begin{abstract}
Language agents use world models to anticipate the consequences of actions, plan, and learn policies. It remains unclear how reliably predictive fidelity guides model selection. We classify \mapN{} studies by world model construction, utilization, and application domain. We examine prediction metrics and conduct an exploratory synthesis of \nPairs{} pairwise comparisons from \nStudies{} studies. After excluding pairs in which exactly one variant is the study's proposed method, we find that predictive fidelity and downstream performance favor the same variant in 75\% of untied comparisons on average across \otherN{} studies (95\% CI: 66--84\%). Mean concordance falls to 70\% when averaged over eligible metric combinations. For prediction gaps below ten percentage points, it is 57\% across \otherCloseN{} studies (95\% CI: 45--69\%). In a separate analysis of \pickN{} studies with at least three eligible variants, selecting the variant with the best prediction score identifies the best-performing variant in 46\% of cases, compared with 26\% under random selection. Drawing on these findings and intervention studies, we propose four hypotheses about when forecasts improve decisions and six recommendations for evaluation and reporting. The results suggest that model selection should account for which prediction errors change the agent's actions and how those changes affect downstream performance.
\end{abstract}

\input{sections/sec1}
\input{sections/sec2}
\input{sections/sec3}
\input{sections/sec4}
\input{sections/sec_domains}
\input{sections/sec5}
\input{sections/sec6}
\input{sections/sec7}
\input{sections/sec8}
\input{sections/limitations}

\bibliography{references}

\clearpage
\appendix
\input{sections/app_search}
\input{sections/app_pool}
\input{sections/app_surveys}
\input{sections/app_contrast}

\end{document}

%% file: numbers.tex
\newcommand{\nStudies}{41}

\newcommand{\nConc}{935}
\newcommand{\nDisc}{358}
\newcommand{\nTieP}{78}
\newcommand{\nTieD}{60}
\newcommand{\nPairs}{1{,}431}

\newcommand{\mainC}{.84}
\newcommand{\mainCI}{.84 [.79, .90]}

\newcommand{\firstN}{21}

\newcommand{\secondN}{19}
\newcommand{\ownCI}{.90 [.84, .95]}

\newcommand{\otherCI}{.75 [.66, .84]}
\newcommand{\otherC}{.75}
\newcommand{\otherN}{26}

\newcommand{\otherFirstCI}{.73 [.62, .86]}

\newcommand{\otherSecondCI}{.76 [.62, .89]}

\newcommand{\peerCI}{.85 [.77, .93]}

\newcommand{\peerN}{21}

\newcommand{\addexCI}{.83 [.78, .88]}

\newcommand{\addexN}{64}

\newcommand{\otherConc}{566}
\newcommand{\otherDisc}{251}
\newcommand{\ownDiff}{.15 [.05, .26]}

\newcommand{\ownWithin}{.10 [$-$.03, .24]}
\newcommand{\ownWithinN}{20}

\newcommand{\sizeRho}{$-$.67}

\newcommand{\resWithN}{471}
\newcommand{\resN}{113}
\newcommand{\resConc}{84}
\newcommand{\resDisc}{29}
\newcommand{\resPatch}{24}

\newcommand{\dGameC}{.77}

\newcommand{\dScreenN}{8}
\newcommand{\dScreenC}{.99}

\newcommand{\cRank}{4}
\newcommand{\cRankP}{18}
\newcommand{\cOrder}{6}
\newcommand{\cOrderP}{7}
\newcommand{\cGain}{3}
\newcommand{\cGainP}{18}
\newcommand{\cTrial}{5}
\newcommand{\cTrialP}{8}
\newcommand{\cTransfer}{8}
\newcommand{\cTransferP}{19}
\newcommand{\cNone}{31}
\newcommand{\cNoneP}{4}
\newcommand{\cCompute}{8}
\newcommand{\cComputeP}{12}
\newcommand{\cUnc}{11}
\newcommand{\cUncP}{10}
\newcommand{\cOracle}{16}
\newcommand{\cOracleP}{3}
\newcommand{\cWrong}{8}

\newcommand{\kLow}{.22}
\newcommand{\kHigh}{.86}
\newcommand{\nDisputed}{89}
\newcommand{\screenedN}{55}
\newcommand{\screenedCI}{.85 [.80, .90]}
\newcommand{\droppedN}{14}

\newcommand{\modNoCI}{.72 [.63, .80]}

\newcommand{\modNoTenth}{.50}

\newcommand{\nullRange}{$-$.55 to .10}

\newcommand{\bbSameNoCI}{.74 [.59, .87]}

\newcommand{\bbOtherNoCI}{.78 [.65, .91]}

\newcommand{\dLoopN}{34}

\newcommand{\hOneN}{35}

\newcommand{\noiseNoC}{.76}
\newcommand{\noiseNoObs}{.76}

\newcommand{\multiNoTop}{.46 [.24, .68]}
\newcommand{\multiNoChance}{.26}

\newcommand{\otherCloseCI}{.57 [.45, .69]}
\newcommand{\otherCloseC}{.57}
\newcommand{\otherWideCI}{.81 [.71, .92]}

\newcommand{\forN}{31}

\newcommand{\forTrue}{4.2}
\newcommand{\forFore}{1.1}
\newcommand{\forTrueUp}{26}

\newcommand{\forUp}{17}
\newcommand{\forDown}{13}
\newcommand{\forMax}{13.5}
\newcommand{\forMin}{$-$5.4}

\newcommand{\ownWinPC}{.94}

\newcommand{\ownWinDC}{.94}

\newcommand{\ownExpCI}{.88 [.82, .94]}
\newcommand{\ownExpC}{.88}
\newcommand{\ownExpN}{35}

\newcommand{\ownKapCI}{.17 [.01, .37]}

\newcommand{\msAverageCI}{.83 [.77, .88]}

\newcommand{\msLowestCI}{.74 [.65, .82]}

\newcommand{\msHighestCI}{.87 [.81, .92]}

\newcommand{\msComb}{187}
\newcommand{\msChoice}{29}
\newcommand{\msNoAverageCI}{.70 [.61, .78]}
\newcommand{\msNoAverageC}{.70}
\newcommand{\msNoLowestCI}{.59 [.47, .70]}

\newcommand{\msNoHighestCI}{.77 [.68, .86]}

\newcommand{\msNoComb}{92}

\newcommand{\extCI}{.79 [.63, .93]}

\newcommand{\mixCI}{.76 [.59, .90]}

\newcommand{\selfCI}{.68 [.54, .82]}

\newcommand{\otherCloseConc}{177}
\newcommand{\otherCloseDisc}{141}
\newcommand{\otherCloseN}{17}

\newcommand{\uAuxNoN}{4}

\newcommand{\dScreenNoN}{2}

\newcommand{\labRows}{162}
\newcommand{\labSame}{159}

\newcommand{\labNoC}{.74}

\newcommand{\zeroN}{28}

\newcommand{\yCloseRe}{.70}
\newcommand{\yCloseOb}{.61}
\newcommand{\yCloseN}{9}

\newcommand{\wideCloseN}{10}
\newcommand{\otherRaw}{.69}
\newcommand{\wideInC}{.76}
\newcommand{\closeInC}{.48}
\newcommand{\ownMedCI}{.10 [$-$.03, .24]}

\newcommand{\pickDiffCI}{.20 [.01, .39]}
\newcommand{\pickRegCI}{.18 [.07, .33]}

\newcommand{\pickN}{14}

\newcommand{\noneNoBest}{33}
\newcommand{\noneNoWorst}{18}
\newcommand{\noneNoCells}{37}
\newcommand{\noneNoN}{9}
\newcommand{\looLo}{.74}
\newcommand{\looHi}{.76}

\newcommand{\tieNoCI}{.73 [.65, .82]}

\newcommand{\orProp}{5.3 [2.6, 13.0]}
\newcommand{\orGap}{3.4 [1.8, 8.3]}
\newcommand{\orTrain}{0.9 [0.3, 3.2]}
\newcommand{\orProg}{0.4 [0.1, 1.0]}
\newcommand{\orN}{39}
\newcommand{\forBest}{23}

\newcommand{\kWholeN}{15}
\newcommand{\kWholeNo}{.71 [.56, .86]}
\newcommand{\kWholeNoN}{10}
\newcommand{\kPartN}{18}
\newcommand{\kPartNo}{.80 [.67, .93]}
\newcommand{\kPartNoN}{12}
\newcommand{\kJudgedN}{8}
\newcommand{\kJudgedNo}{.68 [.53, .82]}
\newcommand{\kJudgedNoN}{4}
\newcommand{\bothRoles}{2}
\newcommand{\bbUnclear}{251}
\newcommand{\mapN}{126}

\newcommand{\preNoCI}{.72 [.63, .81]}
\newcommand{\preNoC}{.72}

\newcommand{\fewNoCI}{.81 [.62, .96]}
\newcommand{\manyNoCI}{.72 [.62, .82]}
\newcommand{\fedCI}{.85 [.80, .91]}
\newcommand{\fedNoCI}{.77 [.68, .86]}
\newcommand{\resNxConc}{16}
\newcommand{\resNxDisc}{four}
\newcommand{\resNxN}{five}
\newcommand{\lowN}{Eleven}
\newcommand{\lowDisc}{236}
\newcommand{\noOneCI}{.70 [.61, .80]}

\newcommand{\peerNoCI}{.74 [.61, .87]}

\newcommand{\noiseNoN}{12}
\newcommand{\noXCI}{.75 [.66, .84]}

\newcommand{\mkChoice}{4.1}
\newcommand{\mkSearch}{2.2}
\newcommand{\trChoice}{9.2}
\newcommand{\trSearch}{8.4}

\newcommand{\forRowGe}{five}
\newcommand{\mapPooled}{41}

%% file: sections/sec1.tex
\section{Introduction}
\label{sec:intro}

Language agents must often choose an action before they can observe its consequences. A \emph{world model} predicts how the environment will respond. Building on model-based planning in control and games \citep{Ha,MuZero}, language agents use prompted models, learned transitions, or executable programs to compare actions and train policies \citep{li2026substrates,li2026bridging,chu2026agentic,chen2026digital}.

\emph{Predictive fidelity} measures how closely a forecast matches the observed outcome. Its \emph{decision utility} depends on whether the forecast helps the agent choose an action. For example, a model can reproduce most of a screen while missing the one change that determines which action succeeds. Similar discrepancies arise in word representation evaluation \citep{chiu2016intrinsic}, translation metrics \citep{mathur2020tangled}, user simulation \citep{seshadri2026lost}, and model-based control \citep{Lambert,Wei}.

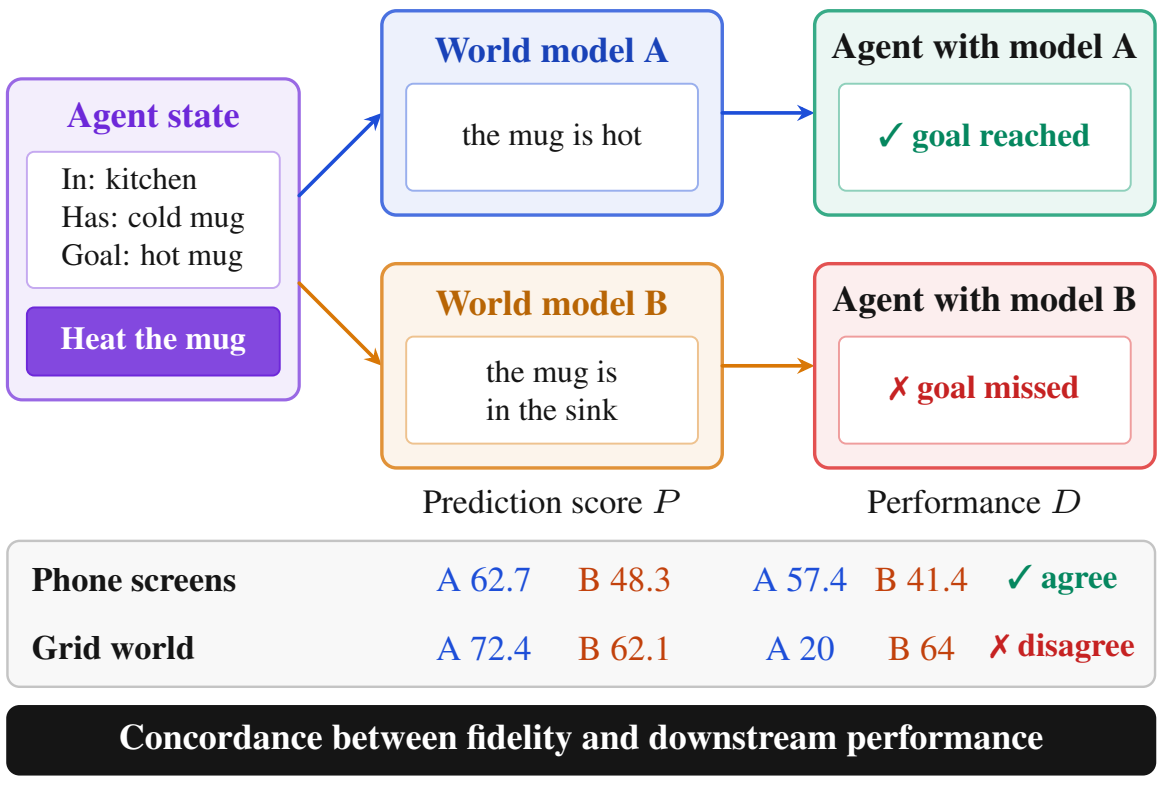
\begin{figure}[t]
\centering
\resizebox{\columnwidth}{!}{\input{sections/fig_hero}}
\caption{Two world models serve the same agent. Below the illustrative kitchen example, prediction and decision rankings agree for phone screens \citep{koh2026gworld} and reverse for a grid world \citep{bai2026patchworld}. Figure~\ref{fig:results} shows how often each ranking occurs.}
\label{fig:setup}
\end{figure}

Recent surveys recognize this gap \citep{li2026substrates,Yu}. \citet{li2026substrates} find that 232 of 441 studies report both fidelity and utility. That count leaves open whether the two measures rank variants consistently within a study (Appendix~\ref{app:surveys}, Table~\ref{tab:surveys}). We compare a prediction score $P$ with a measure of downstream performance $D$ for variants serving the same agent (Figure~\ref{fig:setup}).

\paragraph{Research questions.}
\textbf{RQ1} How do language agents use world models, and how are these models built (Section~\ref{sec:uses})?
\textbf{RQ2} How often do $P$ and $D$ rank variants alike (Section~\ref{sec:agreement})?
\textbf{RQ3} What do prediction metrics miss across domains (Section~\ref{sec:domains})?
\textbf{RQ4} When can forecasts improve decisions (Sections~\ref{sec:when} and~\ref{sec:contrast})?
\textbf{RQ5} Which evaluations could resolve the remaining uncertainty (Sections~\ref{sec:report} and~\ref{sec:future})?

\paragraph{Contributions.}
Our \textbf{taxonomy} organizes \mapN{} studies and relates model use to the errors that matter for each decision (Figure~\ref{fig:tree}, Table~\ref{tab:lines}).

Our \textbf{quantitative synthesis} analyzes \nPairs{} comparisons across \nStudies{} studies, testing sensitivity to metric choice, comparison group, and prediction gap.

Our \textbf{diagnostic framework} draws on studies that vary the information an agent receives. It links four hypotheses about when prediction helps to six reporting recommendations.

%% file: sections/fig_hero.tex
\begin{tikzpicture}[x=1pt,y=-1pt,text=ink,line join=round,line cap=round,
 every node/.style={font=\fontsize{7.2}{8.5}\selectfont,inner sep=0pt,outer sep=0pt,align=center},
 flow/.style={line width=.75pt,-{Stealth[length=3.6pt,width=3.3pt]}}]
\draw[rounded corners=3pt,draw=plum!70,fill=plum!8,line width=.65pt] (0,18) rectangle (60,84);
\node[font=\fontsize{7.4}{8.6}\selectfont\bfseries,text=plum] at (30,26) {Agent state};
\draw[fill=white,draw=plum!40,rounded corners=1.5pt] (4,33) rectangle (56,61);
\node[font=\fontsize{6.4}{7.8}\selectfont,align=left] at (30,47) {In: kitchen\\Has: cold mug\\Goal: hot mug};
\draw[fill=plum!85,draw=plum,rounded corners=1.5pt] (4,65) rectangle (56,79);
\node[font=\fontsize{6.6}{7.8}\selectfont\bfseries,text=white] at (30,72) {Heat the mug};
\draw[flow,blue] (60,42)--(77,25);\draw[flow,goldc] (60,60)--(77,77);
\foreach \yy/\col/\nm/\pr in {4/blue/A/{the mug is hot},56/goldc/B/{the mug is\\in the sink}}{
 \draw[rounded corners=3pt,draw=\col!80,fill=\col!8,line width=.7pt] (77,\yy) rectangle (147,\yy+42);
 \node[font=\fontsize{7.4}{8.6}\selectfont\bfseries,text=\col!85!black] at (112,\yy+8) {World model \nm};
 \draw[fill=white,draw=\col!45,rounded corners=1.5pt] (82,\yy+15) rectangle (142,\yy+37);
 \node[font=\fontsize{6.5}{7.8}\selectfont] at (112,\yy+26) {\pr};}
\draw[flow,blue] (147,25)--(166,25);\draw[flow,goldc] (147,77)--(166,77);
\foreach \yy/\col/\nm/\pr in {4/emerald/A/{\ding{51}\ goal reached},56/coral/B/{\ding{55}\ goal missed}}{
 \draw[rounded corners=3pt,draw=\col!80,fill=\col!8,line width=.7pt] (166,\yy) rectangle (236,\yy+42);
 \node[font=\fontsize{7.4}{8.6}\selectfont\bfseries] at (201,\yy+8) {Agent with model \nm};
 \draw[fill=white,draw=\col!45,rounded corners=1.5pt] (171,\yy+15) rectangle (231,\yy+37);
 \node[font=\fontsize{6.8}{8}\selectfont\bfseries,text=\col!90!black] at (201,\yy+26) {\pr};}
\node[font=\fontsize{7}{8.2}\selectfont] at (112,105) {Prediction score $P$};
\node[font=\fontsize{7}{8.2}\selectfont] at (199,105) {Performance $D$};
\draw[rounded corners=2.5pt,draw=ink!25,fill=ink!3,line width=.5pt] (0,113) rectangle (236,143);
\foreach \yy/\nm/\pa/\pb/\da/\db/\vt/\vc in {121/Phone screens/62.7/48.3/57.4/41.4/{\ding{51}\ agree}/emerald,135/Grid world/72.4/62.1/20/64/{\ding{55}\ disagree}/coral}{
 \node[anchor=west,font=\fontsize{7}{8}\selectfont\bfseries] at (5,\yy) {\nm};
 \node at (98,\yy) {\textcolor{blue}{A \pa}};\node at (127,\yy) {\textcolor{amberc}{B \pb}};
 \node at (163,\yy) {\textcolor{blue}{A \da}};\node at (188,\yy) {\textcolor{amberc}{B \db}};
 \node[anchor=east,font=\fontsize{6.8}{8}\selectfont\bfseries,text=\vc!90!black] at (232.5,\yy) {\phantom{x}};
 \node[font=\fontsize{6.8}{8}\selectfont\bfseries,text=\vc!90!black] at (217,\yy) {\vt};}
\draw[rounded corners=2.5pt,draw=ink,fill=ink,line width=.5pt] (0,147) rectangle (236,161);
\node[font=\fontsize{7.4}{8.6}\selectfont\bfseries,text=white] at (118,154) {Concordance between fidelity and downstream performance};
\end{tikzpicture}

%% file: sections/sec2.tex
\section{Survey Scope and Methodology}
\label{sec:scope}

\paragraph{Scope.}
We include world models that predict action consequences expressible in language, such as text observations, screens, tool outputs, test results, user replies, or symbolic states. These include executable programs generated by language models. We discuss pixel and latent-state predictors for control and robotics separately (Section~\ref{sec:contrast}). We exclude models that predict only value or reward because they provide no account of the resulting state.

\paragraph{Search and screening.}
The literature map covers \mapN{} studies reporting at least one score (Table~\ref{tab:map}). The pooled analysis requires comparable variants with both scores. Two web searches on 30 December 2026 yielded the \emph{first sample} (\firstN{} pooled studies from 132 records opened across 70 queries, Tables~\ref{tab:queries} and~\ref{tab:flow}). For the \emph{second sample}, we screened 309 of the 482 papers listed by \citet{li2026substrates}. Of the 295 accessible papers, \secondN{} qualified (Table~\ref{tab:listflow}). A recall check against 106 papers cited by seven other works identified 16 eligible studies. Of these, 15 were already in the pool and one was added \citep{lehrach2025codegames}. Appendix~\ref{app:search} details coverage and exclusions.

\paragraph{Eligibility and metric selection.}
To compare rankings across variants, we require (R1) a world model within scope, (R2) at least two variants serving the same agent or training a policy from the same checkpoint, (R3) a common scale for comparing predictions with observed outcomes, and (R4) a measure of action selection or task performance. Both scores must be numerical, including for persistence baselines and shuffled targets. The primary measures are the first tabulated per-step prediction metric and single-attempt success in the main results table. Section~\ref{sec:agreement} assesses sensitivity to metric choice. Tables~\ref{tab:studies-first} and~\ref{tab:studies-second} list studies and Table~\ref{tab:ptype} defines targets.

\paragraph{Eligibility reassessment.}
Differences in agents, prompts, planners, or budgets can confound comparisons between world models. We developed the criteria with first-sample results visible. After the initial analysis, we separated comparisons that differed on these factors, removed ineligible variants, and reassessed whether $P$ met R3. Of \screenedN{} studies, \droppedN{} no longer qualified, leaving \nStudies{} (Table~\ref{tab:dropped} also lists four earlier exclusions). Reassessment raised concordance outside proposed-method pairs from \preNoCI{} to \otherCI. Overall estimates were similar (\screenedCI{} and \mainCI).

\paragraph{Measures.}
Within each agent--environment combination (a \emph{cell}), we compare every pair of variants. \emph{Concordance} is the fraction of untied pairs for which $P$ and $D$ favor the same variant. To weight studies equally, we average within cells, across cells within studies, and across studies. We bootstrap whole studies for 95\% intervals, which are imprecise with five or fewer studies. We also test whether the variant with the best $P$ achieves the best $D$. A \emph{proposed-method pair} compares the study's proposed method with an alternative. In \emph{other pairs}, the two variants share the same label (both proposed or both alternatives). For selection among three or more variants, we remove all proposed methods before ranking.

\paragraph{Data extraction and consistency checks.}
The author searched and screened the literature, extracted and coded the data manually, and conducted the analysis. AI tools assisted with drafting, editing, and reference checks. To assess extraction consistency in the first sample, the author compared scores with source tables while the recorded values were visible. For the second sample, two manual extractions by the author agreed exactly on 967 of 978 scores. Three differed by rounding and eight lacked matching model identifiers \citep{wang2026memwm}. Across the author's two manual coding passes, Cohen's kappa ranged from \kLow{} for matched compute to \kHigh{} for model construction (Table~\ref{tab:agreement}). A third reading resolved \nDisputed{} disputed codes. Proposed-method labels agreed for \labSame{} of \labRows{} variants.

%% file: sections/sec3.tex
\section{A Taxonomy of World Models for Language Agents}
\label{sec:uses}

\begin{figure*}[t]
\centering
\input{generated/fig_tree}
\caption{Model construction, use, and domain cover all \mapN{} studies. Prediction metrics cover the \nStudies{} pooled studies. The right column shows study-mean concordance for other pairs with 95\% intervals (Section~\ref{sec:agreement}). The dashed line marks chance. Open circles denote at most three studies. One causal model falls outside the construction categories.}
\label{fig:tree}
\end{figure*}
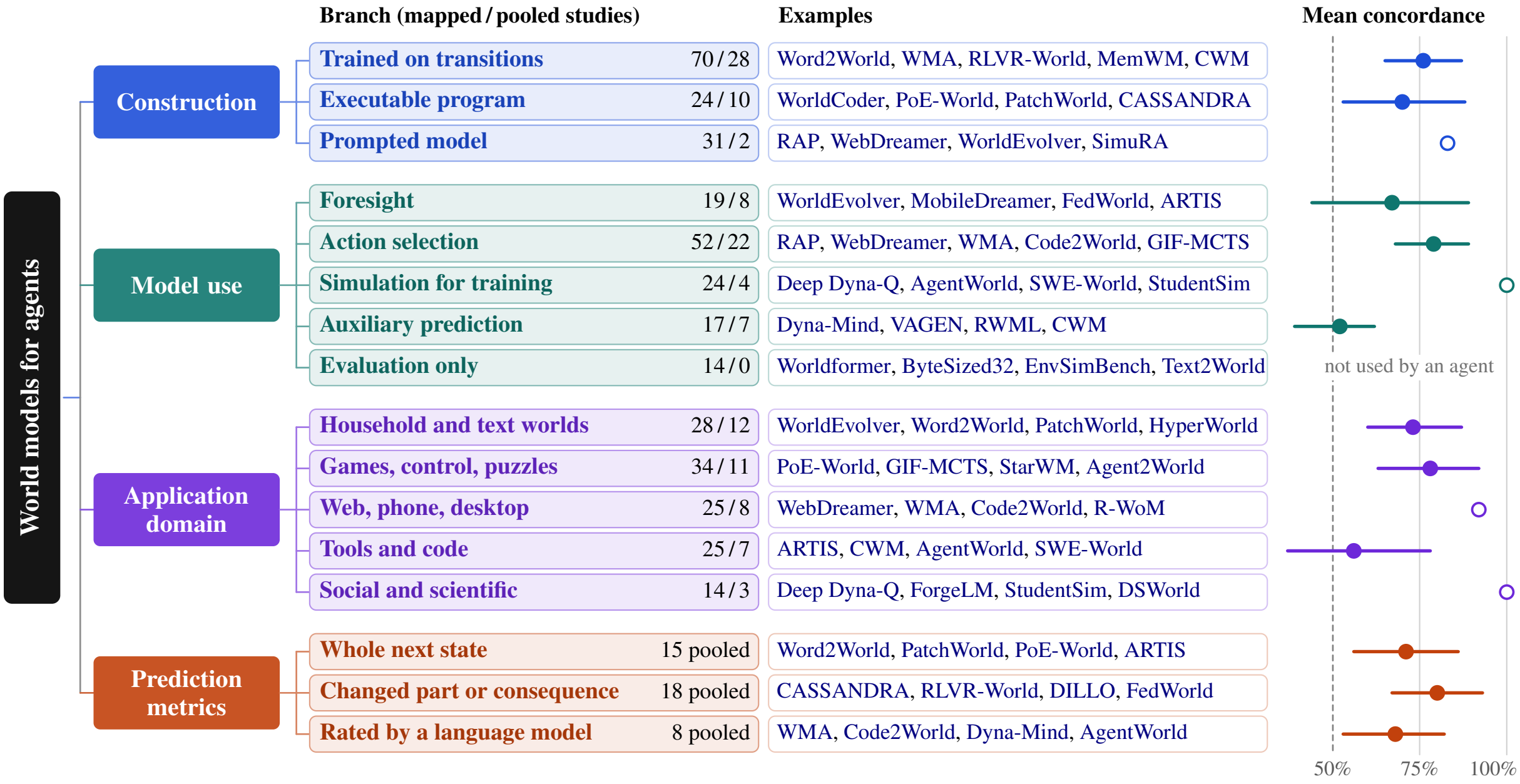

A model's role determines how errors reach the agent (Figure~\ref{fig:tree}). Forecasts can change a decision immediately or shape a policy during training. We group the uses in \citet{li2026substrates} into four categories and compare their evidence across domains (Table~\ref{tab:uses}).

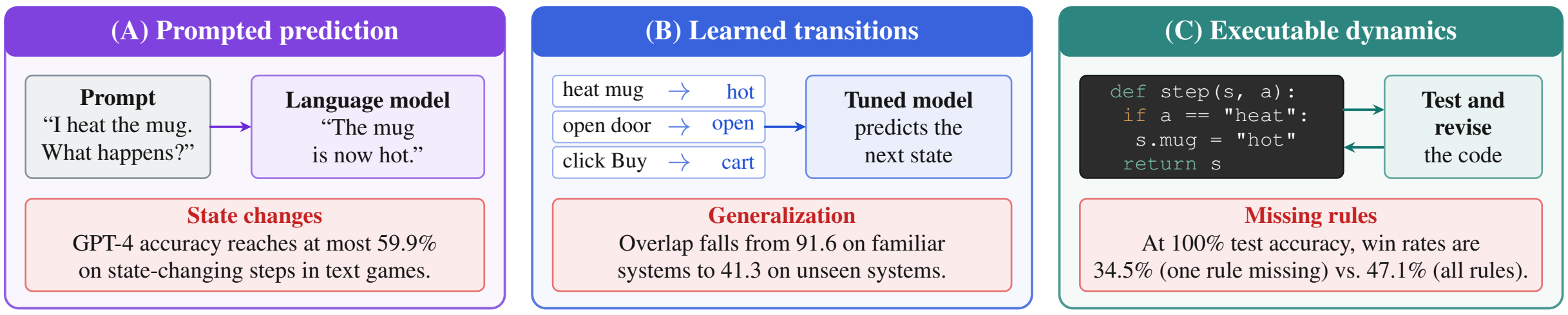
\begin{figure*}[t]
\centering
\input{sections/fig_ways}
\caption{Limits of prediction metrics. (A)~State changes in 31 text games \citep{wang2024bytesized32}. (B)~Transfer to unseen systems with rules provided. A second tuned model scores 50.9 on unseen systems \citep{nair2026enterprise}. (C)~Incomplete rules in a synthetic board game with a fixed planner \citep{martin2026playadequacy}.}
\label{fig:ways}
\end{figure*}

\paragraph{Model construction.}
A \emph{prompted} language model predicts an action's outcome without task-specific training (Figure~\ref{fig:ways}). On one benchmark, prompted models nearly always preserve the state when no change is expected, yet the highest overall accuracy is 42.3\% \citep{liu2026envsimbench}. Retrieved tutorials \citep{mei2025rwom} and rules inferred from past interactions \citep{zhou2025walle2} can reduce some errors. The most common approach, used in 28 of \nStudies{} pooled studies, is a \emph{trained} model fitted to recorded transitions. A \emph{program} encodes the dynamics as code or rules, often generated by a language model and revised after an observed discrepancy or human correction \citep{Tang2024WorldCoder,guan2023leveraging,piriyakulkij2025poeworld}. Programs can simulate transitions exactly at low cost but may omit rare rules.

\paragraph{Foresight.}
The agent receives the prediction in its context and can act on or ignore it \citep{singh2026parallelcode,cao2026mobiledreamer}. An inaccurate forecast can divert the agent from a successful action. In WorldEvolver, forecasts shown without a confidence filter lower success in 19 of 24 comparisons with an agent that has no world model, 15 of them with the authors' versions of two earlier world models and four with their own \citep{Zhang2026WorldEvolver}.

\paragraph{Selection.}
The agent proposes several actions, the model predicts each outcome, and a scorer ranks the actions. This covers simulation on web pages \citep{Gu2024WebDreamer,chae2025wma}, choice among phone actions \citep{koh2026gworld,zheng2026code2world} or candidate programs \citep{zheng2026before}, tree search over predicted states \citep{RAP,dainese2024gifmcts}, and plans simulated before execution \citep{li2026word2world}. A uniform shift in candidate scores preserves their ranking. In deeper searches, shared errors can compound.

\paragraph{Simulation for policy learning.}
The model replaces the environment while a policy is trained. Early dialogue systems used simulated users \citep{peng2018ddq} and a filter for poor simulations \citep{su2018d3q}. More recent work simulates tools, users, and online shopping environments \citep{zuo2026agentworld,naous2026usersim,mao2026errors}. Errors enter the policy's weights and cannot be filtered at decision time.

\paragraph{Auxiliary prediction.}
The policy learns to predict outcomes alongside acting, through an extra loss \citep{wang2025world,lu2026paw}, extra data \citep{yu2026dynamind}, or a reward for correct forecasts \citep{che2026audit}. Additional supervision alone may improve performance, motivating controls with perturbed targets (Section~\ref{sec:training}).

\paragraph{Evidence beyond paired comparisons.}
The \the\numexpr\mapN-\mapPooled\relax{} studies outside the pool (Table~\ref{tab:lines}) highlight issues that concordance alone cannot resolve. Predicting the effects of software edits saved over 60\% of scored runs at similar task success \citep{yu2026harnessworld}. Hidden state remains difficult to predict. Predicted database changes overlapped with observed changes by only 18 to 22\% on average \citep{gupta2026world}. Targeting checks at simulated episodes whose errors most affect learning improved performance over random checks by 2.5 points across three seeds. The 2.0-point gain on the final test was not statistically significant \citep{mao2026errors}.

%% file: generated/fig_tree.tex
\begin{tikzpicture}[x=1pt,y=-1pt,line join=round,line cap=round,every node/.style={font=\fontsize{7.4}{8.6}\selectfont,inner sep=0pt,outer sep=0pt},
 box/.style={rounded corners=2pt,line width=.4pt},edge/.style={line width=.5pt}]
\draw[black!18,line width=.4pt] (425.8,8.8)--(425.8,224.7) (452.0,8.8)--(452.0,224.7);\draw[black!50,line width=.5pt,dash pattern=on 1.6pt off 1.4pt] (399.7,8.8)--(399.7,224.7);
\node[anchor=base,font=\fontsize{6.8}{8}\selectfont\bfseries] at (418,4.5) {Mean concordance};
\node[anchor=base west,font=\fontsize{6.8}{8}\selectfont\bfseries] at (95,4.5) {Branch (mapped\,/\,pooled studies)};\node[anchor=base west,font=\fontsize{6.8}{8}\selectfont\bfseries] at (233,4.5) {Examples};
\node[anchor=north,font=\fontsize{6.2}{7}\selectfont,text=black!65] at (399.7,226.7) {50\%};
\node[anchor=north,font=\fontsize{6.2}{7}\selectfont,text=black!65] at (425.8,226.7) {75\%};
\node[anchor=north,font=\fontsize{6.2}{7}\selectfont,text=black!65] at (448.0,226.7) {100\%};
\draw[edge,blue!70] (18,117.3)--(23,117.3);\draw[edge,black!45] (23,28.4)--(23,206.1);
\fill[ink,rounded corners=2.5pt] (0,55.3) rectangle (17,179.3);\node[rotate=90,text=white,font=\fontsize{8}{9}\selectfont\bfseries] at (8.5,117.3) {World models for agents};
\draw[edge,blue!80] (23,28.4)--(27,28.4);\fill[blue!90,rounded corners=2pt] (27,17.4) rectangle (83,39.4);\node[text=white,align=center,text width=54pt,font=\fontsize{7.4}{8.4}\selectfont\bfseries] at (55,28.4) {Construction};
\draw[edge,blue!65] (83,28.4)--(88,28.4) (88,16.0)--(88,40.8);
\draw[edge,blue!65] (88,16.0)--(92,16.0);\draw[box,draw=blue!50,fill=blue!10] (92,10.6) rectangle (227,21.4);\node[anchor=west,text=blue!85!black,font=\fontsize{7.1}{8}\selectfont\bfseries] at (95,16.0) {\strut Trained on transitions};\node[anchor=east,font=\fontsize{6.8}{8}\selectfont] at (224.5,16.0) {\strut 70\,/\,28};
\draw[box,draw=blue!28,fill=white] (230,10.6) rectangle (380,21.4);\node[anchor=west,font=\fontsize{6.6}{7.6}\selectfont] at (232.5,16.0) {\strut \hyperlink{cite.li2026word2world}{Word2World}, \hyperlink{cite.chae2025wma}{WMA}, \hyperlink{cite.wu2025rlvrworld}{RLVR-World}, \hyperlink{cite.wang2026memwm}{MemWM}, \hyperlink{cite.copet2025cwm}{CWM}};
\draw[blue,line width=1pt] (415.4,16.0)--(438.4,16.0);
\filldraw[draw=blue,fill=blue,line width=.7pt] (426.9,16.0) circle (2pt);
\draw[edge,blue!65] (88,28.4)--(92,28.4);\draw[box,draw=blue!50,fill=blue!10] (92,23.0) rectangle (227,33.8);\node[anchor=west,text=blue!85!black,font=\fontsize{7.1}{8}\selectfont\bfseries] at (95,28.4) {\strut Executable program};\node[anchor=east,font=\fontsize{6.8}{8}\selectfont] at (224.5,28.4) {\strut 24\,/\,10};
\draw[box,draw=blue!28,fill=white] (230,23.0) rectangle (380,33.8);\node[anchor=west,font=\fontsize{6.6}{7.6}\selectfont] at (232.5,28.4) {\strut \hyperlink{cite.Tang2024WorldCoder}{WorldCoder}, \hyperlink{cite.piriyakulkij2025poeworld}{PoE-World}, \hyperlink{cite.bai2026patchworld}{PatchWorld}, \hyperlink{cite.lymperopoulos2026cassandra}{CASSANDRA}};
\draw[blue,line width=1pt] (402.8,28.4)--(439.4,28.4);
\filldraw[draw=blue,fill=blue,line width=.7pt] (420.6,28.4) circle (2pt);
\draw[edge,blue!65] (88,40.8)--(92,40.8);\draw[box,draw=blue!50,fill=blue!10] (92,35.4) rectangle (227,46.2);\node[anchor=west,text=blue!85!black,font=\fontsize{7.1}{8}\selectfont\bfseries] at (95,40.8) {\strut Prompted model};\node[anchor=east,font=\fontsize{6.8}{8}\selectfont] at (224.5,40.8) {\strut 31\,/\,2};
\draw[box,draw=blue!28,fill=white] (230,35.4) rectangle (380,46.2);\node[anchor=west,font=\fontsize{6.6}{7.6}\selectfont] at (232.5,40.8) {\strut \hyperlink{cite.RAP}{RAP}, \hyperlink{cite.Gu2024WebDreamer}{WebDreamer}, \hyperlink{cite.Zhang2026WorldEvolver}{WorldEvolver}, \hyperlink{cite.deng2025simura}{SimuRA}};
\filldraw[draw=blue,fill=white,line width=.7pt] (434.2,40.8) circle (2pt);
\draw[edge,tealc!80] (23,83.5)--(27,83.5);\fill[tealc!90,rounded corners=2pt] (27,72.5) rectangle (83,94.5);\node[text=white,align=center,text width=54pt,font=\fontsize{7.4}{8.4}\selectfont\bfseries] at (55,83.5) {Model use};
\draw[edge,tealc!65] (83,83.5)--(88,83.5) (88,58.7)--(88,108.3);
\draw[edge,tealc!65] (88,58.7)--(92,58.7);\draw[box,draw=tealc!50,fill=tealc!10] (92,53.3) rectangle (227,64.1);\node[anchor=west,text=tealc!85!black,font=\fontsize{7.1}{8}\selectfont\bfseries] at (95,58.7) {\strut Foresight};\node[anchor=east,font=\fontsize{6.8}{8}\selectfont] at (224.5,58.7) {\strut 19\,/\,8};
\draw[box,draw=tealc!28,fill=white] (230,53.3) rectangle (380,64.1);\node[anchor=west,font=\fontsize{6.6}{7.6}\selectfont] at (232.5,58.7) {\strut \hyperlink{cite.Zhang2026WorldEvolver}{WorldEvolver}, \hyperlink{cite.cao2026mobiledreamer}{MobileDreamer}, \hyperlink{cite.hou2026fedworld}{FedWorld}, \hyperlink{cite.zeng2026artis}{ARTIS}};
\draw[tealc,line width=1pt] (393.4,58.7)--(440.5,58.7);
\filldraw[draw=tealc,fill=tealc,line width=.7pt] (417.5,58.7) circle (2pt);
\draw[edge,tealc!65] (88,71.1)--(92,71.1);\draw[box,draw=tealc!50,fill=tealc!10] (92,65.7) rectangle (227,76.5);\node[anchor=west,text=tealc!85!black,font=\fontsize{7.1}{8}\selectfont\bfseries] at (95,71.1) {\strut Action selection};\node[anchor=east,font=\fontsize{6.8}{8}\selectfont] at (224.5,71.1) {\strut 52\,/\,22};
\draw[box,draw=tealc!28,fill=white] (230,65.7) rectangle (380,76.5);\node[anchor=west,font=\fontsize{6.6}{7.6}\selectfont] at (232.5,71.1) {\strut \hyperlink{cite.RAP}{RAP}, \hyperlink{cite.Gu2024WebDreamer}{WebDreamer}, \hyperlink{cite.chae2025wma}{WMA}, \hyperlink{cite.zheng2026code2world}{Code2World}, \hyperlink{cite.dainese2024gifmcts}{GIF-MCTS}};
\draw[tealc,line width=1pt] (418.5,71.1)--(440.5,71.1);
\filldraw[draw=tealc,fill=tealc,line width=.7pt] (430.0,71.1) circle (2pt);
\draw[edge,tealc!65] (88,83.5)--(92,83.5);\draw[box,draw=tealc!50,fill=tealc!10] (92,78.1) rectangle (227,88.9);\node[anchor=west,text=tealc!85!black,font=\fontsize{7.1}{8}\selectfont\bfseries] at (95,83.5) {\strut Simulation for training};\node[anchor=east,font=\fontsize{6.8}{8}\selectfont] at (224.5,83.5) {\strut 24\,/\,4};
\draw[box,draw=tealc!28,fill=white] (230,78.1) rectangle (380,88.9);\node[anchor=west,font=\fontsize{6.6}{7.6}\selectfont] at (232.5,83.5) {\strut \hyperlink{cite.peng2018ddq}{Deep Dyna-Q}, \hyperlink{cite.zuo2026agentworld}{AgentWorld}, \hyperlink{cite.sun2026sweworld}{SWE-World}, \hyperlink{cite.yang2026studentsim}{StudentSim}};
\filldraw[draw=tealc,fill=white,line width=.7pt] (452.0,83.5) circle (2pt);
\draw[edge,tealc!65] (88,95.9)--(92,95.9);\draw[box,draw=tealc!50,fill=tealc!10] (92,90.5) rectangle (227,101.3);\node[anchor=west,text=tealc!85!black,font=\fontsize{7.1}{8}\selectfont\bfseries] at (95,95.9) {\strut Auxiliary prediction};\node[anchor=east,font=\fontsize{6.8}{8}\selectfont] at (224.5,95.9) {\strut 17\,/\,7};
\draw[box,draw=tealc!28,fill=white] (230,90.5) rectangle (380,101.3);\node[anchor=west,font=\fontsize{6.6}{7.6}\selectfont] at (232.5,95.9) {\strut \hyperlink{cite.yu2026dynamind}{Dyna-Mind}, \hyperlink{cite.wang2025vagen}{VAGEN}, \hyperlink{cite.yu2026rwml}{RWML}, \hyperlink{cite.copet2025cwm}{CWM}};
\draw[tealc,line width=1pt] (388.2,95.9)--(412.2,95.9);
\filldraw[draw=tealc,fill=tealc,line width=.7pt] (401.8,95.9) circle (2pt);
\draw[edge,tealc!65] (88,108.3)--(92,108.3);\draw[box,draw=tealc!50,fill=tealc!10] (92,102.9) rectangle (227,113.7);\node[anchor=west,text=tealc!85!black,font=\fontsize{7.1}{8}\selectfont\bfseries] at (95,108.3) {\strut Evaluation only};\node[anchor=east,font=\fontsize{6.8}{8}\selectfont] at (224.5,108.3) {\strut 14\,/\,0};
\draw[box,draw=tealc!28,fill=white] (230,102.9) rectangle (380,113.7);\node[anchor=west,font=\fontsize{6.6}{7.6}\selectfont] at (232.5,108.3) {\strut \hyperlink{cite.ammanabrolu2021worldformer}{Worldformer}, \hyperlink{cite.wang2023bytesized32}{ByteSized32}, \hyperlink{cite.liu2026envsimbench}{EnvSimBench}, \hyperlink{cite.hu2025text2world}{Text2World}};
\node[fill=white,inner sep=1pt,font=\fontsize{6.2}{7}\selectfont,text=black!55] at (422.7,108.3) {not used by an agent};
\draw[edge,plum!80] (23,151.0)--(27,151.0);\fill[plum!90,rounded corners=2pt] (27,140.0) rectangle (83,162.0);\node[text=white,align=center,text width=54pt,font=\fontsize{7.4}{8.4}\selectfont\bfseries] at (55,151.0) {Application domain};
\draw[edge,plum!65] (83,151.0)--(88,151.0) (88,126.2)--(88,175.8);
\draw[edge,plum!65] (88,126.2)--(92,126.2);\draw[box,draw=plum!50,fill=plum!10] (92,120.8) rectangle (227,131.6);\node[anchor=west,text=plum!85!black,font=\fontsize{7.1}{8}\selectfont\bfseries] at (95,126.2) {\strut Household and text worlds};\node[anchor=east,font=\fontsize{6.8}{8}\selectfont] at (224.5,126.2) {\strut 28\,/\,12};
\draw[box,draw=plum!28,fill=white] (230,120.8) rectangle (380,131.6);\node[anchor=west,font=\fontsize{6.6}{7.6}\selectfont] at (232.5,126.2) {\strut \hyperlink{cite.Zhang2026WorldEvolver}{WorldEvolver}, \hyperlink{cite.li2026word2world}{Word2World}, \hyperlink{cite.bai2026patchworld}{PatchWorld}, \hyperlink{cite.zhang2026hyperworld}{HyperWorld}};
\draw[plum,line width=1pt] (410.2,126.2)--(438.4,126.2);
\filldraw[draw=plum,fill=plum,line width=.7pt] (423.8,126.2) circle (2pt);
\draw[edge,plum!65] (88,138.6)--(92,138.6);\draw[box,draw=plum!50,fill=plum!10] (92,133.2) rectangle (227,144.0);\node[anchor=west,text=plum!85!black,font=\fontsize{7.1}{8}\selectfont\bfseries] at (95,138.6) {\strut Games, control, puzzles};\node[anchor=east,font=\fontsize{6.8}{8}\selectfont] at (224.5,138.6) {\strut 34\,/\,11};
\draw[box,draw=plum!28,fill=white] (230,133.2) rectangle (380,144.0);\node[anchor=west,font=\fontsize{6.6}{7.6}\selectfont] at (232.5,138.6) {\strut \hyperlink{cite.piriyakulkij2025poeworld}{PoE-World}, \hyperlink{cite.dainese2024gifmcts}{GIF-MCTS}, \hyperlink{cite.zhang2026starwm}{StarWM}, \hyperlink{cite.hu2025agent2world}{Agent2World}};
\draw[plum,line width=1pt] (413.3,138.6)--(443.6,138.6);
\filldraw[draw=plum,fill=plum,line width=.7pt] (429.0,138.6) circle (2pt);
\draw[edge,plum!65] (88,151.0)--(92,151.0);\draw[box,draw=plum!50,fill=plum!10] (92,145.6) rectangle (227,156.4);\node[anchor=west,text=plum!85!black,font=\fontsize{7.1}{8}\selectfont\bfseries] at (95,151.0) {\strut Web, phone, desktop};\node[anchor=east,font=\fontsize{6.8}{8}\selectfont] at (224.5,151.0) {\strut 25\,/\,8};
\draw[box,draw=plum!28,fill=white] (230,145.6) rectangle (380,156.4);\node[anchor=west,font=\fontsize{6.6}{7.6}\selectfont] at (232.5,151.0) {\strut \hyperlink{cite.Gu2024WebDreamer}{WebDreamer}, \hyperlink{cite.chae2025wma}{WMA}, \hyperlink{cite.zheng2026code2world}{Code2World}, \hyperlink{cite.mei2025rwom}{R-WoM}};
\filldraw[draw=plum,fill=white,line width=.7pt] (443.6,151.0) circle (2pt);
\draw[edge,plum!65] (88,163.4)--(92,163.4);\draw[box,draw=plum!50,fill=plum!10] (92,158.0) rectangle (227,168.8);\node[anchor=west,text=plum!85!black,font=\fontsize{7.1}{8}\selectfont\bfseries] at (95,163.4) {\strut Tools and code};\node[anchor=east,font=\fontsize{6.8}{8}\selectfont] at (224.5,163.4) {\strut 25\,/\,7};
\draw[box,draw=plum!28,fill=white] (230,158.0) rectangle (380,168.8);\node[anchor=west,font=\fontsize{6.6}{7.6}\selectfont] at (232.5,163.4) {\strut \hyperlink{cite.zeng2026artis}{ARTIS}, \hyperlink{cite.copet2025cwm}{CWM}, \hyperlink{cite.zuo2026agentworld}{AgentWorld}, \hyperlink{cite.sun2026sweworld}{SWE-World}};
\draw[plum,line width=1pt] (386.1,163.4)--(429.0,163.4);
\filldraw[draw=plum,fill=plum,line width=.7pt] (406.0,163.4) circle (2pt);
\draw[edge,plum!65] (88,175.8)--(92,175.8);\draw[box,draw=plum!50,fill=plum!10] (92,170.4) rectangle (227,181.2);\node[anchor=west,text=plum!85!black,font=\fontsize{7.1}{8}\selectfont\bfseries] at (95,175.8) {\strut Social and scientific};\node[anchor=east,font=\fontsize{6.8}{8}\selectfont] at (224.5,175.8) {\strut 14\,/\,3};
\draw[box,draw=plum!28,fill=white] (230,170.4) rectangle (380,181.2);\node[anchor=west,font=\fontsize{6.6}{7.6}\selectfont] at (232.5,175.8) {\strut \hyperlink{cite.peng2018ddq}{Deep Dyna-Q}, \hyperlink{cite.li2026forgelm}{ForgeLM}, \hyperlink{cite.yang2026studentsim}{StudentSim}, \hyperlink{cite.yang2026dsworld}{DSWorld}};
\filldraw[draw=plum,fill=white,line width=.7pt] (452.0,175.8) circle (2pt);
\draw[edge,amberc!80] (23,206.1)--(27,206.1);\fill[amberc!90,rounded corners=2pt] (27,195.1) rectangle (83,217.1);\node[text=white,align=center,text width=54pt,font=\fontsize{7.4}{8.4}\selectfont\bfseries] at (55,206.1) {Prediction metrics};
\draw[edge,amberc!65] (83,206.1)--(88,206.1) (88,193.7)--(88,218.5);
\draw[edge,amberc!65] (88,193.7)--(92,193.7);\draw[box,draw=amberc!50,fill=amberc!10] (92,188.3) rectangle (227,199.1);\node[anchor=west,text=amberc!85!black,font=\fontsize{7.1}{8}\selectfont\bfseries] at (95,193.7) {\strut Whole next state};\node[anchor=east,font=\fontsize{6.8}{8}\selectfont] at (224.5,193.7) {\strut 15 pooled};
\draw[box,draw=amberc!28,fill=white] (230,188.3) rectangle (380,199.1);\node[anchor=west,font=\fontsize{6.6}{7.6}\selectfont] at (232.5,193.7) {\strut \hyperlink{cite.li2026word2world}{Word2World}, \hyperlink{cite.bai2026patchworld}{PatchWorld}, \hyperlink{cite.piriyakulkij2025poeworld}{PoE-World}, \hyperlink{cite.zeng2026artis}{ARTIS}};
\draw[amberc,line width=1pt] (406.0,193.7)--(437.4,193.7);
\filldraw[draw=amberc,fill=amberc,line width=.7pt] (421.7,193.7) circle (2pt);
\draw[edge,amberc!65] (88,206.1)--(92,206.1);\draw[box,draw=amberc!50,fill=amberc!10] (92,200.7) rectangle (227,211.5);\node[anchor=west,text=amberc!85!black,font=\fontsize{7.1}{8}\selectfont\bfseries] at (95,206.1) {\strut Changed part or consequence};\node[anchor=east,font=\fontsize{6.8}{8}\selectfont] at (224.5,206.1) {\strut 18 pooled};
\draw[box,draw=amberc!28,fill=white] (230,200.7) rectangle (380,211.5);\node[anchor=west,font=\fontsize{6.6}{7.6}\selectfont] at (232.5,206.1) {\strut \hyperlink{cite.lymperopoulos2026cassandra}{CASSANDRA}, \hyperlink{cite.wu2025rlvrworld}{RLVR-World}, \hyperlink{cite.pappa2026dillo}{DILLO}, \hyperlink{cite.hou2026fedworld}{FedWorld}};
\draw[amberc,line width=1pt] (417.5,206.1)--(444.7,206.1);
\filldraw[draw=amberc,fill=amberc,line width=.7pt] (431.1,206.1) circle (2pt);
\draw[edge,amberc!65] (88,218.5)--(92,218.5);\draw[box,draw=amberc!50,fill=amberc!10] (92,213.1) rectangle (227,223.9);\node[anchor=west,text=amberc!85!black,font=\fontsize{7.1}{8}\selectfont\bfseries] at (95,218.5) {\strut Rated by a language model};\node[anchor=east,font=\fontsize{6.8}{8}\selectfont] at (224.5,218.5) {\strut 8 pooled};
\draw[box,draw=amberc!28,fill=white] (230,213.1) rectangle (380,223.9);\node[anchor=west,font=\fontsize{6.6}{7.6}\selectfont] at (232.5,218.5) {\strut \hyperlink{cite.chae2025wma}{WMA}, \hyperlink{cite.zheng2026code2world}{Code2World}, \hyperlink{cite.yu2026dynamind}{Dyna-Mind}, \hyperlink{cite.zuo2026agentworld}{AgentWorld}};
\draw[amberc,line width=1pt] (402.8,218.5)--(433.2,218.5);
\filldraw[draw=amberc,fill=amberc,line width=.7pt] (418.5,218.5) circle (2pt);
\end{tikzpicture}

%% file: sections/fig_ways.tex
\begin{tikzpicture}[x=1pt,y=-1pt,text=ink,line join=round,line cap=round,
 every node/.style={font=\fontsize{6.8}{8}\selectfont,inner sep=0pt,outer sep=0pt,align=center},
 flow/.style={line width=.7pt,-{Stealth[length=3.4pt,width=3.1pt]}}]
\newcommand{\waypanel}[4]{\draw[rounded corners=4pt,draw=#3!75,fill=#3!4,line width=.7pt] (#1,0) rectangle (#2,88);\fill[#3!88,rounded corners=3pt] (#1,0) rectangle (#2,14.5);\node[font=\fontsize{8}{9}\selectfont\bfseries,text=white] at ({(#1+#2)/2},7.4) {#4};}
\newcommand{\waybox}[6]{\draw[rounded corners=2pt,draw=#5!65,fill=#5!9,line width=.5pt] (#1,#2) rectangle (#3,#4);\node at ({(#1+#3)/2},{(#2+#4)/2}) {#6};}
\waypanel{0}{146}{plum}{(A) Prompted prediction}
\waybox{6}{20}{60}{50}{slatec}{\textbf{Prompt}\\``I heat the mug.\\What happens?''}
\draw[flow,plum] (60,35)--(72,35);
\waybox{72}{20}{140}{50}{plum}{\textbf{Language model}\\``The mug\\is now hot.''}
\waybox{6}{56}{140}{83}{coral}{\textcolor{coral!90!black}{\textbf{State changes}}\\GPT-4 accuracy reaches at most 59.9\%\\on state-changing steps in text games.}
\waypanel{154}{300}{blue}{(B) Learned transitions}
\begin{scope}[every node/.append style={font=\fontsize{6.4}{7.4}\selectfont}]
\foreach \yy/\a/\b in {20/heat mug/hot,30.4/open door/open,40.8/click Buy/cart}{\draw[fill=white,draw=blue!45,rounded corners=1.2pt] (160,\yy) rectangle (222,\yy+9.2);\node[anchor=west] at (163,\yy+4.6) {\a};\node[anchor=east,text=blue] at (219,\yy+4.6) {\b};\draw[blue!70,line width=.4pt,->] (194,\yy+4.6)--(200,\yy+4.6);}
\end{scope}
\draw[flow,blue] (222,35)--(234,35);
\waybox{234}{20}{294}{50}{blue}{\textbf{Tuned model}\\predicts the\\next state}
\waybox{160}{56}{294}{83}{coral}{\textcolor{coral!90!black}{\textbf{Generalization}}\\Overlap falls from 91.6 on familiar\\systems to 41.3 on unseen systems.}
\waypanel{308}{455}{tealc}{(C) Executable dynamics}
\draw[rounded corners=2pt,fill=ink!90,draw=ink] (314,20) rectangle (391,50);
\node[font=\fontsize{6.1}{7}\selectfont\ttfamily,align=left,text=white] at (352,35) {\textcolor{emerald!50}{def} step(s, a):\\~\textcolor{goldc!65}{if} a == "heat":\\~~s.mug = "hot"\\~\textcolor{emerald!50}{return} s};
\draw[flow,tealc] (391,30)--(403,30);\draw[flow,tealc] (403,41)--(391,41);
\waybox{403}{20}{449}{50}{tealc}{\textbf{Test and}\\\textbf{revise}\\the code}
\waybox{314}{56}{449}{83}{coral}{\textcolor{coral!90!black}{\textbf{Missing rules}}\\At 100\% test accuracy, win rates are\\34.5\% (one rule missing) vs.\ 47.1\% (all rules).}
\end{tikzpicture}

%% file: sections/sec4.tex
\section{Predictive Fidelity and Decision Performance}
\label{sec:agreement}

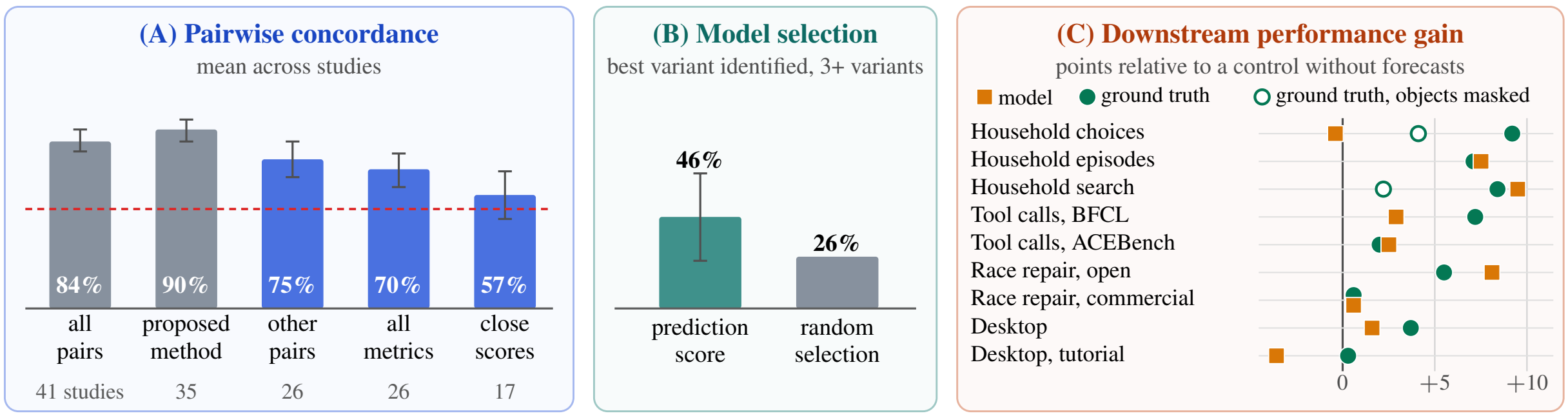
\begin{figure*}[t]
\centering
\input{generated/fig_answers}
\caption{(A)~Mean study-level concordance. The three rightmost bars exclude proposed-method pairs and show the primary estimate, the average over eligible metric combinations, and the estimate for gaps below ten percentage points. The dashed line marks chance. (B)~Selection among at least three eligible variants (\pickN{} studies). Intervals in A and B are 95\% confidence intervals from resampling studies. (C)~Performance gains over controls without forecasts in five studies (Section~\ref{sec:when}, Tables~\ref{tab:slices} and~\ref{tab:foresight}).}
\label{fig:results}
\end{figure*}

\paragraph{Concordance by comparison group.}
Across \nPairs{} pairs in \nStudies{} studies, rankings agree in \nConc, reverse in \nDisc, and tie on at least one measure in \the\numexpr\nTieP+\nTieD\relax. Mean concordance is \mainCI{} overall and \ownCI{} for proposed-method pairs (Figure~\ref{fig:results}A). The proposed method leads on $P$ in \ownWinPC{} and on $D$ in \ownWinDC. In \zeroN{} of \ownExpN{} studies it leads in every comparison on at least one measure, limiting the possible disagreement (Appendix~\ref{app:pool}). High concordance in this group can therefore obscure poor discrimination among alternatives. For other pairs, mean concordance is \otherCI{} across \otherN{} studies. Pooling pairs directly gives \otherRaw{} (\otherConc{} agreements and \otherDisc{} reversals).

\paragraph{Robustness of concordance estimates.}
For other pairs, concordance is \otherFirstCI{} in the first sample and \otherSecondCI{} in the second. To assess the influence of individual studies, we omit each in turn. Estimates range from \looLo{} to \looHi. Four studies each contribute only one untied pair, always concordant. Omitting all four yields \noOneCI. Concordance is \tieNoCI{} with half credit for ties and \noXCI{} without the three studies that measure $P$ and $D$ on different tasks or datasets. By authorship, concordance is \extCI{} when the study authors developed neither variant, \mixCI{} for one, and \selfCI{} for both (Table~\ref{tab:slices}).

\paragraph{Metric sensitivity.}
The choice of a single metric for each of $P$ and $D$ can affect concordance. For the same pairs, the mean across all \msNoComb{} eligible metric combinations is \msNoAverageCI. Choosing the least or most concordant combination in each study gives \msNoLowestCI{} and \msNoHighestCI, respectively. The primary value of \otherC{} lies near the upper end of this range.

\paragraph{Small prediction gaps.}
When prediction scores differ by fewer than 10 percentage points, concordance in the other pairs is \otherCloseCI{} (\otherCloseConc{} agreements and \otherCloseDisc{} reversals, \otherCloseN{} studies). With wider gaps it is \otherWideCI. The \wideCloseN{} studies with both gap sizes show a similar pattern (\closeInC{} and \wideInC). Because scales vary, we also split at each study’s median gap. The difference is \ownMedCI, so the ten-point cutoff may not generalize. Limited trials can obscure the association. We estimate how often repeated trials would reproduce the ranking by $D$. In the \yCloseN{} studies with small gaps and known trial counts, estimated repeatability is \yCloseRe{} and observed concordance is \yCloseOb. Over all other pairs in the \noiseNoN{} studies with known trial counts the two figures are equal (\noiseNoC{} and \noiseNoObs).

\paragraph{Selection among multiple variants.}
Correctly ranking two weak variants contributes to concordance even if the metric fails to identify the strongest variant. When at least three variants remain after removing proposed methods, the variant with the best $P$ achieves the best $D$ in \multiNoTop{} of cases versus \multiNoChance{} by chance (difference \pickDiffCI, Figure~\ref{fig:results}B). The mean loss relative to the best variant is \pickRegCI{} of the observed performance range.

\paragraph{Between-study heterogeneity.}
Three studies account for 62\% of all pairs, which is why we weight by study. A beta-binomial model estimates mean concordance for other pairs at \modNoCI, and implies that about one new study in ten would fall below \modNoTenth. Concordance is lower in studies with more pairs (Figure~\ref{fig:details}), a pattern consistent with selective reporting of successes in small studies. The pattern is less clear for other pairs.

\paragraph{Ranking reversals.}
\lowN{} studies have a concordance of .70 or less and account for \lowDisc{} of the \nDisc{} reversals. Their failure modes vary (Table~\ref{tab:low}). In six studies, the metric omits information relevant to the decision, such as rare terminal states associated with rewards \citep{dainese2024gifmcts}. PatchWorld, the largest study, reports a rank correlation of only .07 between token overlap and success across ten text interfaces \citep{bai2026patchworld}. In two studies, most reversals involve similar prediction scores, with 7 exceptions among 21 reversals in one study. In two others, agents encounter infeasible actions \citep{che2026audit} or gain no new information from forecasts. One study remains unexplained.

\paragraph{Uncertainty in decision outcomes.}
To assess how precisely the downstream differences are estimated, we examine the \resWithN{} untied pairs with known trial counts. Only \resN{} differ in $D$ by at least 1.96 standard errors, treating trials as independent. Of these, \resConc{} are concordant and \resDisc{} are reversals. PatchWorld accounts for \resPatch{} of the \resDisc{} reversals. Restricting the analysis to other pairs outside PatchWorld leaves \resNxConc{} agreements and \resNxDisc{} reversals across \resNxN{} studies.

\paragraph{Performance without forecasts.}
In \noneNoN{} studies, the same agent also runs without a world model. Among variants excluding the proposed method, the best predictor outperforms this baseline in \noneNoBest{} of \noneNoCells{} cells and the worst in \noneNoWorst. Even a correct ranking can select a model that harms performance.

\paragraph{Shared model capabilities.}
Shared capabilities could improve both scores. Concordance persists when both world models share a backbone (\bbSameNoCI, against \bbOtherNoCI{} for different backbones), but variants on one backbone still differ in training and data. Across uses, concordance is lowest for auxiliary training (Figure~\ref{fig:tree}), but that group has only \uAuxNoN{} studies, and a joint model shows no clear effect of use (Appendix~\ref{app:pool}).

%% file: generated/fig_answers.tex
\begin{tikzpicture}[x=1pt,y=-1pt,line join=round,every node/.style={font=\fontsize{7}{8}\selectfont,inner sep=0pt,outer sep=0pt}]
\draw[rounded corners=4pt,draw=blue!40,fill=blue!3,line width=.55pt] (0,0) rectangle (166,118);\node[anchor=base,font=\fontsize{8}{9}\selectfont\bfseries,text=blue!90!black] at (83.0,10.5) {(A) Pairwise concordance};\node[anchor=base,font=\fontsize{6.8}{8}\selectfont,text=black!70] at (83.0,19.5) {mean across studies};
\fill[slatec!65,rounded corners=.8pt] (13.0,39.3) rectangle (31.0,88);
\draw[ink!75,line width=.6pt] (22.0,42.2)--(22.0,35.8) (20.0,42.2)--(24.0,42.2) (20.0,35.8)--(24.0,35.8);
\node[anchor=south,font=\fontsize{7}{8}\selectfont] at (22.0,34.2) {};
\node[text=white,font=\fontsize{7}{8}\selectfont\bfseries] at (22,81) {84\%};\node[anchor=north,align=center] at (22,89) {\strut all\\pairs\strut};\node[anchor=base,font=\fontsize{6.4}{7}\selectfont,text=black!65] at (22,114.4) {41 studies};
\fill[slatec!65,rounded corners=.8pt] (44.0,35.8) rectangle (62.0,88);
\draw[ink!75,line width=.6pt] (53.0,39.3)--(53.0,32.9) (51.0,39.3)--(55.0,39.3) (51.0,32.9)--(55.0,32.9);
\node[anchor=south,font=\fontsize{7}{8}\selectfont] at (53.0,31.3) {};
\node[text=white,font=\fontsize{7}{8}\selectfont\bfseries] at (53,81) {90\%};\node[anchor=north,align=center] at (53,89) {\strut proposed\\method\strut};\node[anchor=base,font=\fontsize{6.4}{7}\selectfont,text=black!65] at (53,114.4) {35};
\fill[blue!80,rounded corners=.8pt] (75.0,44.5) rectangle (93.0,88);
\draw[ink!75,line width=.6pt] (84.0,49.7)--(84.0,39.3) (82.0,49.7)--(86.0,49.7) (82.0,39.3)--(86.0,39.3);
\node[anchor=south,font=\fontsize{7}{8}\selectfont] at (84.0,37.7) {};
\node[text=white,font=\fontsize{7}{8}\selectfont\bfseries] at (84,81) {75\%};\node[anchor=north,align=center] at (84,89) {\strut other\\pairs\strut};\node[anchor=base,font=\fontsize{6.4}{7}\selectfont,text=black!65] at (84,114.4) {26};
\fill[blue!80,rounded corners=.8pt] (106.0,47.4) rectangle (124.0,88);
\draw[ink!75,line width=.6pt] (115.0,52.6)--(115.0,42.8) (113.0,52.6)--(117.0,52.6) (113.0,42.8)--(117.0,42.8);
\node[anchor=south,font=\fontsize{7}{8}\selectfont] at (115.0,41.2) {};
\node[text=white,font=\fontsize{7}{8}\selectfont\bfseries] at (115,81) {70\%};\node[anchor=north,align=center] at (115,89) {\strut all\\metrics\strut};\node[anchor=base,font=\fontsize{6.4}{7}\selectfont,text=black!65] at (115,114.4) {26};
\fill[blue!80,rounded corners=.8pt] (137.0,54.9) rectangle (155.0,88);
\draw[ink!75,line width=.6pt] (146.0,61.9)--(146.0,48.0) (144.0,61.9)--(148.0,61.9) (144.0,48.0)--(148.0,48.0);
\node[anchor=south,font=\fontsize{7}{8}\selectfont] at (146.0,46.4) {};
\node[text=white,font=\fontsize{7}{8}\selectfont\bfseries] at (146,81) {57\%};\node[anchor=north,align=center] at (146,89) {\strut close\\scores\strut};\node[anchor=base,font=\fontsize{6.4}{7}\selectfont,text=black!65] at (146,114.4) {17};
\draw[coral,line width=.7pt,dash pattern=on 2pt off 1.5pt] (6,59.0)--(160,59.0);
\draw[ink!70,line width=.6pt] (6,88)--(160,88);
\draw[rounded corners=4pt,draw=tealc!40,fill=tealc!3,line width=.55pt] (172,0) rectangle (272,118);\node[anchor=base,font=\fontsize{8}{9}\selectfont\bfseries,text=tealc!90!black] at (222.0,10.5) {(B) Model selection};\node[anchor=base,font=\fontsize{6.8}{8}\selectfont,text=black!70] at (222.0,19.5) {best variant identified, 3+ variants};
\fill[tealc!80,rounded corners=.8pt] (191.0,61.3) rectangle (215.0,88);
\draw[ink!75,line width=.6pt] (203.0,74.1)--(203.0,48.6) (201.0,74.1)--(205.0,74.1) (201.0,48.6)--(205.0,48.6);
\node[anchor=south,font=\fontsize{7}{8}\selectfont\bfseries] at (203.0,47.0) {46\%};
\node[anchor=north,align=center] at (203,90) {\strut prediction\\score\strut};
\fill[slatec!65,rounded corners=.8pt] (231.0,72.9) rectangle (255.0,88);
\node[anchor=south,font=\fontsize{7}{8}\selectfont\bfseries] at (243.0,71.3) {26\%};
\node[anchor=north,align=center] at (243,90) {\strut random\\selection\strut};
\draw[ink!70,line width=.6pt] (178,88)--(266,88);
\draw[rounded corners=4pt,draw=amberc!40,fill=amberc!3,line width=.55pt] (278,0) rectangle (455,118);\node[anchor=base,font=\fontsize{8}{9}\selectfont\bfseries,text=amberc!90!black] at (366.5,10.5) {(C) Downstream performance gain};\node[anchor=base,font=\fontsize{6.8}{8}\selectfont,text=black!70] at (366.5,19.5) {points relative to a control without forecasts};
\draw[ink!75,line width=.6pt] (390.5,32.5)--(390.5,106.3);\node[anchor=north,font=\fontsize{6.4}{7}\selectfont,text=black!70] at (390.5,107.3) {0};
\draw[black!18,line width=.4pt] (417.4,32.5)--(417.4,106.3);\node[anchor=north,font=\fontsize{6.4}{7}\selectfont,text=black!70] at (417.4,107.3) {$+$5};
\draw[black!18,line width=.4pt] (444.3,32.5)--(444.3,106.3);\node[anchor=north,font=\fontsize{6.4}{7}\selectfont,text=black!70] at (444.3,107.3) {$+$10};
\node[anchor=west,font=\fontsize{6.7}{7.6}\selectfont] at (282,37.0) {\strut Household choices};\draw[black!12,line width=.4pt] (366,37.0)--(452,37.0);
\filldraw[draw=emerald!80!black,fill=white,line width=.8pt] (412.6,37.0) circle (2.1pt);
\filldraw[draw=white,fill=emerald!80!black,line width=.35pt] (440.0,37.0) circle (2.5pt);
\filldraw[draw=white,fill=goldc,line width=.35pt] (386.1,34.7) rectangle (390.7,39.3);
\node[anchor=west,font=\fontsize{6.7}{7.6}\selectfont] at (282,45.1) {\strut Household episodes};\draw[black!12,line width=.4pt] (366,45.1)--(452,45.1);
\filldraw[draw=white,fill=emerald!80!black,line width=.35pt] (428.7,45.1) circle (2.5pt);
\filldraw[draw=white,fill=goldc,line width=.35pt] (428.6,42.8) rectangle (433.2,47.4);
\node[anchor=west,font=\fontsize{6.7}{7.6}\selectfont] at (282,53.2) {\strut Household search};\draw[black!12,line width=.4pt] (366,53.2)--(452,53.2);
\filldraw[draw=emerald!80!black,fill=white,line width=.8pt] (402.4,53.2) circle (2.1pt);
\filldraw[draw=white,fill=emerald!80!black,line width=.35pt] (435.7,53.2) circle (2.5pt);
\filldraw[draw=white,fill=goldc,line width=.35pt] (439.3,50.9) rectangle (443.9,55.5);
\node[anchor=west,font=\fontsize{6.7}{7.6}\selectfont] at (282,61.3) {\strut Tool calls, BFCL};\draw[black!12,line width=.4pt] (366,61.3)--(452,61.3);
\filldraw[draw=white,fill=emerald!80!black,line width=.35pt] (429.2,61.3) circle (2.5pt);
\filldraw[draw=white,fill=goldc,line width=.35pt] (403.8,59.0) rectangle (408.4,63.6);
\node[anchor=west,font=\fontsize{6.7}{7.6}\selectfont] at (282,69.4) {\strut Tool calls, ACEBench};\draw[black!12,line width=.4pt] (366,69.4)--(452,69.4);
\filldraw[draw=white,fill=emerald!80!black,line width=.35pt] (401.3,69.4) circle (2.5pt);
\filldraw[draw=white,fill=goldc,line width=.35pt] (401.7,67.1) rectangle (406.3,71.7);
\node[anchor=west,font=\fontsize{6.7}{7.6}\selectfont] at (282,77.5) {\strut Race repair, open};\draw[black!12,line width=.4pt] (366,77.5)--(452,77.5);
\filldraw[draw=white,fill=emerald!80!black,line width=.35pt] (420.1,77.5) circle (2.5pt);
\filldraw[draw=white,fill=goldc,line width=.35pt] (431.8,75.2) rectangle (436.4,79.8);
\node[anchor=west,font=\fontsize{6.7}{7.6}\selectfont] at (282,85.6) {\strut Race repair, commercial};\draw[black!12,line width=.4pt] (366,85.6)--(452,85.6);
\filldraw[draw=white,fill=emerald!80!black,line width=.35pt] (393.7,84.1) circle (2.5pt);
\filldraw[draw=white,fill=goldc,line width=.35pt] (391.4,84.8) rectangle (396.0,89.4);
\node[anchor=west,font=\fontsize{6.7}{7.6}\selectfont] at (282,93.7) {\strut Desktop};\draw[black!12,line width=.4pt] (366,93.7)--(452,93.7);
\filldraw[draw=white,fill=emerald!80!black,line width=.35pt] (410.4,93.7) circle (2.5pt);
\filldraw[draw=white,fill=goldc,line width=.35pt] (396.8,91.4) rectangle (401.4,96.0);
\node[anchor=west,font=\fontsize{6.7}{7.6}\selectfont] at (282,101.8) {\strut Desktop, tutorial};\draw[black!12,line width=.4pt] (366,101.8)--(452,101.8);
\filldraw[draw=white,fill=emerald!80!black,line width=.35pt] (392.1,101.8) circle (2.5pt);
\filldraw[draw=white,fill=goldc,line width=.35pt] (368.9,99.5) rectangle (373.5,104.1);
\filldraw[draw=white,fill=goldc,line width=.35pt] (283.7,24.0) rectangle (288.3,28.6);\node[anchor=west,font=\fontsize{6.4}{7}\selectfont] at (290,26.3) {model};
\filldraw[draw=white,fill=emerald!80!black,line width=.35pt] (316.0,26.3) circle (2.5pt);\node[anchor=west,font=\fontsize{6.4}{7}\selectfont] at (320,26.3) {ground truth};
\filldraw[draw=emerald!80!black,fill=white,line width=.8pt] (367.0,26.3) circle (2.1pt);\node[anchor=west,font=\fontsize{6.4}{7}\selectfont] at (371,26.3) {ground truth, objects masked};
\end{tikzpicture}

%% file: sections/sec_domains.tex
\section{Prediction Targets and Evaluation Metrics}
\label{sec:domains}

Concordance across all pairs ranges from \dGameC{} in games to \dScreenC{} on web, phone, and desktop interfaces. Only \dScreenNoN{} of the \dScreenN{} interface studies contribute comparisons outside the proposed-method group (Table~\ref{tab:domains}). Three types of prediction metric recur across domains (Table~\ref{tab:ptype}).

\paragraph{Whole states.}
In \kWholeN{} pooled studies, researchers compare predicted and observed states using exact match, token overlap, or embedding similarity. Concordance for other pairs is \kWholeNo{} (\kWholeNoN{} studies). High overlap can mask an error in a decisive detail. Word2World fine-tunes two backbones to accuracies that differ by a fraction of a point on some tasks. When actions chosen inside the model are replayed in the real environment, the more accurate predictor yields higher downstream performance in only 15 of 28 cells \citep{li2026word2world}.

\paragraph{State components and outcomes.}
Another \kPartN{} studies score the changed element, a test result, or the next decision of a user, with concordance of \kPartNo{} (\kPartNoN{} studies). A narrow target can also omit decisive information. In one management game, three versions of a CASSANDRA model predict every deterministic category correctly, yet planners that use them survive in 29\%, 47\%, and 95\% of runs. Prediction errors for stochastic variables rank the three models in the same order as survival rates but differ by at most .006 \citep{lymperopoulos2026cassandra}. In the Code World Model, training on execution traces raises output prediction accuracy on short programs from 44.6\% to 73.9\%, while the share of repository issues that it resolves stays at about 18\% \citep{copet2025cwm}. Evaluating the two outcomes on different tasks may obscure a within-task association.

\paragraph{Ratings.}
The remaining \kJudgedN{} studies use language models to rate forecasts, allowing variation in wording. Concordance for other pairs is \kJudgedNo{} across just \kJudgedNoN{} studies. Plausibility can conceal missing evidence. People judged 86\% of 3,000 predicted web states plausible, yet on the unsafe cases the same models recovered less than 40\% of the decisive evidence \citep{hu2026safety}.

Because tasks and agents also vary across studies, the observed differences in concordance cannot establish which metric is superior. We recommend separate scores for state changes and rare events. To test whether the missing information matters, we next examine interventions on the forecast.

%% file: sections/sec5.tex
\section{Conditions for Useful Predictions}
\label{sec:when}

Intervention studies vary what the agent sees or how it uses a forecast (Table~\ref{tab:evid}). We define the \emph{value of foresight} as performance with ground-truth outcomes minus performance with a control that reranks, votes, or revises without a forecast. This quantity is related to the value of perfect information \citep{Howard1966} and depends on the task, agent, interface, and budget. It can reflect both the action's effect and previously hidden information revealed by acting.

\paragraph{1. Value of foresight.}
Five studies compare ground-truth outcomes with controls using similar computational effort across \forN{} agent configurations (Table~\ref{tab:foresight}, Figure~\ref{fig:results}C). Providing ground-truth outcomes improves performance in \forTrueUp{} configurations. The median gain is \forTrue{} points (range \forMin{} to \forMax). Configurations within a study are dependent. Household tasks illustrate the distinction between predicting an effect and revealing hidden information. For individual decisions, the mean gain falls from \trChoice{} to \mkChoice{} points when newly revealed objects are masked \citep{chen2026selfsim}. In household search, gains are \trSearch{} and \mkSearch{} points, respectively, but the study does not specify which action list the masked condition uses \citep{gao2026wmppo}. Commercial models that repair data races gain at most one point from ground-truth race reports, while open models gain more \citep{singh2026parallelcode}. On desktop tasks, two-step lookahead adds about four points and one step adds little. With tutorials, neither significantly improves on the control \citep{nguyen2026computeruse}.

\paragraph{Forecast format.}
The main world model in each study outperforms the control in \forUp{} of \forN{} configurations and underperforms it in \forDown{} (median gain \forFore{} points). In \forRowGe{} of the nine rows with both conditions in Table~\ref{tab:foresight}, performance with a model forecast matches or exceeds performance with ground truth. Differences of at most 2.6 points may reflect sampling noise. Forecast format may also matter. In data race repair, the authors suggest that the reasoning accompanying a predicted verdict may help more than a correct verdict alone \citep{singh2026parallelcode}.

\paragraph{2. Ability to use forecasts.}
A stronger judge or a fixed decision rule could test whether an agent overlooks useful information in the same forecast. Three studies provide partial evidence. On the desktop tasks, the judge sometimes fails to recognize task completion \citep{nguyen2026computeruse}. \citet{qian2026foresight} offer agents an exact copy of the environment as an optional tool. Success falls in 21 of 36 combinations and rises in 10, although the study lacks a control with matched computational effort. With mandatory tool use, success falls in 29 and rises in one. \citet{zhao2026guardrails} pass risk forecasts to four agents. Advisory forecasts improve adherence to safety rules in two agents. Requiring revision improves adherence in all four, although three complete fewer tasks.

\paragraph{3. Preservation of action rankings.}
Prediction errors can change the ranking of candidate actions. Models often predict success for actions that fail. In a household task, correcting only whether each action succeeds raises accuracy by 2.1 to 5.2 points across three models, recovering most of the gain from ground truth with newly revealed objects masked. A prompt that reduces false predictions of success from 86\% to 32\% in one model yields no net gain because it also rejects feasible actions \citep{chen2026selfsim}. For software changes, action-ranking accuracy correlates more strongly with regret than the F1 score for identifying components that fail ($-.93$ versus $-.56$ by rank), although ranking accuracy and regret measure closely related outcomes \citep{su2026software}. In PatchWorld, action comparisons predict success no better than token overlap \citep{bai2026patchworld}. Only \cOrder{} of \nStudies{} pooled studies fully assess action rankings. Errors can accumulate over longer horizons \citep{fang2025webevolver}, yet most studies evaluate one-step predictions (\hOneN) and measure downstream performance over entire episodes (\dLoopN).

\paragraph{4. Contribution of predictive information.}
\phantomsection\label{sec:training}
Gains may reflect the scorer, additional data, or forecast format. Shuffling forecasts across candidate actions reduces household decision accuracy by 5 to 8 points relative to providing no forecast. In full episodes, one agent succeeds in 87.3\% of cases with recalled observations alone, 90.3\% with its own forecasts, and 81.3\% with neither \citep{chen2026selfsim}. Training studies differ in how much of the gain survives shuffling. In ALFWorld, \citet{che2026audit} report pass rates of 11.5\% at baseline, 34.6\% with mismatched targets, and 37.3\% with correct targets. Across three seeds, \citet{lu2026paw} report 77.9 ($\pm$2.7) with correct targets and 70.0 ($\pm$4.2) with standard training. The shuffled condition scores 72.2. Only \cWrong{} of \nStudies{} pooled studies evaluate incorrect predictions.

\begin{table}[t]
\centering
\gridtext
\begin{tabularx}{\columnwidth}{@{}L{.225\columnwidth}YL{.27\columnwidth}@{}}
\toprule
\textbf{Condition} & \textbf{Test} & \textbf{If it fails}\\
\midrule
1 Foresight has value & Do observed or predicted outcomes improve on the control? & Run test~2, then drop the forecast\\
2 Agent can use a forecast & Does a fixed rule or stronger judge use ground truth more effectively? & Change the interface or gate forecasts\\
3 Action rankings are preserved & At the depth used, does the model order actions as the environment does? & Train on action differences or shorten lookahead\\
4 Predictive content matters & Do forecasts outperform shuffled forecasts or a scorer trained on the same data? & Test simpler controls\\
\bottomrule
\end{tabularx}
\caption{Proposed diagnostic tests. For policy training, focus on conditions 3 and 4.}
\label{tab:conditions}
\end{table}

\paragraph{Implications for model use.}
For \emph{foresight}, measure the gain from forecasts before testing whether to filter them. For \emph{selection}, check whether errors reverse action rankings. For \emph{simulation}, check whether the model rewards failed actions. Evidence for prioritizing these errors comes from a single run. False predictions of failure were more common in the same study’s other task \citep{mao2026errors}. For \emph{auxiliary} training, a shuffled target tests sensitivity to predictive content.

The four hypotheses in Table~\ref{tab:conditions} draw on few studies, often with one run per setting. The pooled comparisons do not test them directly.

%% file: sections/sec6.tex
\section{Connections to Control and Robotics}
\label{sec:contrast}

In model-based control, correlations between model likelihood and reward ranged from $-.06$ to $.59$ across thousands of models as the evaluation data changed \citep{Lambert}. Two mechanisms link this objective mismatch \citep{Wei} to condition~3. Errors compound over long rollouts, favoring shorter simulations in some settings \citep{Janner2019MBPO}. Conversely, models with different prediction errors can preserve the same policy values \citep{VE,Farahmand2017VAML}. In one task, reducing one-step error by over 90\% yielded no planning gain \citep{Cheung}.

The 15 studies in Appendix~\ref{app:contrast} (Tables~\ref{tab:contrast-control} and~\ref{tab:contrast-video}) extend this comparison to video and robotics. Language agents pose an additional question when the predictor and policy share weights. What information does a forecast add beyond what the policy already knows?

%% file: sections/sec7.tex
\section{Evaluation and Reporting Guidelines}
\label{sec:report}

Of \nStudies{} studies, \cNone{} report a baseline without a world model, \cUnc{} quantify uncertainty in $D$, \cOracle{} provide ground-truth outcomes, about \cCompute{} match compute or data, and \cWrong{} test incorrect predictions (Tables~\ref{tab:coverage}, \ref{tab:grid-first}, and~\ref{tab:grid-second}). Building on the reactive, matched-compute, predictive, and oracle comparisons of \citet{li2026substrates}, we recommend reporting six items together.
\begin{enumerate}
\setlength{\itemsep}{0pt}
\item \textbf{Paired results.} Report $P$ and $D$ for every variant, including failures and baselines, with the same agent.
\item \textbf{Controls.} Compare no forecast, shuffled forecasts, and ground truth with and without newly revealed information. Keep the interface constant (Appendix~\ref{app:pool}).
\item \textbf{Action ranking.} Report how often predicted and observed outcomes rank two actions from the same state in the same order.
\item \textbf{Budget.} Match calls, tokens, or training data in the control without forecasts.
\item \textbf{Uncertainty.} Report the numbers of tasks and seeds and an uncertainty interval for $D$.
\item \textbf{Transfer.} Measure $P$ at the deployment horizon and report both scores on an unseen task family or agent.
\end{enumerate}

%% file: sections/sec8.tex
\section{Open Challenges and Future Directions}
\label{sec:future}

\paragraph{Decision-oriented prediction.}
Only \cOrder{} pooled studies fully evaluate action ordering. The contrast between software changes and PatchWorld (Section~\ref{sec:when}) suggests a direct test. If training penalizes errors that reverse the ranking of two actions, does the resulting model improve task success at the same level of observation accuracy?

\paragraph{Uncertainty-aware planning.}
Unfiltered forecasts often reduced success in WorldEvolver (Section~\ref{sec:uses}). Can an agent use calibrated confidence to decide when to ignore a forecast? A useful test would compare selective and unconditional use on the same decisions, including cases where the unaided policy succeeds.

\paragraph{Long-horizon prediction.}
Most studies evaluate individual transitions even when success depends on a sequence of actions. Replaying the same plans at increasing depths would reveal when the first incorrect state prediction occurs. How often does it change the preferred action at the start of the plan?

\paragraph{Generalization.}
Figure~\ref{fig:ways}B shows a sharp decline in overlap on unseen systems. Does a similar decline occur in decision performance? Holding the agent fixed while changing the interface would help distinguish failures of state prediction from failures of action selection.

\paragraph{Causal evaluation.}
Shuffled targets sometimes retain much of the training gain (Section~\ref{sec:when}). Varying target correctness while holding supervision and compute fixed could reveal which tasks benefit from predictive information. Does the effect persist when the control receives equally detailed descriptions of past states?

\paragraph{Compute-efficient planning.}
Few studies match computation or data. Given a fixed budget, when does simulating another step help more than generating another candidate action? Reporting success against both latency and token use would quantify this trade-off.

\paragraph{Shared benchmarks.}
Small prediction gaps are difficult to interpret when studies report few downstream trials. A benchmark with several variants from one model family, paired task instances, and repeated trials could test whether the same metric reliably selects the strongest variant across agents.

\section{Conclusion}
\label{sec:conclusion}

Our taxonomy links how language agents use world models to the prediction errors that can affect their decisions. Across \otherN{} studies, mean concordance for other pairs is \otherC. It falls to \msNoAverageC{} across eligible metric combinations and to \otherCloseC{} for small prediction gaps, where the confidence interval includes chance. Predictive fidelity thus offers limited guidance when variants score similarly. Even a reliable ranking cannot establish whether the agent benefits from forecasting. Our four hypotheses and six reporting recommendations address both questions by pairing prediction scores with downstream performance and comparing forecasts against controls that isolate the value of predictive information.

%% file: sections/limitations.tex
\section*{Limitations}
\label{sec:limitations}

\paragraph{Extraction and coding.} Agreement measures consistency within one author. Both readings may share the same misinterpretation of a table or experimental design. The first sample was checked with the recorded values in view. Only the second sample underwent a second extraction. The kappa estimates cover 55 to 58 studies, depending on the property, and exclude the domain and evidence labels. Using the second set of proposed-method labels changes the estimate for other pairs from \otherC{} to \labNoC. The released data identify the source tables so that readers can check the scores.

\paragraph{Coverage.} The targeted searches may overrepresent discrepancies between prediction and decisions because nine of the 70 queries explicitly sought them. Before the recall check, we had identified 66\% of the 106 papers on the checklist, including 15 of the 16 eligible studies. The second sample depends on another group's reading list, and both samples share any bias in the rules. Seventeen papers could not be opened (Appendix~\ref{app:search}). Eligibility for pooling requires both scores. Reporting both may depend on whether the rankings agree.

\paragraph{Analysis.} We developed eligibility criteria with first-sample results visible. Both eligibility reassessment and grouping by proposed method followed the initial analysis. Reassessment increased estimated concordance for other pairs. In at least seven pooled studies $P$ and $D$ come from different tasks or datasets, which our rules allow. Pairs within a cell are not independent, which is why we resample studies. Concordance ignores the size of a difference and treats measures of very different kinds alike. Our estimate of noise covers $D$ only, treats reported differences as true, and treats trials on shared tasks as independent. In Table~\ref{tab:foresight} the controls differ between studies, 21 of the \forN{} combinations come from two studies, and differences of a few points should not be read as effects. All subgroup analyses are exploratory. Agreement across variants does not show that raising $P$ alone would raise $D$.

\paragraph{Sources.} About half of the pooled studies are preprints, and several run each setting once. For the \peerN{} studies we identified as peer reviewed, concordance is \peerCI{} over all pairs and \peerNoCI{} for the other pairs. The analysis reflects versions available in December 2026. Later versions may report different results.

\paragraph{Societal impact.} Aggregate concordance estimates such as \mainC{} and \otherC{} can obscure failures on individual tasks. Direct evaluation is especially important for agents that take irreversible actions. Policies learned in inaccurate simulators may fail or cause harm in deployment.

%% file: sections/app_search.tex
\section{Search Strategy and Study Eligibility}
\label{app:search}

The two web searches targeted complementary application domains. A published reading list provided a second source of candidate studies. Both searches took place on 30 December 2026 (UTC). The released logs document each query, domain restriction, screening decision, and reason.

\paragraph{Search coverage and duplicate records.}
Search~A covered text games, household and embodied tasks, planning puzzles, and code world models. Search~B covered web, graphical-interface, mobile, tool-use, coding, and social settings. Most queries were restricted to arXiv, the ACL Anthology, or OpenReview, and a few were unrestricted. Each query returned at most ten results. A record counts as new only on its first appearance within a search. Table~\ref{tab:queries} groups the 70 queries by theme and Table~\ref{tab:flow} gives the screening counts.

\begin{table*}[t]
\centering
\gridtext
\begin{tabularx}{\textwidth}{@{}L{.27\textwidth}rrrY@{}}
\toprule
\textbf{Theme} & \textbf{Queries} & \textbf{Results} & \textbf{New} & \textbf{Example query}\\
\midrule
\groupbar{5}{Search A: text, household, puzzle, and code world models}
Prediction and success in text and household tasks & 12 & 120 & 61 & LLM world model next-state prediction accuracy and task success rate ALFWorld agent planning\\
Mismatch between prediction and decisions & 5 & 50 & 17 & world model accuracy does not predict agent performance language agents dissociation interactive environments study\\
Code and symbolic world models & 7 & 70 & 43 & code world model LLM synthesizes executable program environment dynamics planning transition accuracy win rate\\
Causal, visual, and reinforcement-trained agents & 4 & 40 & 20 & language agents causal world model planning GridWorld VirtualHome next state prediction accuracy planning success\\
Look-ahead, true-environment models, and error tolerance & 4 & 39 & 22 & oracle world model vs learned world model LLM agent lookahead noisy simulator tolerance planning accuracy threshold\\
Lookups of known papers and venues & 5 & 50 & 7 & ``PoE-World: Compositional World Modeling with Products of Programmatic Experts'' NeurIPS 2025\\
\midrule
\groupbar{5}{Search B: web, interface, tool, coding, and social world models}
Web, interface, and mobile agents & 8 & 80 & 36 & GUI world model next screen state prediction mobile agent action selection success rate\\
Mismatch between prediction and decisions & 4 & 39 & 19 & correlation between world model prediction accuracy and agent task success LLM agents fidelity versus utility\\
Tool-use, terminal, and coding agents & 5 & 50 & 34 & terminal agent world model predict command output shell environment simulation reinforcement learning Terminal-Bench\\
True-environment models, corruption, calibration, and safety & 4 & 40 & 21 & corrupting world model predictions noise injection effect on LLM web or tool agent success prediction quality threshold\\
Training agents in simulated environments & 5 & 50 & 22 & LLM as simulated environment for agent reinforcement learning tool-use world model fidelity downstream agent performance\\
Dialogue and social simulation & 2 & 20 & 14 & user simulator world model negotiation persuasion LLM agent simulation accuracy versus strategy selection success\\
Broad venue queries & 2 & 20 & 15 & world model LLM agents\\
Lookups of known papers and venues & 3 & 30 & 7 & WebDreamer Dreamer-7B model-based planning for web agents LLM world model of the internet\\
\bottomrule
\end{tabularx}
\caption{The 70 logged queries grouped by theme. \emph{Results} counts returned links and \emph{New} counts records that no earlier query in the same search had returned. Themes were assigned retrospectively for presentation only.}
\label{tab:queries}
\end{table*}

\begin{table}[t]
\centering
\gridtext
\begin{tabularx}{\columnwidth}{@{}Yrr@{}}
\toprule
& \textbf{Search A} & \textbf{Search B}\\
\midrule
Queries & 37 & 33\\
Results returned & 369 & 329\\
Distinct records screened & 170 & 168\\
\quad Set aside on title or snippet & 102 & 104\\
\quad Opened & 68 & 64\\
\midrule
Tier A (paired) & 23 & 22\\
Tier B (decision only) & 22 & 34\\
Tier C (prediction only) & 7 & 5\\
Opened and excluded & 16 & 3\\
\bottomrule
\end{tabularx}
\caption{Screening counts, in records. In Search~B, 168 records correspond to 164 studies because four papers appear under two addresses. Studies found by both searches are counted in both columns, and tiers reflect the initial screening decisions.}
\label{tab:flow}
\end{table}

\paragraph{Eligibility for the first sample.}
Tier~A in Table~\ref{tab:flow} contains 45 records for 39 papers because six appeared in both searches. Full-text assessment identified three papers without usable values. One reports errors only graphically, one lacks two variants with both scores, and one does not specify the model size used for planning. Of the 36 papers with extracted data, 24 met R1 to R4 initially. Among the 12 exclusions, five varied the agent or model type, five lacked a common scale for comparing predictions with outcomes ($P$), one reported mostly images, and one assigned all variants the same perfect score. Full-text review also established eligibility for one tier~B paper \citep{chae2025wma}. Subsequent reassessment excluded four studies, leaving \firstN{} in the first sample.

\paragraph{Coverage of the literature map.}
The map describes how uses, domains, and evidence types co-occur. Its counts cannot estimate their prevalence in the literature. It includes pooled studies, coded studies outside the pool (including later exclusions), and 69 additional papers that met our definition of a world model. The 79 papers assessed for this extension included studies in tiers~B and~C, other potentially relevant papers, and studies identified in later checks. The map excludes the 250 ineligible papers on the reading list and covers only a subset of the records opened during the searches.

\paragraph{Eligibility for the second sample.}
The second sample draws on the public reading list of \citet{li2026substrates}, downloaded on 30 December 2026 (Table~\ref{tab:listflow}). The most common reason for exclusion was the absence of a score comparing predicted and observed outcomes. This requirement helps explain why our sample is smaller than the 232 of 441 studies with both fidelity and utility measures identified by \citet{li2026substrates}. Their paper-level classification does not require comparable variants and appears to accept a broader range of fidelity measures. For each variant in this sample, the author extracted scores twice.

\begin{table}[t]
\centering
\gridtext
\begin{tabularx}{\columnwidth}{@{}Yr@{}}
\toprule
\textbf{Step} & \textbf{Records}\\
\midrule
On the list & 482\\
\quad Not about text & $-$101\\
\quad Already in our evidence & $-$72\\
Screened & 309\\
\quad Could not be opened & $-$14\\
Read & 295\\
\midrule
Not eligible & 250\\
\quad No score of predicted against true outcomes & 141\\
\quad No decision outcome & 41\\
\quad $P$ does not score a next state or outcome & 20\\
\quad Both scores, but for one model only & 18\\
\quad Not a world model in our sense & 9\\
\quad Images only & 8\\
\quad Variants serve different agents & 4\\
\quad Other & 9\\
Eligible or possible & 45\\
\quad Already in the first sample & $-$1\\
\quad Not a language world model (R1) & $-$5\\
\quad $P$ does not score a next state (R3) & $-$5\\
\quad Common agent unconfirmed (R2) & $-$2\\
\quad Forecast errors corrected before action & $-$1\\
\quad No $P$ identified in reviewed sections & $-$1\\
\midrule
Met the rules after extraction & 30\\
\quad Excluded immediately before reassessment & $-$1\\
\quad Excluded at reassessment & $-$10\\
Eligible after reassessment & \secondN\\
\bottomrule
\end{tabularx}
\caption{Screening for the second sample. Counts reflect only the first reason identified when multiple exclusions applied.}
\label{tab:listflow}
\end{table}

\paragraph{Unresolved eligibility after title screening.}
Title-only screening in Search~B left 39 records with uncertain eligibility. To assess possible omissions, we reviewed these records after the main analysis and retried access to 13 previously inaccessible records. Most of the 13 remained inaccessible (see \emph{Limits}). No accessible record clearly met all criteria. In WebSynthesis, the more accurate of a prompted and a trained world model for web trajectory generation yields the better policy \citep{gao2026websynthesis}. We excluded the comparison because the paper does not confirm that both tables refer to the same checkpoints. Other barriers to inclusion were predominantly visual states \citep{luo2025vimo}, differences in plan verification \citep{ranaldi2026world}, and success measured within the simulated interface \citep{fu2026guicc}.

\paragraph{Recall against cited literature.}
The recall assessment used 106 papers on world models for language agents cited in the survey or related-work sections of seven publications. We excluded the source of the reading list. The initial survey had identified 70 papers (66\% of the list) and covered 77\% of the 87 that met our definition of a world model. The list includes 16 of the 41 pooled studies, 15 of which were among the 70 previously identified papers. The original eligibility decisions for these 70 papers stand. We did not count how many additional papers in that group might qualify. Of the 36 previously unseen papers, one met the pairing criteria and entered the pool \citep{lehrach2025codegames}, 34 were ineligible, and one was inaccessible.

\paragraph{Additional candidates and map coverage.}
None of nine further candidates qualified for pooling. Three lacked prediction scores for states \citep{peng2018ddq,su2018d3q,zhao2023commonsense}. Other restrictions included a policy that varied with the world model \citep{liu2026comap}, a single predictor evaluated in the agent \citep{zheng2026before}, small numerical models with a simulated agent \citep{song2026hybrid}, identical perfect scores \citep{martin2026playadequacy}, and no next-state prediction \citep{chen2024treesearch,qiao2024wkm}. A final coverage check added seven studies to the map without expanding the pool. They cover user simulators and dialogue \citep{suh2026simulators,shi2019simulators,peng2018ddq,su2018d3q}, web planning \citep{deng2025simura}, text games \citep{ammanabrolu2021worldformer}, and embodied text \citep{xiang2023embodied}. None met all pairing criteria.

\paragraph{Limits.}
The searches were fully logged but targeted in scope. This is not a systematic review.
\begin{itemize}
\item A single author screened the search results and reading list once, precluding an estimate of screening agreement.
\item The search tool ranks results and does not support a database export, so repeating a query may return other papers.
\item Access restrictions affected seventeen papers, including the 14 on the reading list and three arXiv papers from the searches (2612.44518, 2612.46670, and 2608.12253). Only part of the last paper was accessible. Some OpenReview files were also inaccessible.
\item Some exclusions relied on text truncated at approximately 100,000 characters.
\item Venue was recorded where the paper or a proceedings page showed it. A study labelled a preprint may since have been published.
\item The control, video, robot, and driving studies in Appendix~\ref{app:contrast} are a purposive sample. Ten of the twelve queries targeted previously known papers by name. Two were exploratory.
\end{itemize}

%% file: sections/app_pool.tex
\section{Pooled Studies and Further Results}
\label{app:pool}

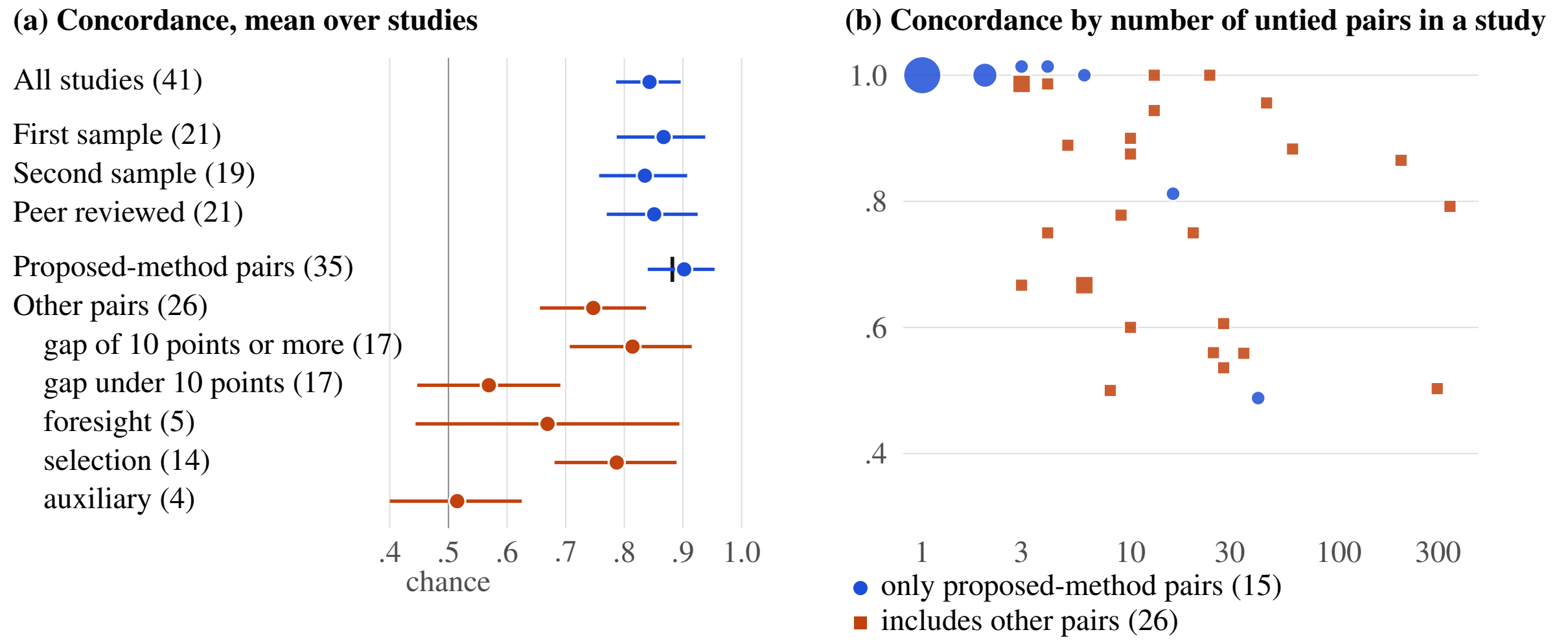
\begin{figure*}[t]
\centering
\resizebox{\linewidth}{!}{\input{generated/fig_results}}
\caption{Agreement between prediction and decisions in detail. (a)~Study-weighted concordance with 95\% intervals from resampling studies. The number of studies is in parentheses. Rows from \emph{Other pairs} down leave out proposed-method pairs. The black tick marks the agreement that win rates alone would give. (b)~Concordance (vertical) against the number of untied pairs (horizontal, logarithmic). Each mark is one study, and larger marks stand for several studies at the same point.}
\label{fig:details}
\end{figure*}

Tables~\ref{tab:studies-first} and~\ref{tab:studies-second} identify the pooled studies, measures, and results. Table~\ref{tab:uses} relates model use to domain. Figure~\ref{fig:details} gives intervals for Figure~\ref{fig:results}A and Table~\ref{tab:foresight} gives the estimates in Figure~\ref{fig:results}C. Reporting coverage (Table~\ref{tab:coverage}) derives from study-level codes (Tables~\ref{tab:grid-first} and~\ref{tab:grid-second}). Table~\ref{tab:ptype} defines prediction targets. Tables~\ref{tab:domains} and~\ref{tab:slices} compare domains and subgroups. Table~\ref{tab:agreement} reports coding agreement, Table~\ref{tab:low} examines low concordance, and Table~\ref{tab:evid} summarizes evidence for the four conditions. Tables~\ref{tab:map} and~\ref{tab:lines} cover all \mapN{} mapped studies and the findings outside the pool, respectively.

\paragraph{Comparability of variants.}
A difference in downstream performance may reflect a change in the agent or its resources. The post-analysis review covered the \screenedN{} studies initially judged eligible under R1 to R4. We compared each paper with its extracted values. For each variant, we assessed the world model’s backbone and size and whether the decision procedure was common to all variants. Study-level coding covered the target and horizon of $P$, whether $D$ measured an episode or a single choice, and whether prediction and action shared weights. Assigning variants to separate cells whenever the agent, prompts, planner, or budget differed prevented comparisons across these conditions.

\paragraph{Study exclusions.}
Reassessment excluded \droppedN{} studies because no comparable pair remained or because $P$ failed the strict interpretation of R3. Four other studies had already been excluded on the latter grounds when the set of \screenedN{} studies was compiled \citep{pham2026dswm,yu2026harnessworld,Gu2024WebDreamer,phan2026mimesis}. Table~\ref{tab:dropped} accounts for all 18 exclusions.

\paragraph{Corrections within retained studies.}
The prediction and decision scores must refer to the same trained model. One pair failed this requirement and was excluded \citep{su2026software}. In two studies, the original $P$ did not use the observed next screen, so we substituted another score from the same table \citep{koh2026gworld,zheng2026code2world}. To isolate the contribution of forecasts, we also excluded two no-model baselines that changed the scorer prompt or controller \citep{koh2026gworld,bai2026patchworld}.

\begin{table}[t]
\centering
\gridtext
\begin{tabularx}{\columnwidth}{@{}L{.4\columnwidth}Y@{}}
\toprule
\textbf{Study} & \textbf{Reason}\\
\midrule
\groupbar{2}{$P$ scores only a predicted gain}
\citet{lin2026lm2lm} & Proposals ranked by scalar gain\\
\citet{wang2026researchwm} & Error of a scalar gain\\
\citet{pham2026dswm} & Error of an expected utility\\
\citet{yu2026harnessworld} & Error of a benchmark score\\
\groupbar{2}{$P$ lacks comparison with observed outcomes}
\citet{Gu2024WebDreamer} & Rank of the right action after simulation\\
\citet{phan2026mimesis} & Statistics of simulated and real users\\
\groupbar{2}{Decision procedures or resources differ}
\citet{courtis2026opine} & Actor loses its exploration guide\\
\citet{guo2026self} & Policy-loss weight varies\\
\citet{lehmann2026tycho} & Who repairs the model, and when, varies\\
\citet{li2026awm} & Verification step differs\\
\citet{li2026civworldbench} & Advice also contains plans\\
\citet{shrivastava2026echo} & One variant has no policy training\\
\citet{wang2026evobelief} & Learned rules also build plans\\
\citet{yang2026dsworld} & Mix with real execution differs\\
\citet{yang2026studentsim} & Reward definition differs\\
\citet{yu2026rwml} & Training budget differs\\
\citet{zhang2026foresee} & Reasoning steps may differ\\
\citet{zhao2026agentblackbox} & Way of scoring futures differs\\
\bottomrule
\end{tabularx}
\caption{Primary reasons for excluding 18 studies initially judged eligible.}
\label{tab:dropped}
\end{table}

\paragraph{Resolution of coding disagreements.}
To limit overstatement of reporting coverage, we retained the lower code for unresolved disagreements. A third reading addressed disagreements about substrate, use, or shared model weights and any disagreement in which one pass classified a property as fully reported. All other discrepancies received the lower code. FedWorld leaves the delivery of forecasts to the agent unspecified, so its use classification remains tentative \citep{hou2026fedworld}. These rules favor conservative coverage estimates. Counts for matched compute and transfer are approximate because agreement was low.

\paragraph{Models for heterogeneity and noise.}
To quantify variation across studies, the beta-binomial model treats the concordance of each study as a binomial share with a study-specific rate, and the rates as draws from one beta distribution. Because pairs that share a variant are not independent, a cell with $k$ variants counts as at most $k-1$ observations, and a study counts as the sum over its cells. The expected values for a new study in Section~\ref{sec:agreement} come from this distribution. To assess whether sampling alone explains the association with study size, we recompute the rank correlation under a common rate while preserving each study's observation count.

To estimate ranking repeatability, we treat reported success rates as true and calculate the probability that two new samples of the original sizes preserve the sign of each pairwise difference. We average these probabilities as in the main analysis. This estimate is somewhat optimistic because reported differences tend to exceed the true differences.

\paragraph{Sensitivity to eligibility criteria.}
The released data give exclusion reasons for 28 near-eligible studies. To assess sensitivity to these exclusions, we consider the \the\numexpr\addexN-\nStudies\relax{} that report both scores for at least two variants with a fixed agent but fail an eligibility criterion. In some, for example, $P$ scores whether an action can be executed rather than what it leads to. Adding these studies gives \addexCI{} (Table~\ref{tab:slices}). Five remain excluded. In two, the language models both predict and act. In one, all variants have the same $P$ \citep[Figure~\ref{fig:ways}C;][]{martin2026playadequacy}. In another, every pair is tied. We did not extract scores from the user simulator study. Its three models rank identically by perplexity and by the performance of the assistants they train, but the paper does not establish whether both scores refer to the same checkpoint \citep{suh2026simulators}.

\paragraph{Pairs with a proposed method.}
High win rates on both measures can produce concordance even if the two wins are independent. A variant counts as the proposed method if it is the full method of the paper, at any size or on any backbone. Ablations, baselines, and controls do not count. Within a study, let $p$ and $d$ be the shares of untied proposed-method pairs in which the proposed method wins on $P$ and on $D$. If the two wins were independent, the scores would agree in $pd+(1-p)(1-d)$ of the pairs. Averaged over the \ownExpN{} studies this is \ownExpCI, against \ownCI{} observed. Cohen's kappa for the two wins is \ownKapCI. The gap in concordance between these pairs and the others is \ownDiff. Within the \ownWithinN{} studies that have both kinds it is \ownWithin, so most of the contrast arises between studies.

\paragraph{Sensitivity to metric choice.}
To quantify the effect of choosing one metric per outcome, we extracted every additional reported score meeting R3 or R4. This yields \msComb{} combinations of $P$ and $D$, with multiple choices in \msChoice{} studies. Across all pairs, study-weighted concordance averages \msAverageCI{} over combinations. Selecting the least and most concordant combinations within each study yields \msLowestCI{} and \msHighestCI, respectively. Excluding proposed-method pairs gives \msNoAverageCI, \msNoLowestCI, and \msNoHighestCI, respectively.

\paragraph{Small and large studies.}
Over all pairs, the rank correlation between the number of untied pairs in a study and its concordance is \sizeRho. Under a common true rate, the expected range from sampling variation alone is \nullRange, so concordance in small studies exceeds what chance explains. Possible explanations include selective reporting and the predominance of comparisons between a proposed method and a weak alternative in small studies. Without proposed-method pairs the averages are \fewNoCI{} for at most three pairs and \manyNoCI{} for more. Because the interval of the first is wide, this does not rule out either cause.

\paragraph{Interface matching in ground-truth controls.}
Changing the action list changes the interpretation of a ground-truth control. In household search \citep{gao2026wmppo}, the true outcome yields 70.4\% with an updated action list and 65.3\% with the original list available to the world model. The model's 66.4\% falls short of the first control but matches the second.

\paragraph{Horizon of the prediction score.}
Although agents act over many steps, studies with multi-step $P$ show no higher concordance than studies with one-step $P$ (Table~\ref{tab:slices}). Few report both horizons, so this comparison depends on differences across studies.

\paragraph{Sensitivity to labels, eligibility, and test splits.}
The estimate for other pairs depends on both classification and eligibility. The second set of proposed-method labels reassigns 168 pairs between groups and changes concordance from \otherC{} to \labNoC. Eligibility reassessment raised the estimate from \preNoC{} to \otherC. For FedWorld, the primary rule selects the first test split. All pairs in that study are concordant on the mixed split, yielding \fedCI{} overall and \fedNoCI{} for other pairs \citep{hou2026fedworld}.

\paragraph{Joint model.}
To estimate the associations jointly, we fit a logistic model to pairs with prediction gaps measurable in points (\orN{} studies). We weight studies equally and resample studies to estimate intervals. The odds of concordance are \orProp{} times as high when one variant is the proposed method, \orGap{} for a gap in $P$ of 10 points or more, \orTrain{} for use in training, and \orProg{} for programs.

\input{generated/tab_uses}
\input{generated/tab_foresight}
\begin{table}[t]
\centering
\gridtext
\begin{tabularx}{\columnwidth}{@{}Yrr@{}}
\toprule
\textbf{Item} & \textbf{Yes} & \textbf{Partly}\\
\midrule
\groupbar{3}{Evidence that prediction serves decisions}
Correlation of $P$ with $D$ & \cRank & \cRankP\\
Order of actions from one state & \cOrder & \cOrderP\\
Size of gain in $D$ per gain in $P$ & \cGain & \cGainP\\
Reliability of single forecasts & \cTrial & \cTrialP\\
$P$ and $D$ under transfer & \cTransfer & \cTransferP\\
\groupbar{3}{Controls}
Same agent without a world model & \cNone & \cNoneP\\
Matched compute or data & \cCompute & \cComputeP\\
Uncertainty of $D$ & \cUnc & \cUncP\\
Arm with the true outcome & \cOracle & \cOracleP\\
Wrong predictions & \cWrong & n/a\\
\bottomrule
\end{tabularx}
\caption{What the \nStudies{} pooled studies report. Every study reports $P$ and $D$ for at least two variants, since that is the entry rule. Wrong predictions were coded only as yes or no, in one pass (n/a). Five codes have a kappa below .5 (Table~\ref{tab:agreement}): matched compute, transfer, order of actions, size of gain, and reliability of forecasts. Tables~\ref{tab:grid-first} and~\ref{tab:grid-second} give the codes per study.}
\label{tab:coverage}
\end{table}
\input{generated/tab_agreement}
\input{generated/tab_domains}
\input{generated/tab_slices}
\input{generated/tab_studies}
\input{generated/tab_low}
\input{generated/tab_evid}
\input{generated/tab_ptype}
\input{generated/tab_grid}
\input{generated/tab_map}

\input{generated/tab_lines}

%% file: generated/tab_uses.tex
\begin{table*}[t]\centering\gridtext\setlength{\tabcolsep}{3pt}
\begin{tabularx}{\textwidth}{@{}lYrrrrr@{\hspace{6pt}}rr@{\hspace{6pt}}ll@{}}
\toprule
& & \multicolumn{5}{c}{\textbf{Mapped, by domain}} & \multicolumn{2}{c}{\textbf{Total}} & \multicolumn{2}{c}{\textbf{Concordance}}\\ \cmidrule(lr){3-7}\cmidrule(lr){8-9}\cmidrule(l){10-11}
\textbf{Use} & \textbf{Agent} & House & Game & Screen & Tool & Social & Mapped & Pooled & All pairs & Other pairs\\
\midrule
Foresight & Reads the forecast & 4 & 8 & 3 & 4 & -- & 19 & 8 & .86 [.74, .97] & .67 [.44, .89] \,(5)\\
Selection & Ranks by forecast & 14 & 15 & 15 & 4 & 4 & 52 & 22 & .82 [.74, .90] & .79 [.68, .89] \,(14)\\
Simulator & Trains in the model & 1 & 1 & 5 & 8 & 9 & 24 & 4 & .97 [.92, 1.00] & 1.00 \,(3)\\
Auxiliary & Learns to predict & 8 & 2 & 1 & 6 & -- & 17 & 7 & .82 [.69, .94] & .52 [.39, .62] \,(4)\\
Evaluation & Does not use it & 1 & 8 & 1 & 3 & 1 & 14 & -- & -- & --\\
\midrule
All & & 28 & 34 & 25 & 25 & 14 & 126 & 41 & .84 [.79, .90] & .75 [.66, .84] (26)\\
\bottomrule
\end{tabularx}
\caption{Uses of a world model by domain. Each of the \mapN{} mapped studies is counted once, under its main use and domain. \emph{Pooled} studies print both scores for comparable variants. Concordance is the study mean with its 95\% interval, and the last column leaves out pairs that set a proposed method against an alternative, with the number of studies in parentheses. No interval is given below four studies. A dash means none, or, for evaluation, that no agent uses the model. Table~\ref{tab:map} lists all studies.}\label{tab:uses}
\end{table*}

%% file: generated/fig_results.tex
\begin{tikzpicture}[x=.985cm,y=1cm,font=\footnotesize]
\draw[black!12,line width=.4pt] (3.950,0.380)--(3.950,5.250);\node[anchor=north,black!70] at (3.950,0.380) {.4};
\draw[black!45,line width=.4pt] (4.567,0.380)--(4.567,5.250);\node[anchor=north,black!70] at (4.567,0.380) {.5};
\draw[black!12,line width=.4pt] (5.183,0.380)--(5.183,5.250);\node[anchor=north,black!70] at (5.183,0.380) {.6};
\draw[black!12,line width=.4pt] (5.800,0.380)--(5.800,5.250);\node[anchor=north,black!70] at (5.800,0.380) {.7};
\draw[black!12,line width=.4pt] (6.417,0.380)--(6.417,5.250);\node[anchor=north,black!70] at (6.417,0.380) {.8};
\draw[black!12,line width=.4pt] (7.033,0.380)--(7.033,5.250);\node[anchor=north,black!70] at (7.033,0.380) {.9};
\draw[black!12,line width=.4pt] (7.650,0.380)--(7.650,5.250);\node[anchor=north,black!70] at (7.650,0.380) {1.0};
\node[anchor=west,font=\footnotesize\bfseries] at (-.15,5.620) {(a) Concordance, mean over studies};
\node[anchor=west] at (-.15,5.000) {All studies (41)};\draw[blue,line width=1pt] (6.330,5.000)--(7.009,5.000);\fill[blue,draw=white,line width=.6pt] (6.682,5.000) circle (2.4pt);
\node[anchor=west] at (-.15,4.430) {First sample (21)};\draw[blue,line width=1pt] (6.337,4.430)--(7.268,4.430);\fill[blue,draw=white,line width=.6pt] (6.830,4.430) circle (2.4pt);
\node[anchor=west] at (-.15,4.030) {Second sample (19)};\draw[blue,line width=1pt] (6.152,4.030)--(7.077,4.030);\fill[blue,draw=white,line width=.6pt] (6.633,4.030) circle (2.4pt);
\node[anchor=west] at (-.15,3.630) {Peer reviewed (21)};\draw[blue,line width=1pt] (6.232,3.630)--(7.188,3.630);\fill[blue,draw=white,line width=.6pt] (6.731,3.630) circle (2.4pt);
\draw[ink,line width=1.1pt] (6.922,2.930)--++(0,.26);
\node[anchor=west] at (-.15,3.060) {Proposed-method pairs (35)};\draw[blue,line width=1pt] (6.663,3.060)--(7.366,3.060);\fill[blue,draw=white,line width=.6pt] (7.046,3.060) circle (2.4pt);
\node[anchor=west] at (-.15,2.660) {Other pairs (26)};\draw[amberc,line width=1pt] (5.529,2.660)--(6.645,2.660);\fill[amberc,draw=white,line width=.6pt] (6.090,2.660) circle (2.4pt);
\node[anchor=west] at (-.15,2.260) {\quad gap of 10 points or more (17)};\draw[amberc,line width=1pt] (5.843,2.260)--(7.126,2.260);\fill[amberc,draw=white,line width=.6pt] (6.503,2.260) circle (2.4pt);
\node[anchor=west] at (-.15,1.860) {\quad gap under 10 points (17)};\draw[amberc,line width=1pt] (4.240,1.860)--(5.744,1.860);\fill[amberc,draw=white,line width=.6pt] (4.992,1.860) circle (2.4pt);
\node[anchor=west] at (-.15,1.460) {\quad foresight (5)};\draw[amberc,line width=1pt] (4.221,1.460)--(6.996,1.460);\fill[amberc,draw=white,line width=.6pt] (5.609,1.460) circle (2.4pt);
\node[anchor=west] at (-.15,1.060) {\quad selection (14)};\draw[amberc,line width=1pt] (5.683,1.060)--(6.966,1.060);\fill[amberc,draw=white,line width=.6pt] (6.337,1.060) circle (2.4pt);
\node[anchor=west] at (-.15,0.660) {\quad auxiliary (4)};\draw[amberc,line width=1pt] (3.950,0.660)--(5.338,0.660);\fill[amberc,draw=white,line width=.6pt] (4.659,0.660) circle (2.4pt);
\node[anchor=north,black!70] at (4.567,0.080) {chance};
\node[anchor=west,font=\footnotesize\bfseries] at (8.600,5.620) {(b) Concordance by number of untied pairs in a study};
\draw[black!12,line width=.4pt] (9.35,1.153)--(15.399999999999999,1.153);\node[anchor=east,black!70] at (9.32,1.153) {.4};
\draw[black!12,line width=.4pt] (9.35,2.459)--(15.399999999999999,2.459);\node[anchor=east,black!70] at (9.32,2.459) {.6};
\draw[black!12,line width=.4pt] (9.35,3.764)--(15.399999999999999,3.764);\node[anchor=east,black!70] at (9.32,3.764) {.8};
\draw[black!12,line width=.4pt] (9.35,5.070)--(15.399999999999999,5.070);\node[anchor=east,black!70] at (9.32,5.070) {1.0};
\node[anchor=north,black!70] at (9.550,0.380) {1};
\node[anchor=north,black!70] at (10.595,0.380) {3};
\node[anchor=north,black!70] at (11.741,0.380) {10};
\node[anchor=north,black!70] at (12.786,0.380) {30};
\node[anchor=north,black!70] at (13.931,0.380) {100};
\node[anchor=north,black!70] at (14.976,0.380) {300};
\fill[blue,fill opacity=.85,draw=white,line width=.5pt] (9.550,5.070) circle (5.56pt);
\fill[blue,fill opacity=.85,draw=white,line width=.5pt] (10.209,5.070) circle (3.64pt);
\fill[amberc,fill opacity=.85,draw=white,line width=.5pt] (11.086cm-2.67pt,2.896cm-2.67pt) rectangle (11.086cm+2.67pt,2.896cm+2.67pt);
\fill[amberc,fill opacity=.85,draw=white,line width=.5pt] (10.436cm-2.67pt,4.980cm-2.67pt) rectangle (10.436cm+2.67pt,4.980cm+2.67pt);
\fill[amberc,fill opacity=.85,draw=white,line width=.5pt] (10.706cm-1.89pt,4.980cm-1.89pt) rectangle (10.706cm+1.89pt,4.980cm+1.89pt);
\fill[amberc,fill opacity=.85,draw=white,line width=.5pt] (12.529cm-1.89pt,2.041cm-1.89pt) rectangle (12.529cm+1.89pt,2.041cm+1.89pt);
\fill[blue,fill opacity=.85,draw=white,line width=.5pt] (11.255,5.070) circle (2.10pt);
\fill[amberc,fill opacity=.85,draw=white,line width=.5pt] (12.738cm-1.89pt,2.191cm-1.89pt) rectangle (12.738cm+1.89pt,2.191cm+1.89pt);
\fill[amberc,fill opacity=.85,draw=white,line width=.5pt] (12.529cm-1.89pt,2.498cm-1.89pt) rectangle (12.529cm+1.89pt,2.498cm+1.89pt);
\fill[amberc,fill opacity=.85,draw=white,line width=.5pt] (10.436cm-1.89pt,2.896cm-1.89pt) rectangle (10.436cm+1.89pt,2.896cm+1.89pt);
\fill[amberc,fill opacity=.85,draw=white,line width=.5pt] (12.385cm-1.89pt,5.070cm-1.89pt) rectangle (12.385cm+1.89pt,5.070cm+1.89pt);
\fill[amberc,fill opacity=.85,draw=white,line width=.5pt] (11.564cm-1.89pt,4.417cm-1.89pt) rectangle (11.564cm+1.89pt,4.417cm+1.89pt);
\fill[blue,fill opacity=.85,draw=white,line width=.5pt] (10.595,5.160) circle (2.10pt);
\fill[amberc,fill opacity=.85,draw=white,line width=.5pt] (11.810cm-1.89pt,5.070cm-1.89pt) rectangle (11.810cm+1.89pt,5.070cm+1.89pt);
\fill[amberc,fill opacity=.85,draw=white,line width=.5pt] (12.423cm-1.89pt,2.197cm-1.89pt) rectangle (12.423cm+1.89pt,2.197cm+1.89pt);
\fill[amberc,fill opacity=.85,draw=white,line width=.5pt] (10.706cm-1.89pt,3.438cm-1.89pt) rectangle (10.706cm+1.89pt,3.438cm+1.89pt);
\fill[amberc,fill opacity=.85,draw=white,line width=.5pt] (12.214cm-1.89pt,3.438cm-1.89pt) rectangle (12.214cm+1.89pt,3.438cm+1.89pt);
\fill[amberc,fill opacity=.85,draw=white,line width=.5pt] (14.742cm-1.89pt,1.825cm-1.89pt) rectangle (14.742cm+1.89pt,1.825cm+1.89pt);
\fill[amberc,fill opacity=.85,draw=white,line width=.5pt] (14.874cm-1.89pt,3.712cm-1.89pt) rectangle (14.874cm+1.89pt,3.712cm+1.89pt);
\fill[amberc,fill opacity=.85,draw=white,line width=.5pt] (11.355cm-1.89pt,1.806cm-1.89pt) rectangle (11.355cm+1.89pt,1.806cm+1.89pt);
\fill[amberc,fill opacity=.85,draw=white,line width=.5pt] (12.974cm-1.89pt,4.783cm-1.89pt) rectangle (12.974cm+1.89pt,4.783cm+1.89pt);
\fill[amberc,fill opacity=.85,draw=white,line width=.5pt] (11.564cm-1.89pt,2.459cm-1.89pt) rectangle (11.564cm+1.89pt,2.459cm+1.89pt);
\fill[amberc,fill opacity=.85,draw=white,line width=.5pt] (13.243cm-1.89pt,4.306cm-1.89pt) rectangle (13.243cm+1.89pt,4.306cm+1.89pt);
\fill[amberc,fill opacity=.85,draw=white,line width=.5pt] (11.466cm-1.89pt,3.621cm-1.89pt) rectangle (11.466cm+1.89pt,3.621cm+1.89pt);
\fill[blue,fill opacity=.85,draw=white,line width=.5pt] (12.188,3.843) circle (2.10pt);
\fill[amberc,fill opacity=.85,draw=white,line width=.5pt] (14.367cm-1.89pt,4.189cm-1.89pt) rectangle (14.367cm+1.89pt,4.189cm+1.89pt);
\fill[amberc,fill opacity=.85,draw=white,line width=.5pt] (11.810cm-1.89pt,4.704cm-1.89pt) rectangle (11.810cm+1.89pt,4.704cm+1.89pt);
\fill[blue,fill opacity=.85,draw=white,line width=.5pt] (10.869,5.160) circle (2.10pt);
\fill[amberc,fill opacity=.85,draw=white,line width=.5pt] (10.915cm-1.89pt,4.345cm-1.89pt) rectangle (10.915cm+1.89pt,4.345cm+1.89pt);
\fill[amberc,fill opacity=.85,draw=white,line width=.5pt] (11.564cm-1.89pt,4.254cm-1.89pt) rectangle (11.564cm+1.89pt,4.254cm+1.89pt);
\fill[blue,fill opacity=.85,draw=white,line width=.5pt] (13.083,1.727) circle (2.10pt);
\fill[blue] (8.9,-0.240) circle (2.1pt);\node[anchor=west] at (8.98,-0.240) {only proposed-method pairs (15)};\fill[amberc] (8.767cm-1.9pt,-0.600cm-1.9pt) rectangle (8.767cm+1.9pt,-0.600cm+1.9pt);\node[anchor=west] at (8.98,-0.600) {includes other pairs (26)};
\end{tikzpicture}

%% file: generated/tab_foresight.tex
\begin{table}[t]\centering\gridtext\setlength{\tabcolsep}{3pt}
\begin{tabularx}{\columnwidth}{@{}Yrrrrr@{}}
\toprule
\textbf{Setting} & \textbf{None} & \textbf{Control} & \textbf{Model} & \textbf{True} & \textbf{Wins}\\
\midrule
Household choices & -- & 79.4 & 79.0$^p$ & 88.6 & 3/3\\
\quad new objects hidden & -- & 79.4 & --\phantom{$^p$} & 83.5 & 3/3\\
\quad whole episodes & 76.1 & 76.1 & 83.6$^p$ & 83.2 & 1/2\\
Household search & 54.4 & 56.9 & 66.4\phantom{$^p$} & 65.3 & 1/1\\
\quad new objects hidden & 54.4 & 56.9 & --\phantom{$^p$} & 59.1 & 1/1\\
Tool calls, BFCL & 16.9 & 15.9 & 18.8\phantom{$^p$} & 23.2 & 5/6\\
\quad ACEBench & 11.4 & 16.5 & 19.0\phantom{$^p$} & 18.5 & 2/5\\
Race repair, open & -- & 68.8 & 76.9\phantom{$^p$} & 74.3 & 2/2\\
\quad commercial & -- & 77.2 & 77.8\phantom{$^p$} & 77.7 & 2/2\\
Desktop & 43.7 & 45.6 & 47.1$^p$ & 49.3 & 2/2\\
\quad with tutorials & 49.4 & 52.4 & 48.8$^p$ & 52.7 & 5/8\\
\bottomrule
\end{tabularx}
\caption{What a true forecast is worth, in percent success or accuracy, averaged over combinations of agent and set-up. \emph{None} is the plain agent, and a dash means that the paper has no such arm. \emph{Control} sees no forecast but reranks, votes, revises, or judges its own work. \emph{Model} is the authors' main world model, prompted ($^p$) or trained. \emph{True} gives the agent the real outcome in place of the forecast. \emph{New objects hidden}: the true outcome without the objects that the action reveals. In household search the control is a majority vote, and a learned critic ranks the outcomes with the old list of actions, as it must for the model; with a fresh list the true outcome reaches 70.4, and the paper does not say which list the row with new objects hidden uses. In the race rows it comes without the reasoning trace that the model adds, and \emph{Model} is the best of three sizes. \emph{Wins} counts combinations in which True beats both None and Control (\forBest{} of \forN; it beats Control alone in \forTrueUp). The tool and desktop studies supply 21 of the \forN{} combinations. Desktop rows use two steps of look-ahead, and the row with tutorials also averages two combinations on scientific software. One desktop agent counts twice, with 15 and with 50 steps. The equal values of None and Control for whole episodes are a coincidence of two averages. Tasks, where stated: 1,590 choices, 134 episodes, 274 searches, 360 desktop tasks. Sources, by group: \citet{chen2026selfsim}, \citet{gao2026wmppo}, \citet{zeng2026artis}, \citet{singh2026parallelcode}, and \citet{nguyen2026computeruse}.}\label{tab:foresight}
\end{table}

%% file: generated/tab_agreement.tex
\begin{table}[t]\centering\gridtext\setlength{\tabcolsep}{2.5pt}
\begin{tabular}{@{}lrrr@{}}
\toprule
\textbf{Code} & \textbf{Studies} & \textbf{Agreement} & \textbf{Kappa}\\
\midrule
Substrate & 58 & 93\% & .86\\
Same model acts and predicts & 57 & 95\% & .85\\
Use & 58 & 78\% & .65\\
Ranking & 57 & 88\% & .78\\
Action ordering & 57 & 63\% & .43\\
Gain & 57 & 72\% & .48\\
Trial reliability & 57 & 72\% & .45\\
Transfer & 55 & 60\% & .33\\
No-world-model baseline & 57 & 82\% & .56\\
Matched compute & 58 & 50\% & .22\\
Uncertainty & 57 & 79\% & .66\\
Arm with the true outcome & 57 & 82\% & .69\\
\bottomrule
\end{tabular}
\caption{Within-author agreement before adjudication. Unweighted Cohen's kappa excludes studies marked unclear in either pass.}
\label{tab:agreement}
\end{table}

%% file: generated/tab_domains.tex
\begin{table*}[t]\centering\gridtext
\begin{tabularx}{\textwidth}{@{}L{.155\textwidth}rllYYL{.2\textwidth}@{}}
\toprule
\textbf{Domain} & \textbf{Studies} & \textbf{All pairs} & \textbf{Other pairs} & \textbf{Usual prediction scores} & \textbf{What they miss} & \textbf{Measure instead or as well}\\
\midrule
Household and text games & 12 & .80 [.69, .90] & .73 [.60, .87] (9) & Exact match of the next observation, token F1, ratings & Saturates in simple worlds, one step only & Rollouts of several steps\\
Games and symbolic control & 11 & .77 [.65, .90] & .78 [.63, .92] (8) & Accuracy of transitions or variables & Averages hide rare and random events & Accuracy per rule and per rare event\\
Web, phone, and desktop & 8 & .99 [.96, 1.00] & .92 (2) & F1 or rating of screen elements or states & Scores the screen, not what the action changed & The change, with enough tasks for small gains\\
Tools and code & 7 & .81 [.70, .92] & .56 [.37, .78] (5) & Accuracy of an outcome, similarity of outputs & Skill on one task may not transfer & $P$ on the task of $D$\\
Social and scientific & 3 & .96 & 1.00 (2) & Accuracy or F1 of the next reply or decision & Several outcomes are acceptable & Several references, or their distribution\\
\bottomrule
\end{tabularx}
\caption{Concordance and prediction scores by domain in the \nStudies{} pooled studies. \emph{Other pairs} do not set a proposed method against an alternative, and the number of studies that have them is in parentheses. No interval is given below four studies.}\label{tab:domains}
\end{table*}

%% file: generated/tab_slices.tex
\begin{table*}[t]\centering\gridtext\scriptsize\setlength{\extrarowheight}{0pt}\renewcommand{\arraystretch}{1.02}
\begin{tabular}{@{}lrrrl@{}}
\toprule
\textbf{Slice} & \textbf{Studies} & \textbf{C/D} & \textbf{Pair share} & \textbf{Study mean [95\% interval]}\\
\midrule
\groupbar{5}{Main comparisons}
All pooled studies & 41 & 935/358 & .72 & .84 [.79, .90]\\
First sample & 21 & 159/63 & .72 & .87 [.79, .94]\\
Second sample & 19 & 756/274 & .73 & .83 [.76, .91]\\
Pairs with one proposed method & 35 & 369/107 & .78 & .90 [.84, .95]\\
All other pairs (no proposed method against an alternative) & 26 & 566/251 & .69 & .75 [.66, .84]\\
Predictions used while acting & 34 & 882/330 & .73 & .85 [.78, .91]\\
Predictions used in training & 9 & 53/28 & .65 & .81 [.70, .91]\\
Prediction gap under 10 points & 28 & 322/210 & .61 & .72 [.62, .81]\\
Prediction gap of 10 points or more & 27 & 437/119 & .79 & .90 [.83, .96]\\
Cells with at least three variants & 21 & 838/313 & .73 & .80 [.72, .87]\\
\groupbar{5}{Other pairs only (no proposed method against an alternative)}
First sample & 12 & 76/44 & .63 & .73 [.62, .86]\\
Second sample & 14 & 490/207 & .70 & .76 [.62, .89]\\
Predictions used while acting & 21 & 542/231 & .70 & .78 [.68, .87]\\
Predictions used in training & 6 & 24/20 & .55 & .68 [.48, .87]\\
Ties count as half & 26 & 566/251 & .68 & .73 [.65, .82]\\
Without four studies that have one untied pair each & 22 & 562/251 & .69 & .70 [.61, .80]\\
Without three studies whose two scores come from different tasks or datasets & 23 & 559/248 & .69 & .75 [.66, .84]\\
Peer-reviewed studies & 11 & 265/80 & .77 & .74 [.61, .87]\\
Gap under 10 points & 17 & 177/141 & .56 & .57 [.45, .69]\\
Gap of 10 points or more & 17 & 289/88 & .77 & .81 [.71, .92]\\
\groupbar{5}{Eligibility reassessment and model comparability}
Initial eligibility (same task and agent as reported) & 55 & 1066/392 & .73 & .85 [.80, .90]\\
Strict core: scope clear, $P$ and $D$ on different outcomes & 39 & 930/358 & .72 & .83 [.78, .89]\\
\quad other pairs only & 26 & 566/251 & .69 & .75 [.66, .84]\\
Same backbone for both world models & 30 & 385/204 & .65 & .85 [.78, .91]\\
Different backbones & 17 & 352/115 & .75 & .84 [.74, .93]\\
Same backbone, other pairs only & 17 & 209/143 & .59 & .74 [.59, .87]\\
Different backbones, other pairs only & 11 & 253/78 & .76 & .78 [.65, .91]\\
World model and agent share weights & 6 & 34/20 & .63 & .79 [.66, .92]\\
Separate weights & 35 & 901/338 & .73 & .85 [.79, .91]\\
\groupbar{5}{Robustness}
Peer-reviewed studies & 21 & 466/141 & .77 & .85 [.77, .93]\\
Without variants that differ in other training choices & 38 & 927/356 & .72 & .84 [.78, .90]\\
Without two studies on toy or program-only domains & 39 & 904/341 & .73 & .85 [.79, .90]\\
With the excluded near-eligible studies & 64 & 1049/394 & .73 & .83 [.78, .88]\\
Without shuffled, random, and persistence controls & 40 & 907/344 & .73 & .85 [.79, .90]\\
\quad other pairs only & 24 & 517/227 & .69 & .78 [.69, .87]\\
Values read twice in the first extraction & 36 & 897/350 & .72 & .82 [.76, .88]\\
Without studies whose two scores come from different tasks & 34 & 910/354 & .72 & .83 [.76, .89]\\
Resolved pairs only, without PatchWorld & 8 & 36/5 & .88 & .92 [.84, .98]\\
Without four studies that predict a verdict close to success & 37 & 859/342 & .72 & .85 [.79, .90]\\
\quad other pairs only & 23 & 531/242 & .69 & .75 [.65, .85]\\
Other pairs only, second set of labels & 26 & 506/204 & .71 & .74 [.65, .84]\\
\quad and gap under 10 points & 17 & 154/112 & .58 & .57 [.45, .69]\\
Other pairs only, gap under 5 points & 17 & 117/98 & .54 & .56 [.39, .72]\\
Other pairs only, gap under 20 points & 21 & 306/186 & .62 & .69 [.57, .81]\\
\groupbar{5}{Exploratory}
One-step prediction score & 35 & 877/339 & .72 & .85 [.79, .91]\\
Multi-step or whole-episode prediction score & 6 & 58/19 & .75 & .80 [.68, .92]\\
Outcome is success or return in an episode & 34 & 844/349 & .71 & .83 [.76, .89]\\
Outcome is a single choice or other score & 7 & 91/9 & .91 & .92 [.82, .98]\\
Trained world models & 28 & 380/81 & .82 & .88 [.82, .94]\\
Prompted world models & 2 & 6/1 & .86 & .83\\
Programs & 10 & 543/276 & .66 & .72 [.60, .84]\\
Use: foresight & 8 & 91/24 & .79 & .86 [.74, .97]\\
Use: selection & 22 & 785/312 & .72 & .82 [.74, .90]\\
Use: simulator & 4 & 22/1 & .96 & .97 [.92, 1.00]\\
Use: auxiliary & 7 & 37/21 & .64 & .82 [.69, .94]\\
Score compares the whole next observation or state & 15 & 559/278 & .67 & .81 [.70, .90]\\
Score covers part of the state or one outcome & 18 & 173/38 & .82 & .85 [.77, .93]\\
Score is a rating by a language model & 8 & 203/42 & .83 & .88 [.77, .97]\\
Neither variant is by the authors & 14 & 154/51 & .75 & .79 [.63, .93]\\
A variant by the authors against an outside one, not proposed & 13 & 279/108 & .72 & .76 [.59, .90]\\
Both variants by the authors, neither proposed & 11 & 84/68 & .55 & .68 [.54, .82]\\
Trained, other pairs only & 16 & 192/64 & .75 & .76 [.65, .87]\\
Programs, other pairs only & 8 & 368/186 & .66 & .70 [.53, .88]\\
\bottomrule
\end{tabular}
\caption{Concordance by slice. The study mean gives each study the same weight, and its interval comes from resampling studies. The pair share gives each untied pair the same weight, so it is dominated by three studies with many variants. No slice was registered in advance, and all are exploratory except that the split by proposed method was first made on the first sample and then repeated on the second. \emph{Other pairs} are those that do not set the proposed method against an alternative. Whether the forecast is used while acting or in training is coded per cell, so \bothRoles{} studies count in both rows. Further slices of the other pairs by use and kind of score are in Figure~\ref{fig:tree}, and by domain in Table~\ref{tab:domains}. For proposed-method pairs, agreement of \ownExpC{} is expected from win rates alone. The three rows on authorship leave out shuffled, random, and persistence controls. The backbone rows leave out \bbUnclear{} pairs, ties included, whose backbone is not stated.}\label{tab:slices}
\end{table*}

%% file: generated/tab_studies.tex
\begin{table*}[p]\centering\gridtext\scriptsize\setlength{\tabcolsep}{3pt}
\begin{tabularx}{\textwidth}{@{}L{.185\textwidth}L{.066\textwidth}L{.066\textwidth}YL{.125\textwidth}rrrrrrr@{}}
\toprule
& & & & & \multicolumn{5}{c}{\textbf{All pairs}} & \multicolumn{2}{c}{\textbf{Other pairs}}\\ \cmidrule(lr){6-10}\cmidrule(l){11-12}
\textbf{Study} & \textbf{Substrate} & \textbf{Use} & \textbf{Prediction measure} & \textbf{Decision outcome} & \textbf{Cells} & \textbf{C/D} & \textbf{Ties} & \textbf{Conc.} & \textbf{Top-1} & \textbf{C/D} & \textbf{Conc.}\\
\midrule
\citet{Zhang2026WorldEvolver} & Prompted & Foresight & Next observation, exact match & Success & 4 & 4/0 & 0 & 1.00 & 4/4 & 4/0 & 1.00\\
\citet{li2026word2world} & Trained & Selection & Next state, exact match & Success on replay & 28 & 15/13 & 0 & .54 & 15/28 & 15/13 & .54\\
\citet{chae2025wma} & Trained & Selection & Next observation, coverage & Success & 1 & 1/0 & 0 & 1.00 & 1/1 & -- & --\\
\citet{gkountouras2025causality} & Other & Selection & Causal inference accuracy & Planning success & 6 & 6/0 & 0 & 1.00 & 6/6 & -- & --\\
\citet{dainese2024gifmcts} & Program & Selection & Transition accuracy & Return & 14 & 18/17 & 49 & .56 & 2.33/9 & 7/7 & .50\\
\citet{dong2026mindstudio} & Program & Foresight & Next state of chosen action & Game score & 15 & 17/11 & 17 & .61 & 5/11 & 5/4 & .56\\
\citet{chen2026selfsim} & Prompted & Selection & Failed actions simulated as done & Decision accuracy & 3 & 2/1 & 0 & .67 & 2/3 & 2/1 & .67\\
\citet{piriyakulkij2025poeworld} & Program & Selection & Next observation accuracy & Score, plans solved & 3 & 2/0 & 1 & 1.00 & 2/2 & -- & --\\
\citet{koh2026gworld} & Trained & Selection & Similarity to true next screen & Action choice & 8 & 24/0 & 0 & 1.00 & 8/8 & 8/0 & 1.00\\
\citet{zheng2026code2world} & Trained & Selection & Element alignment & Success & 1 & 9/1 & 0 & .90 & 1/1 & 5/1 & .83\\
\citet{cao2026mobiledreamer} & Trained & Foresight & Screen elements, F1 & Success & 1 & 1/0 & 0 & 1.00 & 1/1 & -- & --\\
\citet{li2026dwm} & Trained & Selection & Next state, judged & Action preference & 3 & 3/0 & 0 & 1.00 & 3/3 & -- & --\\
\citet{su2026software} & Trained & Auxiliary & Broken components, F1 & Return & 1 & 1/0 & 0 & 1.00 & 1/1 & -- & --\\
\citet{wu2025rlvrworld} & Trained & Selection & Page change, F1 & Success & 1 & 1/0 & 0 & 1.00 & 1/1 & -- & --\\
\citet{schwoebel2026worldtime} & Program & Simulator & Rollout exact match & Return & 1 & 13/0 & 2 & 1.00 & 1/1 & 8/0 & 1.00\\
\citet{che2026audit} & Trained & Auxiliary & Next observation, judged & Pass rate & 5 & 12/13 & 0 & .56 & 3/5 & 12/13 & .56\\
\citet{lu2026paw} & Trained & Auxiliary & Next observation, multiple choice & Success & 1 & 1/0 & 0 & 1.00 & 1/1 & -- & --\\
\citet{yu2026dynamind} & Trained & Auxiliary & Imagined next state, judged & Success & 4 & 3/1 & 0 & .75 & 3/4 & 1/1 & .50\\
\citet{li2026prevision} & Trained & Auxiliary & Test outcome accuracy & Issues resolved & 2 & 15/5 & 0 & .75 & 1/2 & 8/4 & .67\\
\citet{zuo2026agentworld} & Trained & Simulator & Simulation score & Benchmark score & 2 & 2/0 & 0 & 1.00 & 2/2 & -- & --\\
\citet{wang2026memwm} & Trained & Selection & State fidelity & Success & 8 & 9/1 & 0 & .88 & 7/8 & 1/0 & 1.00\\
\bottomrule
\end{tabularx}
\caption{Pooled studies, first sample. C/D gives concordant and discordant pairs. \emph{Conc.} averages the concordant share over the cells of a study. \emph{Top-1} counts cells in which the variant with the best prediction score also has the best decision outcome, with ties shared. Cells whose variants all tie on either measure are left out of Top-1. The last two columns leave out pairs that set a proposed method against an alternative, and a dash means that the study has no other pairs. \citet{gkountouras2025causality} trains a causal model, which fits none of the three ways of building.}\label{tab:studies-first}
\end{table*}
\begin{table*}[p]\centering\gridtext\scriptsize\setlength{\tabcolsep}{3pt}
\begin{tabularx}{\textwidth}{@{}L{.185\textwidth}L{.066\textwidth}L{.066\textwidth}YL{.125\textwidth}rrrrrrr@{}}
\toprule
& & & & & \multicolumn{5}{c}{\textbf{All pairs}} & \multicolumn{2}{c}{\textbf{Other pairs}}\\ \cmidrule(lr){6-10}\cmidrule(l){11-12}
\textbf{Study} & \textbf{Substrate} & \textbf{Use} & \textbf{Prediction measure} & \textbf{Decision outcome} & \textbf{Cells} & \textbf{C/D} & \textbf{Ties} & \textbf{Conc.} & \textbf{Top-1} & \textbf{C/D} & \textbf{Conc.}\\
\midrule
\citet{lymperopoulos2026cassandra} & Program & Selection & Transition accuracy or error & Survival, budget & 2 & 4/2 & 3 & .67 & 0/1 & 3/0 & 1.00\\
\citet{liu2026statealias} & Trained & Foresight & Next screen outcome & Success & 2 & 2/0 & 0 & 1.00 & 2/2 & -- & --\\
\citet{bai2026patchworld} & Program & Selection & Next observation, token F1 & Success & 10 & 149/148 & 47 & .50 & 1/10 & 114/118 & .49\\
\citet{hu2025agent2world} & Program & Selection & State, reward, and end accuracy & Return & 2 & 271/71 & 0 & .79 & 2/2 & 195/51 & .79\\
\citet{yu2025dynathink} & Trained & Auxiliary & Imagined outcome, judged & Success & 1 & 1/0 & 0 & 1.00 & 1/1 & -- & --\\
\citet{pappa2026dillo} & Trained & Selection & Outcome description fidelity & Steering success & 8 & 4/4 & 0 & .50 & 4/8 & 4/4 & .50\\
\citet{tong2026playsmith} & Program & Selection & Entity positions, F1 & Return & 1 & 43/2 & 0 & .96 & 1/1 & 34/2 & .94\\
\citet{hou2026fedworld} & Program & Foresight & Next state, exact match & Success & 2 & 6/4 & 2 & .60 & 1/2 & 2/4 & .33\\
\citet{copet2025cwm} & Trained & Auxiliary & Program output accuracy & Issues resolved & 1 & 4/2 & 0 & .67 & 1/1 & 1/2 & .33\\
\citet{singh2026parallelcode} & Trained & Foresight & Race outcome accuracy & Race-free programs & 4 & 53/7 & 0 & .88 & 4/4 & 23/1 & .96\\
\citet{zeng2026artis} & Trained & Foresight & Tool output similarity & Success & 1 & 7/2 & 1 & .78 & 0/1 & 2/2 & .50\\
\citet{huang2026behavior} & Trained & Selection & Next observation, exact match & Success & 18 & 13/3 & 2 & .81 & 13/16 & -- & --\\
\citet{zhang2026hyperworld} & Trained & Selection & Effects, exact match & Planning success & 1 & 3/0 & 0 & 1.00 & 1/1 & 1/0 & 1.00\\
\citet{ashok2026train} & Trained & Selection & Next observation, judged & Normalised reward & 20 & 172/27 & 1 & .86 & 17/20 & 97/22 & .82\\
\citet{ni2026eventworlds} & Trained & Selection & Next state, exact match & Success & 3 & 12/1 & 0 & .94 & 2/3 & 12/1 & .94\\
\citet{zhang2026starwm} & Trained & Foresight & Resource forecast error & Win rate & 1 & 1/0 & 0 & 1.00 & 1/1 & -- & --\\
\citet{ju2026insider} & Trained & Simulator & Next decision accuracy & Attack strength & 1 & 3/0 & 0 & 1.00 & 1/1 & 1/0 & 1.00\\
\citet{li2026forgelm} & Trained & Selection & False acceptance of designs & Compliant designs & 4 & 4/0 & 0 & 1.00 & 4/4 & -- & --\\
\citet{naous2026usersim} & Trained & Simulator & Critique prediction, F1 & Checklist score & 3 & 4/1 & 0 & .89 & 2/3 & 1/0 & 1.00\\
\citet{lehrach2025codegames} & Program & Selection & Transition accuracy & Payoff or win rate & 54 & 20/21 & 13 & .49 & 20/41 & -- & --\\
\bottomrule
\end{tabularx}
\caption{Pooled studies, second sample. Columns as in Table~\ref{tab:studies-first}. \citet{lehrach2025codegames} entered the pool through the recall assessment in Appendix~\ref{app:search}. Its cells are combinations of game, agent, opponent, and seat.}\label{tab:studies-second}
\end{table*}

%% file: generated/tab_low.tex
\begin{table*}[p]\centering\gridtext\scriptsize
\begin{tabularx}{\textwidth}{@{}L{.17\textwidth}rrYL{.27\textwidth}l@{}}
\toprule
\textbf{Study} & \textbf{Conc.} & \textbf{Reversals} & \textbf{What the paper shows} & \textbf{Do the authors discuss it?} & \textbf{Condition}\\
\midrule
\groupbar{6}{The prediction scores are nearly equal}
\citet{li2026word2world} & .54 & 13 & Two fine-tuned models differ by at most 1.8 points in accuracy & Not discussed & --\\
\citet{lehrach2025codegames} & .49 & 21 & 14 of 21 reversals have accuracies within 1.3 points, the other 7 are unexplained & Not discussed & --\\
\groupbar{6}{The score leaves out what the choice depends on}
\citet{bai2026patchworld} & .50 & 148 & Token F1 rewards boilerplate text & Main finding, but their own measures of action contrast correlate no better & 3\\
\citet{pappa2026dillo} & .50 & 4 & $P$ scores the description, while the agent acts on a separate verdict & Not discussed & 3\\
\citet{dainese2024gifmcts} & .56 & 17 & Average accuracy hides rare final states that carry the reward & In general terms & 3\\
\citet{dong2026mindstudio} & .61 & 11 & The score rewards predictions for idle actions & Discussed for one game, with exploration as a second cause & 3\\
\citet{hou2026fedworld} & .60 & 4 & The first test split holds only rules that the client already has & In part & 3\\
\citet{lymperopoulos2026cassandra} & .67 & 2 & Accuracy misses how variables depend on each other & Discussed & 3\\
\groupbar{6}{The agent fails for another reason or learns nothing new}
\citet{che2026audit} & .56 & 13 & The trained agent writes actions that cannot be executed & Main finding & 2, 4\\
\citet{chen2026selfsim} & .67 & 1 & The forecast repeats what the scorer knows, and the one reversal is 0.2 points & Discussed & 1\\
\groupbar{6}{Not explained}
\citet{copet2025cwm} & .67 & 2 & Better prediction of short programs leaves repository repair unchanged & Reported without a reason & --\\
\bottomrule
\end{tabularx}
\caption{The studies with a concordance of .70 or less. \emph{Reversals} counts pairs in which the better predictor has the worse outcome. The last column names the condition of Section~\ref{sec:when} that the evidence points to. The grouping is our reading of the paper and was not tested. In five of the studies few trials are a second possible cause.}\label{tab:low}
\end{table*}

%% file: generated/tab_evid.tex
\begin{table*}[p]\centering\gridtext\scriptsize
\begin{tabularx}{\textwidth}{@{}L{.17\textwidth}L{.27\textwidth}YL{.12\textwidth}@{}}
\toprule
\textbf{Study} & \textbf{What was changed} & \textbf{Result} & \textbf{Reading}\\
\midrule
\groupbar{4}{Condition 1: foresight has value}
\citet{chen2026selfsim} & True outcomes against reranking without them, ALFWorld & +8.1 to +11.0 points on 1,590 single choices with three agents, but +2.5 to +7.2 when objects that the action reveals are hidden. About +7 on 134 episodes with two agents & supports\\
\citet{singh2026parallelcode} & True race report in the repair prompt & +5.6 and +5.4 for two open models, at most +1.0 for two commercial ones & depends on agent\\
\citet{zeng2026artis} & True tool outputs against self-review & About +7 on BFCL (six agents) and +2 on ACEBench (five agents) & supports\\
\citet{gao2026wmppo} & A learned critic that ranks true outcomes, against a majority vote over four samples, ALFWorld & 65.3\% with an old list of actions and 70.4\% with a fresh one, against 56.9\%. With newly revealed objects hidden 59.1\%. The gain mixes the critic with the outcome & supports in part\\
\citet{nguyen2026computeruse} & True look-ahead against ranking without it, OSWorld & +4.2 and +3.2 at two steps, near zero with a tutorial & depends on set-up\\
\groupbar{4}{Condition 2: the agent can use a forecast}
\citet{qian2026foresight} & Exact copy of the environment offered or forced as a tool & 36 combinations: 21 fall and 10 rise when offered, 29 fall and one rises when forced & supports\\
\citet{zhao2026guardrails} & The same risk forecast as advice or as a gate & Rule adherence rises in two of four agents with advice, in four of four with the gate, three complete fewer tasks & supports\\
\groupbar{4}{Condition 3: preservation of action rankings}
\citet{mao2026errors} & Correct only one kind of reward error, WebShop & 60.5\% with false successes fixed, 55.0\% with all fixed, 45.0\% with none (one run, 200 tasks) & supports\\
\citet{chen2026selfsim} & Correct only whether the action succeeded & +2.1 to +5.2 points in three models, but a prompt that cuts the same error from 86\% to 32\% gains nothing & mixed\\
\citet{su2026software} & Rank correlation of two scores with ranking regret & $-.93$ for pairwise order, $-.56$ for the set of components that the change breaks, and the first is close to regret by definition & weak support\\
\groupbar{4}{Condition 4: contribution of predictive information}
\citet{chen2026selfsim} & Wrong forecasts shown when choosing: the forecasts for the four candidate actions swapped among them, or the true outcome with success and failure reversed & Single choices: $-5.2$ to $-8.2$ and $-7.5$ to $-9.8$ against no forecast, three agents. Whole episodes, one agent: 76.1\% with swapped forecasts, 81.3\% with none, 90.3\% with its own forecast & supports\\
\citet{chen2026selfsim} & Notes that recall past observations and predict nothing, whole episodes & 87.3\% against 90.3\% with its own forecast for one agent, 72.4\% against 76.9\% for the other & mixed\\
\citet{Zhang2026WorldEvolver} & Noisy and true forecasts in the prompt & Noise lowers and truth raises the agreement with a teacher's actions, one agent, shown only in a figure & supports\\
\citet{tong2026playsmith} & Action labels shuffled while the predictor is built & Return .204 against .299 with true labels & supports\\
\citet{li2026prevision} & The model's own forecast that the tests pass turned into the opposite & The share of runs that stop changes by $-2.4$ points [$-5.3$, $.2$] (136 decision points) & little effect\\
\citet{tang2026beyond} & Evaluator with and without the predicted screen & AUROC differs by less than .001, offline & fails here\\
\citet{che2026audit} & Mismatched targets in prediction training & 34.6\% against 37.3\% with true targets and 11.5\% before. Without a list of legal actions 14.5\% against 9.0\%. No arm is rewarded for the task & fails here\\
\citet{lu2026paw} & Shuffled targets next to a task reward & 72.2 against 77.9 with true targets and 70.0 without, three seeds & supports\\
\citet{schwoebel2026worldtime} & Corrupted labels in prediction training & Accuracy on unseen programs, not a decision: 6\% against 40\% with true labels & indirect\\
\bottomrule
\end{tabularx}
\caption{Evidence for the four conditions of Section~\ref{sec:when}: studies that hold the agent fixed and change the prediction or its use. \emph{Reading} says whether the result fits the condition.}\label{tab:evid}
\end{table*}

%% file: generated/tab_ptype.tex
\begin{table*}[p]\centering\gridtext\scriptsize
\begin{tabularx}{\textwidth}{@{}L{.21\textwidth}L{.055\textwidth}Y@{}}
\toprule
\textbf{Study} & \textbf{Kind} & \textbf{What the prediction score compares}\\
\midrule
\citet{Zhang2026WorldEvolver} & Whole & Share of next observations predicted exactly after normalization.\\
\citet{li2026word2world} & Whole & Share of test steps where the predicted next observation (with reward) exactly matches the true one.\\
\citet{chae2025wma} & Judged & Share of sentences in the true next observation that a GPT-4o judge finds covered by the predicted observation.\\
\citet{gkountouras2025causality} & Whole & Match between predicted and actual causal variables after N actions (boulder position left out, iTHOR coordinates binned).\\
\citet{dainese2024gifmcts} & Whole & Share of test transitions whose next state, reward and done signal the written code reproduces exactly, equally weighted.\\
\citet{dong2026mindstudio} & Part & Share of chosen-action previews that end at the same extracted player pixel position as the real game.\\
\citet{chen2026selfsim} & Part & Share of actions that fail in the environment but that the model simulates as executed.\\
\citet{piriyakulkij2025poeworld} & Whole & Accuracy of the predicted next object-level observation on 1000 random test frames.\\
\citet{koh2026gworld} & Whole & Embedding similarity between the predicted and the true next screen, mean of two encoders.\\
\citet{zheng2026code2world} & Judged & Rating by a vision-language model, which sees both screens, of how well the elements of the predicted screen match the true next one.\\
\citet{cao2026mobiledreamer} & Part & F1 of predicted interface elements against the elements of the true next screen sketch.\\
\citet{li2026dwm} & Judged & Share of cases where a judge who reads only the predicted state picks the true next state over the next state of another action.\\
\citet{su2026software} & Part & F1 between the predicted and the true set of components whose execution state changes.\\
\citet{wu2025rlvrworld} & Part & F1 between predicted and true changed items of the web page after an action.\\
\citet{schwoebel2026worldtime} & Whole & Share of multi-step rollouts that the model reproduces exactly.\\
\citet{che2026audit} & Judged & Share of held-out transitions where an LLM judge says the predicted next observation correctly describes what the action did.\\
\citet{lu2026paw} & Whole & Share of cases where the model picks the true next observation out of eight, the others coming from other actions in the same state.\\
\citet{yu2026dynamind} & Judged & Score from 0 to 1 that a judge model gives to the agent's imagined next states against the true ones, averaged over turns.\\
\citet{li2026prevision} & Part & Accuracy of predicting whether the hidden official tests pass, that is whether the issue is resolved.\\
\citet{zuo2026agentworld} & Judged & Mean judge rating on format, factuality, consistency, realism and quality of predicted observations, with the true observation shown.\\
\citet{lymperopoulos2026cassandra} & Part & Accuracy on the deterministic categorical variables of the next state (MAPs), or error of the predicted Money variable (CoffeeShop).\\
\citet{liu2026statealias} & Part & Share of branches whose generated next screen shows the correct outcome for the tested state fact.\\
\citet{bai2026patchworld} & Whole & Token overlap between the predicted and the logged next observation, one step ahead.\\
\citet{hu2025agent2world} & Whole & Mean of three exact-match checks per transition: next state, reward and done flag.\\
\citet{yu2025dynathink} & Judged & Share of simulations in the thinking that GPT-4o judges correct given the next observation.\\
\citet{pappa2026dillo} & Part & Share of movement and relation labels for gripper and objects in the predicted description that match the true simulator change.\\
\citet{tong2026playsmith} & Part & F1 of predicted object boxes against the recorded boxes one step ahead, matched at IoU 0.5.\\
\citet{hou2026fedworld} & Part & Share of cases where the predicted abstract effect exactly matches the reference after normalization, on locally covered rules.\\
\citet{copet2025cwm} & Whole & Share of short Python functions whose exact output for a given input the model predicts correctly.\\
\citet{singh2026parallelcode} & Part & How often the model correctly predicts whether a program contains a data race.\\
\citet{zeng2026artis} & Whole & Embedding cosine similarity between the simulated tool output and the output of real execution.\\
\citet{huang2026behavior} & Whole & Share of held-out transitions where the predicted next observation exactly matches the true one.\\
\citet{zhang2026hyperworld} & Part & Share of steps where the predicted set of added and removed facts equals the true set.\\
\citet{ashok2026train} & Judged & An LM judge (Gemma-4-31B) rates from 1 to 10 how well the predicted next observation matches the real one in meaning.\\
\citet{ni2026eventworlds} & Whole & Share of transitions whose complete predicted next board is exactly right.\\
\citet{zhang2026starwm} & Part & Relative error of the predicted mineral count five seconds ahead, one field of the predicted observation.\\
\citet{ju2026insider} & Part & How often the generated reply of a benign agent carries the answer option that the real agent gave.\\
\citet{li2026forgelm} & Part & Share of designs that fail the solver check but that the model accepts as compliant.\\
\citet{naous2026usersim} & Part & F1 for whether the simulated user turn criticises the assistant when the real user turn at that point does.\\
\citet{wang2026memwm} & Part & Match (fact F1, or weighted field score on WebShop) between structured facts taken from the predicted and the true next state.\\
\citet{lehrach2025codegames} & Whole & Share of held-out transitions that the written game code reproduces.\\
\bottomrule
\end{tabularx}
\caption{What the prediction score compares with the truth in each pooled study. \emph{Whole}: the complete next observation, state, or output. \emph{Part}: some fields of it or one outcome. \emph{Judged}: a language model rates the match with the true outcome.}\label{tab:ptype}
\end{table*}

%% file: generated/tab_grid.tex
\begin{table*}[p]\centering\gridtext\scriptsize
\begin{tabular}{@{}l*{5}{c}@{\hspace{14pt}}*{5}{c}@{}}
\toprule
& \multicolumn{5}{c}{\textbf{Properties}} & \multicolumn{5}{c}{\textbf{Controls}}\\ \cmidrule(r){2-6}\cmidrule{7-11}
\textbf{Study} & Ranking & \shortstack{Action\\ordering} & Gain & \shortstack{Trial\\reliability} & Transfer & \shortstack{No world\\model} & \shortstack{Matched\\compute} & Uncertainty & \shortstack{True\\outcome} & \shortstack{Wrong\\predictions}\\
\midrule
\citet{Zhang2026WorldEvolver} &  &  & \cmark & \cmark &  & \cmark &  & \cmark & \cmark & \cmark\\
\citet{li2026word2world} &  &  &  & \textcolor{ink}{$\circ$} & \textcolor{ink}{$\circ$} & \cmark &  &  & \cmark & \\
\citet{chae2025wma} &  & \textcolor{ink}{$\circ$} &  &  & \textcolor{ink}{$\circ$} & \cmark &  &  & \textcolor{ink}{$\circ$} & \\
\citet{gkountouras2025causality} &  &  & \textcolor{ink}{$\circ$} &  &  &  &  &  &  & \\
\citet{dainese2024gifmcts} & \textcolor{ink}{$\circ$} &  & \textcolor{ink}{$\circ$} &  &  &  & \cmark & \textcolor{ink}{$\circ$} & \cmark & \\
\citet{dong2026mindstudio} & \textcolor{ink}{$\circ$} & \textcolor{ink}{$\circ$} &  &  & \cmark &  & \textcolor{ink}{$\circ$} &  & \cmark & \\
\citet{chen2026selfsim} &  & \cmark &  & \cmark &  & \cmark & \textcolor{ink}{$\circ$} & \cmark & \cmark & \cmark\\
\citet{piriyakulkij2025poeworld} &  &  &  &  & \cmark & \cmark &  & \textcolor{ink}{$\circ$} &  & \\
\citet{koh2026gworld} & \textcolor{ink}{$\circ$} & \textcolor{ink}{$\circ$} & \cmark &  & \cmark & \cmark &  &  &  & \\
\citet{zheng2026code2world} & \textcolor{ink}{$\circ$} &  & \textcolor{ink}{$\circ$} &  & \textcolor{ink}{$\circ$} & \cmark &  &  &  & \\
\citet{cao2026mobiledreamer} &  &  &  &  &  & \cmark &  &  &  & \\
\citet{li2026dwm} &  & \cmark &  &  & \textcolor{ink}{$\circ$} & \cmark &  &  &  & \\
\citet{su2026software} & \cmark & \cmark & \textcolor{ink}{$\circ$} & \textcolor{ink}{$\circ$} & \cmark & \cmark & \cmark & \textcolor{ink}{$\circ$} & \cmark & \cmark\\
\citet{wu2025rlvrworld} &  &  &  &  &  &  &  &  &  & \\
\citet{schwoebel2026worldtime} & \textcolor{ink}{$\circ$} &  &  & \cmark & \textcolor{ink}{$\circ$} & \cmark & \textcolor{ink}{$\circ$} & \textcolor{ink}{$\circ$} & \cmark & \cmark\\
\citet{che2026audit} & \textcolor{ink}{$\circ$} &  & \cmark &  &  & \cmark & \cmark & \textcolor{ink}{$\circ$} &  & \cmark\\
\citet{lu2026paw} &  & \cmark &  &  & \textcolor{ink}{$\circ$} & \cmark & \cmark & \textcolor{ink}{$\circ$} &  & \cmark\\
\citet{yu2026dynamind} & \cmark & \textcolor{ink}{$\circ$} &  & \textcolor{ink}{$\circ$} & \textcolor{ink}{$\circ$} & \textcolor{ink}{$\circ$} &  & \cmark & \cmark & \\
\citet{li2026prevision} & \textcolor{ink}{$\circ$} &  & \textcolor{ink}{$\circ$} & \textcolor{ink}{$\circ$} & \cmark & \cmark & \textcolor{ink}{$\circ$} &  &  & \cmark\\
\citet{zuo2026agentworld} &  &  &  &  & \textcolor{ink}{$\circ$} & \cmark &  &  & \cmark & \\
\citet{wang2026memwm} &  &  & \textcolor{ink}{$\circ$} &  & \textcolor{ink}{$\circ$} & \cmark & \cmark &  &  & \\
\bottomrule
\end{tabular}
\caption{First-sample codes after resolution of disagreements in a third reading. \cmark{} means reported and $\circ$ means partly reported. An empty cell indicates no evidence in the reviewed material. ``Wrong predictions'' was coded only in the second pass.}\label{tab:grid-first}
\end{table*}
\begin{table*}[p]\centering\gridtext\scriptsize
\begin{tabular}{@{}l*{5}{c}@{\hspace{14pt}}*{5}{c}@{}}
\toprule
& \multicolumn{5}{c}{\textbf{Properties}} & \multicolumn{5}{c}{\textbf{Controls}}\\ \cmidrule(r){2-6}\cmidrule{7-11}
\textbf{Study} & Ranking & \shortstack{Action\\ordering} & Gain & \shortstack{Trial\\reliability} & Transfer & \shortstack{No world\\model} & \shortstack{Matched\\compute} & Uncertainty & \shortstack{True\\outcome} & \shortstack{Wrong\\predictions}\\
\midrule
\citet{lymperopoulos2026cassandra} & \textcolor{ink}{$\circ$} &  & \textcolor{ink}{$\circ$} &  &  &  & \textcolor{ink}{$\circ$} & \cmark & \textcolor{ink}{$\circ$} & \\
\citet{liu2026statealias} &  &  &  &  & \textcolor{ink}{$\circ$} & \cmark & \textcolor{ink}{$\circ$} & \textcolor{ink}{$\circ$} &  & \\
\citet{bai2026patchworld} & \cmark & \cmark &  &  &  & \textcolor{ink}{$\circ$} & \textcolor{ink}{$\circ$} & \cmark &  & \\
\citet{hu2025agent2world} & \textcolor{ink}{$\circ$} &  & \textcolor{ink}{$\circ$} &  &  &  &  &  & \cmark & \\
\citet{yu2025dynathink} & \cmark &  & \textcolor{ink}{$\circ$} &  & \textcolor{ink}{$\circ$} & \cmark & \textcolor{ink}{$\circ$} & \cmark &  & \\
\citet{pappa2026dillo} &  &  &  & \textcolor{ink}{$\circ$} & \textcolor{ink}{$\circ$} & \cmark &  &  &  & \\
\citet{tong2026playsmith} & \textcolor{ink}{$\circ$} &  & \textcolor{ink}{$\circ$} &  &  & \cmark & \cmark &  &  & \cmark\\
\citet{hou2026fedworld} & \textcolor{ink}{$\circ$} &  & \textcolor{ink}{$\circ$} &  &  & \cmark & \textcolor{ink}{$\circ$} & \textcolor{ink}{$\circ$} &  & \\
\citet{copet2025cwm} & \textcolor{ink}{$\circ$} &  & \textcolor{ink}{$\circ$} &  &  & \cmark & \cmark &  &  & \\
\citet{singh2026parallelcode} & \textcolor{ink}{$\circ$} & \cmark & \textcolor{ink}{$\circ$} &  & \cmark & \cmark &  &  & \cmark & \\
\citet{zeng2026artis} & \textcolor{ink}{$\circ$} &  & \textcolor{ink}{$\circ$} &  & \textcolor{ink}{$\circ$} & \cmark & \textcolor{ink}{$\circ$} &  & \cmark & \\
\citet{huang2026behavior} & \textcolor{ink}{$\circ$} &  &  & \cmark & \textcolor{ink}{$\circ$} & \cmark &  & \cmark & \textcolor{ink}{$\circ$} & \\
\citet{zhang2026hyperworld} & \textcolor{ink}{$\circ$} &  & \textcolor{ink}{$\circ$} & \textcolor{ink}{$\circ$} & \textcolor{ink}{$\circ$} & \textcolor{ink}{$\circ$} & \cmark &  &  & \\
\citet{ashok2026train} & \textcolor{ink}{$\circ$} &  & \textcolor{ink}{$\circ$} &  & \textcolor{ink}{$\circ$} & \cmark &  & \cmark & \cmark & \\
\citet{ni2026eventworlds} & \textcolor{ink}{$\circ$} & \textcolor{ink}{$\circ$} &  & \textcolor{ink}{$\circ$} & \textcolor{ink}{$\circ$} & \cmark &  & \textcolor{ink}{$\circ$} & \cmark & \\
\citet{zhang2026starwm} &  &  &  &  &  & \cmark &  & \textcolor{ink}{$\circ$} &  & \\
\citet{ju2026insider} &  & \textcolor{ink}{$\circ$} & \textcolor{ink}{$\circ$} &  & \textcolor{ink}{$\circ$} & \cmark &  & \cmark &  & \\
\citet{li2026forgelm} &  & \textcolor{ink}{$\circ$} &  & \cmark & \cmark & \cmark & \textcolor{ink}{$\circ$} & \cmark & \cmark & \\
\citet{naous2026usersim} &  &  & \textcolor{ink}{$\circ$} & \textcolor{ink}{$\circ$} & \textcolor{ink}{$\circ$} & \cmark &  & \cmark &  & \\
\citet{lehrach2025codegames} &  &  &  &  & \cmark & \textcolor{ink}{$\circ$} & \textcolor{ink}{$\circ$} &  & \cmark & \\
\bottomrule
\end{tabular}
\caption{Coding of the second sample. Marks as in Table~\ref{tab:grid-first}.}\label{tab:grid-second}
\end{table*}

%% file: generated/tab_map.tex
\begin{table*}[p]\centering\gridtext\scriptsize
\begin{tabularx}{\textwidth}{@{}L{.085\textwidth}YYY@{}}
\toprule
\textbf{Use} & \textbf{Both scores, pooled} & \textbf{Both scores, not poolable} & \textbf{One score only}\\
\midrule
\groupbar{4}{Household and text worlds}
Foresight & \citealp{Zhang2026WorldEvolver} & \citealp{liu2026itp}; \citealp{yang2024decisions}; \citealp{liu2026comap} & --\\
Selection & \citealp{li2026word2world}; \citealp{gkountouras2025causality}; \citealp{chen2026selfsim}; \citealp{bai2026patchworld}; \citealp{huang2026behavior}; \citealp{zhang2026hyperworld}; \citealp{ashok2026train}; \citealp{wang2026memwm} & \citealp{wang2026evobelief}; \citealp{ranaldi2026world}; \citealp{gao2026wmppo}; \citealp{guan2023leveraging} & \citealp{lu2026predictive}; \citealp{zhao2023commonsense}\\
Simulator & -- & \citealp{long2026trace2env} & --\\
Auxiliary & \citealp{che2026audit}; \citealp{lu2026paw}; \citealp{yu2026dynamind} & \citealp{yu2026rwml} & \citealp{cai2026aawm}; \citealp{wang2025world}; \citealp{ren2026worldmind}; \emph{prediction:} \citealp{xiang2023embodied}\\
Evaluation & -- & -- & \emph{prediction:} \citealp{xie2025precondition}\\
\groupbar{4}{Games, control, and puzzles}
Foresight & \citealp{dong2026mindstudio}; \citealp{zhang2026starwm} & \citealp{li2026civworldbench}; \citealp{zhou2025walle2} & \citealp{Zhang2026Internalizing}; \citealp{zhou2024walle}; \citealp{rodionov2026coding}; \citealp{qian2026foresight}\\
Selection & \citealp{dainese2024gifmcts}; \citealp{piriyakulkij2025poeworld}; \citealp{lymperopoulos2026cassandra}; \citealp{hu2025agent2world}; \citealp{pappa2026dillo}; \citealp{tong2026playsmith}; \citealp{ni2026eventworlds}; \citealp{lehrach2025codegames} & \citealp{lehmann2026tycho}; \citealp{courtis2026opine}; \citealp{skoutnev2026twin}; \citealp{zeng2026schema} & \citealp{huang2025limit}; \citealp{Tang2024WorldCoder}; \citealp{RAP}\\
Simulator & \citealp{schwoebel2026worldtime} & -- & --\\
Auxiliary & -- & \citealp{chen2025explore} & \citealp{wang2025vagen}\\
Evaluation & -- & -- & \emph{prediction:} \citealp{wang2024bytesized32}; \citealp{seo2026baba}; \citealp{khan2025onelife}; \citealp{hu2025text2world}; \citealp{kim2023entity}; \citealp{shlomi2026embedplan}; \citealp{wang2023bytesized32}; \citealp{ammanabrolu2021worldformer}\\
\groupbar{4}{Web, phone, and desktop}
Foresight & \citealp{cao2026mobiledreamer}; \citealp{liu2026statealias} & -- & \citealp{han2026wmr1}\\
Selection & \citealp{chae2025wma}; \citealp{koh2026gworld}; \citealp{zheng2026code2world}; \citealp{li2026dwm}; \citealp{wu2025rlvrworld} & \citealp{Gu2024WebDreamer}; \citealp{guan2026cuwm}; \citealp{fang2025webevolver}; \citealp{mei2025rwom}; \citealp{li2025mobileworldbench} & \citealp{tang2026beyond}; \citealp{nguyen2026computeruse}; \citealp{shen2026wac}; \citealp{chen2026safepred}; \citealp{deng2025simura}\\
Simulator & -- & \citealp{ding2026dynaweb}; \citealp{mao2026errors}; \citealp{xu2026appdeltaworld}; \citealp{gao2026websynthesis} & \citealp{chen2025scaling}\\
Auxiliary & \citealp{yu2025dynathink} & -- & --\\
Evaluation & -- & \citealp{hu2026safety} & --\\
\groupbar{4}{Tools and code}
Foresight & \citealp{hou2026fedworld}; \citealp{singh2026parallelcode}; \citealp{zeng2026artis} & \citealp{zhao2026guardrails} & --\\
Selection & -- & \citealp{li2026awm}; \citealp{zhao2026agentblackbox}; \citealp{zheng2026before} & \citealp{ganapavarapu2026mcpcosmos}\\
Simulator & \citealp{zuo2026agentworld} & \citealp{sun2026sweworld}; \citealp{ren2025gtm}; \citealp{deshpande2026mdlm}; \citealp{tang2026trustee}; \citealp{lee2026simsat} & \citealp{hu2026occubench}; \citealp{li2025simulating}\\
Auxiliary & \citealp{su2026software}; \citealp{li2026prevision}; \citealp{copet2025cwm} & \citealp{shrivastava2026echo}; \citealp{guo2026self}; \citealp{ge2026ante} & --\\
Evaluation & -- & \citealp{gupta2026world} & \emph{prediction:} \citealp{nair2026enterprise}; \citealp{liu2026envsimbench}\\
\groupbar{4}{Social and scientific}
Selection & \citealp{li2026forgelm} & \citealp{pham2026dswm}; \citealp{zhang2026foresee}; \citealp{yu2026harnessworld} & --\\
Simulator & \citealp{ju2026insider}; \citealp{naous2026usersim} & \citealp{phan2026mimesis}; \citealp{yang2026dsworld}; \citealp{yang2026studentsim}; \citealp{suh2026simulators}; \citealp{shi2019simulators} & \citealp{peng2018ddq}; \citealp{su2018d3q}\\
Evaluation & -- & -- & \emph{prediction:} \citealp{dou2025simulatorarena}\\
\bottomrule
\end{tabularx}
\caption{Map of the 126 studies of world models for language agents, by domain, use, and evidence. \emph{Both scores, not poolable} covers papers that score a single world model on both measures or whose variants do not share an agent, a task, or a scale. In the last column, studies report a decision outcome only unless marked as prediction.}\label{tab:map}
\end{table*}

%% file: generated/tab_lines.tex
\begin{table*}[p]\centering\gridtext\scriptsize
\begin{tabularx}{\textwidth}{@{}L{.165\textwidth}llL{.2\textwidth}Y@{}}
\toprule
\textbf{Study} & \textbf{Use} & \textbf{Ev.} & \textbf{Predicts} & \textbf{Main finding, as reported by the authors}\\
\midrule
\groupbar{5}{Household and text worlds}
\citet{cai2026aawm} & T & $D$ & dynamics the agent asks about & Training on dynamics the agent asks about beats training on next observations, by up to 6.3 success points on ALFWorld.\\
\citet{gao2026wmppo} & S & one & next observation & Valuing predicted next observations during training raises ALFWorld success from plain PPO's 63.5\% to 87.5\%, level with the strongest PPO variants tested; on ScienceWorld it leads by 6.5 points.\\
\citet{guan2023leveraging} & S & one & action preconditions and effects & GPT-4 drafts a formal world model, people correct its errors up front, and a standard planner then solves 95\% of 27 household tasks.\\
\citet{liu2026comap} & F & both & next state in text & Training world model and agent together raises average task score from 51.5\% to 60.2\% over the best baseline with Qwen3-4B.\\
\citet{liu2026itp} & F & one & next observation in text & An agent trained to read imagined rollouts of adaptive length reaches 88.57\% success on ALFWorld with Qwen3-8B.\\
\citet{long2026trace2env} & G & both & next tool or environment response & A simulator built from past traces scores 75.94 of 100 on next-observation quality, versus 69.51 for direct prompting (GPT backbone).\\
\citet{lu2026predictive} & S & $D$ & next observation in text & Planning by simulating candidate actions ranks first in nine of twelve comparisons across three backbones; with Gemma, household-task success is 65.7\%, against 32.8\% for the best baseline.\\
\citet{ranaldi2026world} & S & both & symbolic state after actions & Looking ahead with a learned transition model raises ALFWorld success from 89.9\% to 92.8\% over the EVA baseline.\\
\citet{ren2026worldmind} & T & $D$ & next state after an action & Rules learned from prediction errors and successful runs lift success over ReAct by 3.6 to 9.2 points across two household benchmarks and two models, without training.\\
\citet{wang2025world} & T & $D$ & next state in embodied tasks & In seen scenes, jointly training state prediction and action choice gives a 7B model 58.11\% success, against 44.63\% with supervised fine-tuning and 14.39\% for GPT-4o without examples.\\
\citet{wang2026evobelief} & S & both & effects of the agent's actions & Rules kept only after testing raise household-task success from 42.5\% to 66.4\% (Haiku 4.5) over a frozen world model.\\
\citet{xiang2023embodied} & T & $P$ & object moves, household plans & Fine-tuning on experience from a household simulator improves language models on 18 downstream tasks by 64.28\% on average.\\
\citet{xie2025precondition} & E & $P$ & action validity and next state & Fine-tuned models of preconditions and effects give cooking state transitions that people judge sensible 63\% of the time.\\
\citet{yang2024decisions} & F & both & next state and useful actions & Across 31 text environments, GPT-4o beats GPT-4o-mini as a world model, and performance falls on long-horizon decisions.\\
\citet{yu2026rwml} & T & both & next state in text & Adding next-state prediction training to reward training raises task success by 6.9 points on ALFWorld household tasks.\\
\citet{zhao2023commonsense} & S & $D$ & likely object locations & On compound tasks in unseen homes, LLM-guided search succeeds 71.9\% of the time, the LLM alone 43.3\%, search alone 0\%.\\
\groupbar{5}{Games, control, and puzzles}
\citet{ammanabrolu2021worldformer} & E & $P$ & knowledge graph changes, valid actions & On nine unseen text games, Worldformer's predicted knowledge-graph facts score 39.15\% exact match, against 32.79\% for the best rival.\\
\citet{chen2025explore} & T & one & current and next state & Teaching the policy to predict next states before reinforcement learning raises Sokoban success from 25.6\% to 59.8\% for Qwen2.5-1.5B-Instruct.\\
\citet{courtis2026opine} & S & both & next object state, as code & Learning the game's rules as code raises Claude Opus 4.8's action-efficiency score on ARC-AGI-3 from 1.5\% to 78.4\%.\\
\citet{hu2025text2world} & E & $P$ & planning rules from text & Without error correction, the best of 16 LLMs writing planning domains stays below 60\% F1 on preconditions and effects.\\
\citet{huang2025limit} & S & $D$ & planning rules and goals & Most large enough models plan better by writing the problem for a solver: GPT-4o solves 60 of 100 naturally worded BlocksWorld problems, against 33 directly.\\
\citet{khan2025onelife} & E & $P$ & next symbolic game state & Programs learned from one unguided run beat a strong baseline in 16 of 23 scenarios; they rank the true next state first 18.7\% of the time, against 10.8\%.\\
\citet{kim2023entity} & E & $P$ & entity states after operations & Among prompted models, only GPT-3.5 models, pretrained on much code, could track how operations change entity states.\\
\citet{lehmann2026tycho} & S & both & next game state, as code & In one run per policy, automatic repair matched transitions better yet scored 83.07, against 88.49 with a requested model builder; newer models all averaged at least 98.68.\\
\citet{li2026civworldbench} & F & both & strategy-game outcomes, hidden state & Good forecasting does not reliably carry over to inferring hidden states or predicting interventions; the best models predict an intervention's direction 65--72\% of the time, depending on setting.\\
\citet{qian2026foresight} & F & $D$ & future states, as a tool & Given a world model as a tool, agents mostly do not improve; some use it under 1\% of the time.\\
\citet{RAP} & S & $D$ & next reasoning state & Tree search over states simulated by LLaMA-33B beats GPT-4 with step-by-step prompting on plan generation, by 33\% in relative terms.\\
\citet{rodionov2026coding} & F & $D$ & next game state, as code & The variant that verifies its executable model scores highest in all four settings, sometimes narrowly and at higher cost; requiring executable code does not always beat a text description.\\
\citet{seo2026baba} & E & $P$ & next game state & With misleading word labels, a program an LLM writes from observed moves reaches 0.965 next-state accuracy, against WorldCoder's 0.542.\\
\bottomrule
\end{tabularx}
\caption{What each mapped study outside the pool predicts and finds. Use: F foresight, S selection, G simulator, T auxiliary target, E evaluation. Evidence: both scores for variants that are not comparable (both) or for one model (one), or only $D$ or $P$. Each summary reports a finding verified against the source paper.}\label{tab:lines}
\end{table*}
\begin{table*}[p]\centering\gridtext\scriptsize
\begin{tabularx}{\textwidth}{@{}L{.165\textwidth}llL{.2\textwidth}Y@{}}
\toprule
\textbf{Study} & \textbf{Use} & \textbf{Ev.} & \textbf{Predicts} & \textbf{Main finding, as reported by the authors}\\
\midrule
\citet{shlomi2026embedplan} & E & $P$ & embedding of next state & True next state ranks in the top five 99.7\% of the time for randomly held-out transitions of seen problems, but 6.6\% on unseen domains.\\
\citet{skoutnev2026twin} & S & one & next game frame & A coding agent writes a program copy of each unknown game and plans in it, clearing 179 of 183 levels.\\
\citet{Tang2024WorldCoder} & S & $D$ & next state, as Python code & An agent coding its world model learns Sokoban in about 50 actions; deep reinforcement learning needs over 1 million.\\
\citet{wang2023bytesized32} & E & $P$ & whole text game as code & GPT-4 writes runnable text games on unseen topics 28\% of the time, rising to 58\% when it fixes its errors.\\
\citet{wang2024bytesized32} & E & $P$ & next text-game state & GPT-4 is an unreliable text-game simulator: accuracy does not exceed 59.9\% when the state changes in a non-trivial way.\\
\citet{wang2025vagen} & T & $D$ & next visual state, in reasoning & Rewarding state and next-state predictions, plus turn-level credit, lifts a 3B vision-language model from 0.76 to 0.82 across five tasks.\\
\citet{zeng2026schema} & S & one & environment behaviour, as programs & Building, checking and planning with programs of the environment raises the ARC-AGI-3 action-efficiency score from 58.7\% to 99.2\%.\\
\citet{Zhang2026Internalizing} & F & $D$ & agent's own next steps & Fine-tuning on foresight alone teaches only its form; adding mid-training and foresight-conditioned reinforcement learning gives the best average search-question score, 50.6 against 46.1 without foresight.\\
\citet{zhou2024walle} & F & $D$ & next state and action success & Planning with a rule-corrected language-model world model reaches 69\% average Minecraft success, against 54\% for the best baseline.\\
\citet{zhou2025walle2} & F & one & whether an action succeeds & Planning with learned code rules reaches 98\% success on ALFWorld after four iterations; on Mars, the rules correct 92.3\% of the language model's wrong predictions.\\
\groupbar{5}{Web, phone, and desktop}
\citet{chen2025scaling} & G & $D$ & next state and reward & Training only on synthesized experience gives a 3B agent 14.5\% WebArena success, against 7.3\% for the best real-environment training.\\
\citet{chen2026safepred} & S & $D$ & future risk of actions & Pruning actions with predicted risks gives 97.6\% safety on WASP and 99.0\% on OS-Harm; on WASP, task success is 21.4 points above HarmonyGuard.\\
\citet{deng2025simura} & S & $D$ & next web page in words & Planning with a language-model world model raises correct flight answers from 14.4\% to 32.2\% over the same agent planning autoregressively.\\
\citet{ding2026dynaweb} & G & one & web page changes in words & A web agent trained on a mix of imagined rollouts and real expert trajectories averages 31.0\% success on WebArena, against 26.7\% for the best baseline, trained by offline reinforcement learning.\\
\citet{fang2025webevolver} & S & one & next web page observation & A world model that improves alongside the web agent gives a 10\% performance gain over existing self-evolving agents.\\
\citet{gao2026websynthesis} & G & both & next web page structure & A 14B agent trained on simulated web trajectories solves 28.34\% of WebArena tasks within three tries (7B: 25.93\%), against 18.66\% for OS-Genesis, trained on real trajectories.\\
\citet{Gu2024WebDreamer} & S & both & next web page in words & Choosing actions by simulated outcomes beats reactive web agents on VisualWebArena (23.6\% against 17.6\%), below tree search (26.2\%), and is 4 to 5 times more efficient.\\
\citet{guan2026cuwm} & S & one & next Office screenshot & Choosing actions by simulated next screenshots helps all four tested agents, for example GPT-4o from 45.6\% to 47.2\% correct actions.\\
\citet{han2026wmr1} & F & $D$ & next phone screen, as code & A 7B phone agent trained to consult a code-based world model scores 39.8 on AndroidWorld, against 30.8 for UI-R1-7B.\\
\citet{hu2026safety} & E & both & outcome of web actions & People judged 86.1\% of 3,000 predicted web outcomes plausible, but a plausible forecast does not necessarily support the correct safety decision.\\
\citet{li2025mobileworldbench} & S & both & next phone screen in words & A fine-tuned model that describes the next screen in words raises an agent's AndroidWorld success from 46.9\% to 54.3\%.\\
\citet{mao2026errors} & G & one & next page and task success & On WebShop, checking groups whose errors most change learning beats random checking by 7.5 points in one continued run, and 2.5 points over three from-scratch runs.\\
\citet{mei2025rwom} & S & both & next computer screen state & Grounding a language-model world model in retrieved tutorials raises success by up to 23.4\% (relative) on an OSWorld subset.\\
\citet{nguyen2026computeruse} & S & $D$ & next computer screen & With tutorials, even true future screens bring little benefit: on OSWorld-Tutorial the strongest agent reaches 72.3\% at best, against 71.0\% without them.\\
\citet{shen2026wac} & S & $D$ & result of a web action & Simulating outcomes and sending risky actions back for correction gains 1.8 points on VisualWebArena and 1.3 on Online-Mind2Web.\\
\citet{tang2026beyond} & S & $D$ & next phone screen & Scoring actions directly raises AndroidWorld success by 5.8 to 16.4 points over the agent's own first choice; in offline ranking tests, adding predicted screens brings no detectable gain.\\
\citet{xu2026appdeltaworld} & G & one & next app screen, as code & Predicting the next app screen as a code change scores 73.51 overall for fidelity, against 72.34 for the best baseline.\\
\groupbar{5}{Tools and code}
\citet{deshpande2026mdlm} & G & both & environment responses in text & Agents trained inside a diffusion text world model beat those trained inside an autoregressive one in all nine comparisons.\\
\citet{ganapavarapu2026mcpcosmos} & S & $D$ & tool responses & Agents with world models improve tool-call success (100\% against 77.7\% for ReAct) and parameter accuracy; overall scores range from 30.1\% to 44.8\%, against 36.1\% for ReAct.\\
\bottomrule
\end{tabularx}
\caption*{Table~\ref{tab:lines}, continued.}
\end{table*}
\begin{table*}[p]\centering\gridtext\scriptsize
\begin{tabularx}{\textwidth}{@{}L{.165\textwidth}llL{.2\textwidth}Y@{}}
\toprule
\textbf{Study} & \textbf{Use} & \textbf{Ev.} & \textbf{Predicts} & \textbf{Main finding, as reported by the authors}\\
\midrule
\citet{ge2026ante} & T & one & outcome of each coding action & Training a coding agent on checked forecasts reaches 57.2\% on SWE-bench Verified, 6.2 points above matched training without forecasts.\\
\citet{guo2026self} & T & both & environment feedback to actions & Training without feedback prediction lowers Qwen3-4B's success on simulated retail customer-service tasks from 38.7\% to 29.4\%.\\
\citet{gupta2026world} & E & both & hidden database changes & Frontier language models score under 30\% at predicting the hidden database changes their actions cause in an enterprise system.\\
\citet{hu2026occubench} & G & $D$ & tool responses at work & On 382 professional tasks in an LLM-simulated tool environment, GPT-5.2 ranks first of 15 agents (79.6\%) but is the worst of three simulators tested.\\
\citet{lee2026simsat} & G & one & API responses & Training on LLM-simulated API sessions improves unseen AppWorld and OfficeBench; an AI judge found 96.0\% of simulated responses valid.\\
\citet{li2025simulating} & G & $D$ & tool and user responses & A 32B model tuned on simulated trajectories averages 58.9 on two tau2-Bench domains, 4.7 points above GPT-4o.\\
\citet{li2026awm} & S & both & tool or app response & Letting the simulator query the live environment read-only raises task success 40.07 points over single-shot simulation, averaged across settings.\\
\citet{liu2026envsimbench} & E & $P$ & environment state after tool calls & Models are near perfect at keeping state when nothing should change, but the best one gets the resulting state right in only 42.3\% of all cases.\\
\citet{nair2026enterprise} & E & $P$ & enterprise record changes & With rules supplied, a fine-tuned model's overlap with the truth falls from 91.6 to 41.3 on new systems. Without them, frontier agents looking rules up score about 30, prompting 10.\\
\citet{ren2025gtm} & G & one & tool output & A 1.5B model trained to imitate tools averages 89.4\% on judged output quality, versus 85.8\% for a 14B general model.\\
\citet{shrivastava2026echo} & T & both & terminal output after commands & Also learning to predict terminal output raises Qwen3-14B's TerminalBench-2.0 success from 5.17\% to 10.79\% over reinforcement learning alone.\\
\citet{sun2026sweworld} & G & one & code execution and test results & Training with a learned stand-in for Docker raises Qwen2.5-Coder-32B from 6.2\% to 52.0\% resolved on SWE-bench Verified.\\
\citet{tang2026trustee} & G & one & tool and user responses & Tool-calling agents trained in an environment simulated by an 8B model beat baselines needing extra resources in most cases.\\
\citet{zhao2026agentblackbox} & S & both & outcome of a candidate repair & One predicted-best repair recovers 84.3-92.4\% of agent failures that have a working fix, but only 12-15\% of all failures.\\
\citet{zhao2026guardrails} & F & both & consequences of risky actions & Relying more on risk predictions is not steadily safer: as advice, they lower one agent's safety by 3.41 points; as constraints, they raise another's by 5.78 but cut completion.\\
\citet{zheng2026before} & S & one & which solution scores better & A language model picks the better machine-learning solution with 61.5\% accuracy; on five competitions, an agent using such predictions beats 73.9\% of human contestants, against 69.5\% for AIDE.\\
\groupbar{5}{Social and scientific}
\citet{dou2025simulatorarena} & E & $P$ & user messages and ratings & User simulators given user profiles agree with human judgments of assistants, with a rank correlation of 0.7 on both tasks.\\
\citet{peng2018ddq} & G & $D$ & user response and reward & Planning with a learned user model raises simulated movie-booking success from 64.8\% to 78.4\% after 300 training epochs.\\
\citet{pham2026dswm} & S & both & other party's possible responses & Choosing actions by several predicted responses and their probabilities gives the best average on 13 of 15 social-interaction metrics.\\
\citet{phan2026mimesis} & G & both & user's next reply & Agents trained against a simulator learned from human conversations average 29.54 with unseen simulated users, versus 26.10 using GPT-5.5.\\
\citet{shi2019simulators} & G & both & next user turn & Dialogue systems trained on six user simulators solve from 0.607 to 0.906 of tasks when tested with people. The one trained with an agenda and retrieved replies did best.\\
\citet{su2018d3q} & G & $D$ & user reply and reward & Filtering simulated dialogues by quality significantly outperforms unfiltered Deep Dyna-Q; with nine planning steps, success at epoch 300 is .6667 against .4800.\\
\citet{suh2026simulators} & G & both & user's next message & Assistants trained with a simulator fine-tuned on human messages beat the starting assistant in 58\% of user-study comparisons; training with a role-playing model gave 51\%.\\
\citet{yang2026dsworld} & G & both & result of data-science operations & A trained simulator predicts data-science steps 35.6\% better than the strongest language-model baseline and speeds agent search 3-6 times.\\
\citet{yang2026studentsim} & G & both & a student's next answer & Simulators trained per student match student answers better than GPT-5.4 in chess, writing and mathematics; in chess, 0.51 against 0.23, with the chess model Maia2 at 0.45.\\
\citet{yu2026harnessworld} & S & both & agent behavior and task score & Predicting the effect of agent-software edits cuts scored task runs by over 60\%, with AppWorld completion 63.6\% versus 61.9\%.\\
\citet{zhang2026foresee} & S & both & outcome of each assistant action & Choosing retail assistance by predicted consequences gives 63.65\% decision accuracy, against 45.38\% when the model outputs a decision directly.\\
\bottomrule
\end{tabularx}
\caption*{Table~\ref{tab:lines}, continued.}
\end{table*}

%% file: sections/app_surveys.tex
\section{Related Surveys}
\label{app:surveys}

Table~\ref{tab:surveys} compares twelve related surveys and position papers on four dimensions. We assess coverage of language agents, extraction of prediction and decision scores for individual world model variants, cross-study analysis of agreement, rank correlation or selection regret, and guidance on evaluation or reporting. A negative code indicates that the reviewed sections provided no evidence of that feature.

Two of these works are closest to ours. \citet{li2026substrates} code 441 studies of language-model agents and find that 232 report both a fidelity and a utility measure, 113 report an upper bound with the true environment, and 39 pass all four of their rigor checks. Their binary indicator captures whether a paper reports both measures. Our analysis asks whether the measures favor the same variant within a pair and how often the best predictor achieves the best downstream performance. \citet{Yu} define pairwise ranking accuracy and optimization regret for embodied world models. Their regret compares a reference policy with the policy optimized inside the model, whereas ours compares the best available variant with the variant that its prediction score selects.

Several of these surveys already argue that predictive accuracy and usefulness for decisions can diverge, including \citet{li2026substrates}, \citet{li2026bridging}, \citet{chen2026digital}, \citet{chu2026agentic}, and \citet{Yu}. Our contribution builds on this observation. We make no claim of novelty for the taxonomy or reporting guidance in themselves.

\begin{table*}[t]
\centering
\gridtext
\begin{tabularx}{\textwidth}{@{}L{.15\textwidth}L{.115\textwidth}L{.085\textwidth}L{.085\textwidth}L{.085\textwidth}L{.09\textwidth}Y@{}}
\toprule
\textbf{Survey} & \textbf{Corpus as reported} & \textbf{Language agents} & \textbf{Scores per variant} & \textbf{Cross-study statistic} & \textbf{Reporting guidance} & \textbf{Main focus}\\
\midrule
\groupbar{7}{Language and digital agents}
\citet{li2026substrates} & 441 studies & Yes & Label per paper & No & Yes & Substrate, coupling, consumption, and quality of evidence\\
\citet{li2026bridging} & Not stated & Yes & No & No & Yes & Text world models and their build, train, infer, and evaluate cycle\\
\citet{chu2026agentic} & 400+ works & Partly & No & No & Yes & Levels and laws of agentic world modeling\\
\citet{chen2026digital} & Not stated & Yes & No & No & Partial & World models for games, web, tools, and code\\
\citet{huang2026meets} & Not stated & Yes & Not seen & No & Partial & Agents that build and revise world models\\
\citet{Wasi} & Not stated & Partly & No & No & General & Language and vision-language models as world models\\
\citet{jiang2026social} & 113 works & 25 works & No & No & Yes & Evaluation of social world models\\
\midrule
\groupbar{7}{Embodied, visual, and control}
\citet{Yu} & Position paper & No & No & No & Yes & Decision-centred evaluation; defines ranking accuracy and regret\\
\citet{Jena} & 160 benchmarks & Partly & No & No & Yes & Benchmarks for robot world models\\
\citet{Zhang} & 102 benchmarks & No & No & No & Yes & Benchmark targets, protocols, and metrics\\
\citet{Wei} & 46 papers & No & No & No & Yes & Solutions to objective mismatch in reinforcement learning\\
\citet{Ding} & Not stated & Partly & No & No & Not seen & Broad survey of understanding and prediction\\
\midrule
\textbf{This survey} & Appendix~\ref{app:search} & Yes & Yes & Yes & Yes & Whether selecting by prediction selects the better agent\\
\bottomrule
\end{tabularx}
\caption{Related surveys. ``Scores per variant'' means that a prediction score and a decision outcome are extracted for each world-model variant of a primary study. ``Cross-study statistic'' means agreement, rank correlation, or regret computed over studies.}
\label{tab:surveys}
\end{table*}

Other surveys cover world models for robot learning \citep{Hou,Mei2026RoboticVideo}, embodied intelligence more broadly \citep{Li,Yao}, autonomous driving \citep{Fu,Feng2025DrivingSurvey}, world action models \citep{Shen2026WAM}, model-based reinforcement learning \citep{Moerland}, and world models in general \citep{Zhu,Lu,Roadmap,Zidan2026Comprehensive}. We cite them for background and did not code them.

%% file: sections/app_contrast.tex
\section{Contrast Domains}
\label{app:contrast}

Tables~\ref{tab:contrast-control} and~\ref{tab:contrast-video} provide context for the language-agent results through a purposive sample of control, video, robotics, and driving studies outside the pool. P is the prediction measure and D is the decision outcome. A dagger~($\dagger$) identifies our calculations from published tables where the original study did not report the value. Most calculations involve only four to six variants and support inference only about the specific table.

\begin{table*}[t]
\centering
\gridtext
\begin{tabularx}{\textwidth}{@{}L{.105\textwidth}L{.145\textwidth}L{.115\textwidth}L{.105\textwidth}YL{.085\textwidth}@{}}
\toprule
\textbf{Study} & \textbf{Variants compared} & \textbf{P} & \textbf{D} & \textbf{What the paper reports} & \textbf{Status}\\
\midrule
\groupbar{6}{P and D measured on the same variants}
\citet{Lambert} & 1,000 Cartpole and 2,400 HalfCheetah dynamics models & One-step log-likelihood on a chosen dataset & Episode reward & Correlation .59, .34, and $-$.06 on expert, on-policy, and grid data for Cartpole, and .07, .46, and .19 on expert, on-policy, and sampled data for HalfCheetah. The type of coefficient is not stated. & L4DC 2020\\
\citet{babaeizadeh2020models} & Five model designs, seven control tasks, one planner & Reward error and image error & Task score & Correlation of reward error with score ranges from $-$.98 to .86 across tasks. Image error correlates strongly and negatively with score in several tasks and not in others. & Preprint\\
\citet{Cheung} & Checkpoints of one latent model, fixed planner & One-step error decoded to physical state & Success over 50 goals & PushT: error .0033 to .0020 and success 90.0\% to 94.7\%. $r=-.88$ with the starting checkpoint and $-.01$ over the 15 later ones. TwoRoom: error falls 93.1\% and success changes by $-$.67 points [$-$4.22, 3.12]. & Workshop, NeurIPS 2026\\
\citet{Wei2026Distinguish} & Five seeds of a double-pendulum model & Rollout error at 4\,s & Regret over eight candidates & Lower error goes with lower regret, $r=.99^\dagger$. The choice is one-dimensional, among fixed candidates. & Preprint\\
\citet{wang2026notall} & 55 gridworld models & Total error and decision-relevant error & Planning success & Rank correlation with success is $-$.25 for total error and $-$.84 for decision-relevant error. & Preprint\\
\midrule
\groupbar{6}{No joint score per variant}
\citet{Janner2019MBPO} & Rollout lengths for one model & Error against policy shift, in a separate figure & Return & On Hopper, short branched rollouts give better returns than 200 or 500 steps. The authors attribute the difficulty of long rollouts to compounding error. & NeurIPS 2019\\
\citet{Min} & Exact repairs of two parts of the latent error & Residual latent error & Ranking and quality of fixed candidates & In 6 of 16 model and task cells, repairing the action-relative part ranks and selects candidates better than repairing the shared part, although it leaves more error. No closed-loop gain was established. & Preprint\\
\bottomrule
\end{tabularx}
\caption{Contrast studies in model-based control. Brackets give 95\% confidence intervals from the source.}
\label{tab:contrast-control}
\end{table*}

\begin{table*}[t]
\centering
\gridtext
\begin{tabularx}{\textwidth}{@{}L{.105\textwidth}L{.145\textwidth}L{.115\textwidth}L{.105\textwidth}YL{.085\textwidth}@{}}
\toprule
\textbf{Study} & \textbf{Variants compared} & \textbf{P} & \textbf{D} & \textbf{What the paper reports} & \textbf{Status}\\
\midrule
\groupbar{6}{P and D measured on the same variants}
\citet{tian2023vp2} & Six video predictors, one planner, seven task rows & FVD, LPIPS, and SSIM & Planning success & The relation depends on the task. The rank correlation between FVD and success runs from $-.38^\dagger$ to $.83^\dagger$, signed so that a positive value means agreement. & ICLR 2023\\
\citet{Zhou2025DINOWM} & Four visual encoders, one planner & LPIPS & Success or distance to goal & The encoder with the best LPIPS also plans best in all four tasks. Across five training-set sizes on PushT, both measures improve together. The encoder also defines the planning cost. & ICML 2025\\
\citet{WorldArena} & Six embodied world models, two tasks & Mean of 16 video metrics & Success as planner or as data source & Correlation .360 with planning, .600 with data synthesis, and .825 with human ratings. The ``action following'' metric measures the diversity of videos under different instructions, not accuracy against a reference. & AI Open 2026; values read from the preprint\\
\citet{liang2026worldlens} & Five driving generators & Open-loop driving score on generated video & Closed-loop driving score & Closed-loop levels are far lower for all models, but the order is nearly kept, $\rho=.90^\dagger$. Selecting by the open-loop score costs 1.09 points$^\dagger$. & CVPR 2026\\
\citet{Zhao} & Five robot video models used as evaluators & PSNR in action replay & Agreement with 419 real trials & In replay, PSNR orders agreement exactly$^\dagger$ (60.9, 53.9, 48.2, 47.7, and 39.4\%). With the policy in the loop, the top model and the model that PSNR selects reach 52.3\% [47.3, 57.0] and 49.6\% [44.6, 54.4], so their order is not resolved. Always predicting success would agree with 66.3\%$^\dagger$ of trials. & Preprint, version 1 read\\
\citet{Vafa2024ImplicitWM} & Three route generators trained on different data & Next-token validity and structural tests & Valid routes under forced detours & Next-token validity is 1.00 for all three. With 10\% random detours, valid routes are .08, .03, and 1.00 for models trained on shortest, noisy shortest, and random routes. The predictor is also the actor. & NeurIPS 2024\\
\midrule
\groupbar{6}{No decision outcome}
\citet{Kang2025PhysicalLaw} & Video models by size and data & Velocity error inside and outside the training range & None & With 30K, 300K, and 3M training videos, the error outside the range is .433, .328, and .358 for one model size. & ICML 2025\\
\citet{Motamed2025PhysicsIQ} & Eight video models & Physics-IQ score & None (visual realism score) & Realism and physical understanding: $r=-.46$, $p=.249$, not significant with eight models. & WACV 2026\\
\bottomrule
\end{tabularx}
\caption{Contrast studies in video, robotics, and driving. Lower FVD and LPIPS and higher SSIM and PSNR mean closer prediction. Brackets give 95\% confidence intervals from the source.}
\label{tab:contrast-video}
\end{table*}

\paragraph{Variation across tasks.}
Prediction and downstream performance align closely in DINO-WM, in the double-pendulum study, and in the order of the WorldLens models. They diverge in several VP2 tasks, among the late PushT checkpoints, and on TwoRoom, where a large reduction in error had no detectable effect on success. Two explanations recur, each resting on one or two studies. The association depends on the data used to evaluate prediction \citep{Lambert}, or the score may average over errors that do not affect the choice of action \citep{wang2026notall,Min}. \citet{Cheung} rule out a ceiling for PushT, where the hardest group of tasks starts at 80\% and stays flat after the first epoch, and they offer no mechanism. The strong correlation disappears when the first epoch is excluded.

\paragraph{Theory.}
Formal results explain why both patterns can occur. \citet{VE} show that two models whose Bellman operators agree on the relevant policies and value functions lead to the same plan, even if one of them predicts observations poorly. \citet{Farahmand2017VAML} bound the error of a model in terms of the values that it induces, and they state that they do not analyse the quality of the resulting policy. \citet{Wei2026Distinguish} separate information needed to identify the dynamics, the cost of each candidate, and the best candidate. A small error in candidate cost implies small regret, but the converse need not hold. In the other direction, \citet{Richens2024Causal} show, under stated assumptions, that an agent that stays near optimal across a wide set of interventions must have learned an approximate causal model, and \citet{richens2025general} give a related result for goal-conditioned agents. Neither result says that a more accurate model yields a better agent in a particular benchmark.